\documentclass{article}
\usepackage{iclr2027_conference,times}   %
\iclrfinalcopy
\usepackage{microtype}
\usepackage[utf8]{inputenc}
\usepackage[T1]{fontenc}

\usepackage{amsmath}
\usepackage{amssymb}
\usepackage{amsthm}
\usepackage{mathtools}   %
\usepackage{bbm}         %
\usepackage{thmtools}    %

\usepackage{xcolor}      %
\usepackage{tikz}
\usetikzlibrary{calc,arrows.meta,decorations.markings,decorations.pathreplacing}
\usepackage{booktabs}
\usepackage{multirow}
\usepackage{tablefootnote}
\usepackage{wrapfig}
\usepackage{subcaption}  %
\usepackage{siunitx}     %
\usepackage{enumitem}
\usepackage[normalem]{ulem}   %

\newcommand{\stdsize}{\scriptsize}
\DeclareRobustCommand{\pmstd}[1]{\ifmmode\mathbin{\text{\stdsize$\pm$}}\text{\stdsize$#1$}\else{\stdsize$\pm$#1}\fi}

\usepackage{hyperref}
\usepackage[capitalize,noabbrev,nameinlink,sort]{cleveref}   %
\newcommand\sublabel[1]{\refstepcounter{subfigure}\label{#1}}

\definecolor{pIndigo}{HTML}{332288}
\definecolor{pCyan}{HTML}{88CCEE}
\definecolor{pTeal}{HTML}{44AA99}
\definecolor{pGreen}{HTML}{117733}
\definecolor{pGold}{HTML}{FFB000}
\definecolor{pRose}{HTML}{CC6677}
\definecolor{pWine}{HTML}{882255}
\definecolor{pPurple}{HTML}{AA4499}
\definecolor{pGoldDark}{HTML}{9A6B00}
\hypersetup{colorlinks,linkcolor={red!50!black},citecolor={blue!50!black},urlcolor={blue!80!black}}
\theoremstyle{plain}
\newtheorem{theorem}{Theorem}[section]

\newtheorem{proposition}[theorem]{Proposition}
\newtheorem{lemma}[theorem]{Lemma}
\newtheorem{corollary}[theorem]{Corollary}
\newtheorem{claim}[theorem]{Claim}
\theoremstyle{definition}
\newtheorem{definition}[theorem]{Definition}
\theoremstyle{remark}
\newtheorem{remark}[theorem]{Remark}

\AddToHook{env/lemma/begin}{\crefalias{theorem}{lemma}}
\AddToHook{env/proposition/begin}{\crefalias{theorem}{proposition}}
\AddToHook{env/remark/begin}{\crefalias{theorem}{remark}}

\newcommand{\Z}{\mathbb{Z}}
\renewcommand{\S}{\mathcal{S}}   %
\newcommand{\C}{\mathcal{C}}     %
\newcommand{\D}{\mathcal{D}}     %
\newcommand{\M}{\mathcal{M}}
\newcommand{\RR}{\mathcal{R}}    %
\newcommand{\A}{\mathcal{A}}     %
\newcommand{\B}{\mathcal{B}}
\newcommand{\W}{\mathcal{W}}     %

\newcommand{\iso}{\cong}                          %

\newcommand{\isor}{\cong_{\scriptstyle R}}        %
\newcommand{\isoh}{\cong_{\scriptstyle H}}        %
\newcommand{\isohp}{\cong_{\scriptstyle H_+}}

\DeclarePairedDelimiter{\abs}{\lvert}{\rvert}
\newcommand{\ecc}{\mathrm{ecc}}
\newcommand{\rad}{\mathrm{rad}}
\newcommand{\mset}[1]{\{\!\{#1\}\!\}}                                    %
\newcommand{\msetbig}[1]{\left\{\!\!\left\{ #1 \right\}\!\!\right\}} %
\newcommand{\hash}{\textsc{hash}}
\newcommand{\EF}{\mathrm{EF}}
\DeclareMathOperator{\atp}{atp}
\DeclareMathOperator{\id}{id}
\usepackage{pifont}
\newcommand{\yes}{\textcolor{pGreen}{\ding{51}}}
\newcommand{\no}{\textcolor{pWine}{\ding{55}}}

\newcommand{\wl}{\text{WL}}
\newcommand{\kwl}[1]{%
  {\if\relax\detokenize{#1}\relax k\else#1\fi\text{-WL}}%
}
\newcommand{\ktwl}[1]{%
  {\if\relax\detokenize{#1}\relax k\else#1\fi\text{-TWL}}%
}
\newcommand{\ktwlr}[1]{\ktwl{#1}^{\RR}}   %
\newcommand{\ktwld}[1]{\ktwl{#1}^{\D}}    %
\newcommand{\cwl}{\text{CWL}}
\newcommand{\twl}{\text{TWL}}
\newcommand{\tgnr}{\text{TGN}^{\RR}} %
\newcommand{\tgnd}{\ensuremath{\text{TGN}^{\D}}}  %

\newcommand{\twotriangles}[3]{%
  \tikz[baseline=0ex, x=0.75em, y=0.7em]{
    \draw (0,0) -- (1,0) -- (#3,1) -- (0,1) -- cycle;
    \draw (0,0) -- (#1,0.5) -- (0,1);
    \draw (1,0) -- (#2,0.5) -- (#3,1);
    \foreach \p in {(0,0), (1,0), (#3,1), (0,1), (#1,0.5), (#2,0.5)}
      \fill \p circle (0.1);
  }%
}

\title{Weisfeiler--Leman for embedded graphs:\\Topological message passing on surfaces
}

\author{%
  \textbf{Francesco Flaviano De Santis$^{1}$, Sebastian Lüderssen$^{1}$, Patrick Indri$^{1}$,} \\
  \textbf{Nils Morten Kriege$^{2,3}$, Thomas Gärtner$^{1}$ \& Tamara Drucks$^{1,2}$} \\
  $^{1}$Research Unit Machine Learning, TU Wien, Vienna, Austria \\
  $^{2}$Faculty of Computer Science, University of Vienna, Vienna, Austria \\
  $^{3}$Research Network Data Science, University of Vienna, Vienna, Austria \\
  \texttt{\{flaviano.de.santis,sebastian.luederssen,patrick.indri,} \\
  \texttt{\phantom{\{}thomas.gaertner,tamara.drucks\}@tuwien.ac.at} \\
  \texttt{\phantom{\{}nils.kriege@univie.ac.at}
}

\begin{document}

\maketitle
\lhead{Preprint}

\begin{abstract}
We study message passing algorithms for graphs embedded on surfaces.
While existing topological deep learning methods view graphs as topological spaces, we make use of the topology of their embeddings.
In applications such as drug design, our topological encoding captures crucial stereochemical information beyond connectivity without requiring the full 3D geometry.
We incorporate the embedding into message passing using the cyclic order of neighbors at each node, devising three Weisfeiler--Leman (WL) algorithms.
We analyze their expressivity and establish a full hierarchy among them.
Within this hierarchy, we prove identification of embedded trees and of all embedded graphs, with optimal $\wl$-dimension bounds.
We evaluate graph neural networks based on our algorithms on topological property prediction tasks and chirality-sensitive molecular tasks.
Our models outperform or approach the best existing models at a fraction of their training time.
\end{abstract}

\section{Introduction}

We investigate message-passing algorithms for graphs embedded on surfaces. Such embeddings provide information beyond abstract connectivity that ranges from metric geometry to the underlying topology.
Standard message-passing graph neural networks (GNNs) ignore this information and therefore cannot distinguish between different embeddings of the same graph. Geometric GNNs address this limitation by incorporating spatial information while ensuring invariance or equivariance under translations, rotations, and, depending on the task, reflections~\citep{bronstein2021gdl,satorras2021egnn,joshi2023gwl}. However, for many tasks, including chirality-sensitive prediction on molecular datasets~\citep{chiro,gainski2023chienn}, retaining the full metric geometry is not necessary, as the relevant information can be captured by the topology of the embedding. For instance, the graphs \twotriangles{-0.4}{1.8}{0.7} and \twotriangles{-0.4}{1.5}{1} are topologically equivalent embeddings, but geometric GNNs may assign them distinct representations. Conversely, \twotriangles{-0.4}{0.7}{1.3} and \twotriangles{-0.4}{1.5}{1} are non-equivalent embeddings of the same abstract graph, hence standard GNNs assign them exactly the same representation. In our work, we address this topological notion of graph equivalence by studying message passing procedures for graphs cellularly embedded on oriented surfaces, thereby connecting graph machine learning with a classic field of mathematics: topological graph theory. Leaning on a result by~\citet{edmonds1960combinatorial}, we encode a cellular embedding using its induced \emph{rotation system}, i.e., the cyclic order in which the neighbors of each vertex appear around it on the surface, in order to input the topological information into the message passing schemes. We propose three Weisfeiler--Leman ($\wl$) based algorithms: the \emph{Cyclic Weisfeiler--Leman} ($\cwl$), the \emph{Topological Weisfeiler--Leman on the rotation structure} ($\ktwlr{}$), and the \emph{Topological Weisfeiler--Leman on the dart structure} ($\ktwld{}$).

$(i)$ $\cwl$ is a message-passing algorithm that, at each node, aggregates information from its neighbors in the cyclic order provided by the rotation system. We show that $\cwl$ identifies every embedded tree, but fails to distinguish simple non-equivalent embedded planar graphs. To address this expressivity limitation, analogously to $\wl$ on abstract graphs, we choose a higher-dimensional approach: we encode the embedding information using two relational structures and apply ordinary $k$-dimensional WL ($\kwl{}$) to them.
$(ii)$ $\ktwlr{}$ acts on the graph with an additional ternary relation that encodes whether two vertices immediately follow each other around a common neighbor.
$(iii)$ $\ktwld{}$ acts on the darts, i.e., oriented edges, with two binary relations, one encoding reversal and the other whether one dart immediately follows the other around the common tail vertex. 
We prove that $\ktwlr{3}$ and $\ktwld{2}$ identify all embedded graphs. Our result sharpens the upper bound of \citet{grohe2006testinggraphisomorphismparallel}, who establish the same result for $\ktwlr{4}$, and settles the exact $\wl$-dimension of embedded graphs at $3$.
We complement our expressivity analysis by showing that $\ktwlr{2}$ is strictly more expressive than $\cwl$ and $\ktwld{1}$, and that the latter two are incomparable.
See~\Cref{tab:expressivity-summary} for a summary of our theoretical contributions.
Leaning on our theoretical results, we introduce three GNN architectures based on $\cwl$, $\ktwlr{2}$ and $\ktwld{2}$ and evaluate them on both synthetic and real-world datasets.
The empirical results align with the theoretical expressivity. Our models outperform the best existing models on topological property prediction tasks and approach them on chirality-sensitive tasks, in both cases at a fraction of their training time.

The rest of the paper is organized as follows. In \Cref{sec:related_work} we discuss the related work. In \Cref{sec:back} we provide the necessary preliminaries. In \Cref{sec:cwl} we present $\cwl$ and investigate its expressivity, while in \cref{sec:twl} we present and analyze $\ktwlr{}$ and $\ktwld{}$. We discuss our experiments in \Cref{sec:experiments} and draw our conclusions in \Cref{sec:conclusions}.

\begin{table}[t]
\centering
\caption{Summary of our theoretical results. \yes\ and \no\ denote whether the algorithm can distinguish the graphs.
The symbols $\ \simeq\ \,,\ \not\simeq\ \,,\ \preceq\ \,,\ \prec\ \,$ denote \emph{equally expressive, not comparable, at most as expressive, less expressive}, respectively. 
See \cref{sec:theory-summary} for more details.
}
\label{tab:expressivity-summary}
\begin{tikzpicture}
\node[fill=pGold!30, rounded corners=6pt, inner sep=4pt, font=\footnotesize] {%
  \begingroup
  \setlength{\tabcolsep}{3pt}
  \renewcommand{\arraystretch}{1.25}
  \begin{tabular}{@{}l@{\hspace{6pt}}c@{\hspace{6pt}}c@{\hspace{6pt}}c@{\hspace{6pt}}c@{\hspace{6pt}}c@{\hspace{6pt}}c@{\hspace{6pt}}c@{\hspace{6pt}}c@{\hspace{6pt}}c@{}}
    Embedded graphs & $\{\ktwld{1}$ & $\not\simeq$ & $\cwl\}$ & $\prec$ & $\ktwlr{2}$ & $\prec$ & $\{\ktwlr{3}$ & $\simeq$ & $\ktwld{2}\}$ \\
    \hline
    All trees                  & \no  && \yes && \yes && \yes && \yes \\
    A planar pair (\Cref{fig:express_b})  & \yes  && \no  && \yes && \yes && \yes \\
    A planar/toroidal pair (\Cref{fig:express_c})    & \no  && \no  && \no  && \yes && \yes \\
    All graphs    & \no  && \no  && \no  && \yes && \yes
  \end{tabular}%
  \endgroup
};
\end{tikzpicture}
\end{table}

\section{Related work}\label{sec:related_work}

\textbf{\texorpdfstring{$\wl$}{WL} on surface-embeddable graphs.} The expressivity of $\wl$ has long been studied on graph classes defined by surface embeddability~\citep{grohe2000embeddable}. 
The $\wl$-dimension of planar graphs is at most $3$~\citep{kiefer2019planar}, while graphs of bounded genus admit a dimension bound linear in their genus~\citep{grohe2019genus}. The tractability of graph isomorphism on such graph classes has inspired architectures specialized to abstract planar~\citep{dimitrov2023plane} and outerplanar graphs~\citep{bause2025outerplanar}. 
In these cases, however, only the abstract graph is given: the embedding is not part of the input and thus non-equivalent embeddings of the same graph cannot be distinguished.

\textbf{Topological deep learning.} Topological deep learning combines methods from topological data analysis and machine learning~\citep{papamarkou2024position,hajij2022topological}. One line of work augments graph representations using persistent homology~\citep{hofer2020graph,zhao2020persistence,horn2022togl}.
Other approaches develop neural architectures for higher-order domains, including simplicial~\citep{ebli2020simplicial,bodnar2021simplicial} and cellular complexes~\citep{bodnar2021cellular}. \citet{eitan2025blindspots} show that standard higher-order message passing can fail to distinguish complexes differing in fundamental topological properties, while \citet{akbari2026logical} characterize higher-dimensional $\wl$ tests on combinatorial complexes through counting logic and pebble games.
These approaches exploit the intrinsic topology of the complex, which is determined by its combinatorics, but they do not consider it as a geometric/topological object embedded in an ambient space (e.g., Euclidean space). Hence, any property of a particular embedding, such as equivalence under \emph{homeomorphism of pairs} (see \Cref{par:emb}), is neglected.
At the other extreme, some architectures incorporate metric coordinates while maintaining Euclidean equivariance~\citep{pmlr-v202-eijkelboom23a,iclr2025_33b47b3d}, thereby retaining metric information beyond the topology of the embedding.

\textbf{Embedded graphs and ordered message passing.} In our work, we focus on graphs cellularly embedded on oriented surfaces.
In particular, the concepts of continuity and homeomorphism of pairs are central: we allow neither edge crossings nor vertices jumping to the other side of an edge within the surface.
The ternary encoding of a rotation system is introduced by \citet{grohe2006testinggraphisomorphismparallel}, but their focus is the descriptive and parallel complexity of graph isomorphism rather than message passing. In our investigation, we rely on both their approach and on a cyclically ordered aggregation. Different GNNs distinguish neighbors through a fixed local numbering of incident edges for combinatorial optimization and expressivity analysis~\citep{sato2019approximation,garg2020limits}. Spiral convolutions, instead, arrange local neighborhoods into fixed sequences on 3D meshes sharing the same connectivity~\citep{bouritsas2019spiral}. On triangle meshes, MeshCNN~\citep{hanocka2019meshcnn} defines convolutions on edges over the ordered edges of their two incident triangles, while HalfedgeCNN~\citep{ludwig2023halfedgecnn} defines them on half-edges.
Also closely related, ChiENN~\citep{gainski2023chienn} introduces a cyclically ordered aggregation derived from the 3D molecular geometry to capture tetrahedral chirality. Unlike ChiENN, MeshCNN and HalfedgeCNN, which order directed bonds, edges and half-edges, our cyclic orders are defined on the vertices and form a rotation system, which by \Cref{thm:edmonds} encodes a cellular embedding, so our tests and expressivity results apply to any embedded graph, not only to molecules or triangle meshes.

\section{Background}\label{sec:back}

This section introduces the necessary background.
We consider \textcolor{pGreen}{closed connected oriented}\footnote{\textcolor{pGreen}{Green marks the assumptions adopted throughout the paper.}} surfaces $\S$ and \textcolor{pGreen}{simple finite undirected} graphs $G=(V,E)$, with \textcolor{pGreen}{$E \neq \varnothing$}, identified with their geometric realizations as $1$-dimensional simplicial complexes.
We assume familiarity with the $\wl$ algorithm and the concept of expressivity used to compare algorithms. Both are reviewed in \Cref{app:wl}.

\textbf{Relational structures and the $\kwl{}$ algorithm.}
A finite relational vocabulary $\xi$ consists of relation symbols $R$ with fixed arities $a(R)$. A finite relational structure with vocabulary $\xi$ is a tuple $\mathcal A = \left\langle V(\mathcal A),(R^\A)_{R\in\xi} \right\rangle$, where $V(\A)$ is a finite set called \emph{universe} or \emph{vertex set} and $R^\A\subseteq V(\mathcal A)^{a(R)}$. In particular, a graph is a relational structure with a single binary relation. An isomorphism between two relational structures with the same relational vocabulary is a bijection between the respective vertex sets that preserves every relation in both directions.
Writing $[k]=\{1,\ldots,k\}$, the \emph{atomic type} of a tuple $\bar v=(v_1,\ldots,v_k)\in V(\A)^k$ is the Boolean vector
$$
\atp_\A(\bar v)\coloneqq \left( \bigl(\mathbbm 1[v_i=v_j]\bigr)_{i,j\in[k]}, \bigl(\mathbbm 1[(v_{i_1},\ldots,v_{i_r})\in R^\A]\bigr)_{ \substack{R\in\xi,\ r=a(R)\\(i_1,\ldots,i_r)\in[k]^r}} \right).
$$ 
Thus, it records all equalities and relation instances among the entries of $\bar v$ (indices may repeat). We denote by $\bar v[i\leftarrow w]$ the tuple obtained from $\bar v$ by replacing $v_i$ with $w$. The $k$-dimensional Weisfeiler--Leman algorithm ($\kwl{}$)\footnote{In the literature, this version of the algorithm is also known as Folklore $\kwl{}$.} initializes the colors of the $k$-tuples as $c_{\bar v}^{(0)}=\atp_\A(\bar v)$ and uses the following aggregation and update rules:
\[
\M^{(t)}(\bar v)
=
\msetbig{
\left(
\atp_\A(\bar v,w),
\bigl(c_{\bar v[i\leftarrow w]}^{(t)}\bigr)_{i=1}^k
\right)
:
w\in V(\mathcal A)
}, \qquad
c_{\bar v}^{(t+1)}
=
\hash\left(
c_{\bar v}^{(t)},
\M^{(t)}(\bar v)
\right).
\]

Writing $c_{\bar v}$ for the stable color, we define $\kwl{}(\mathcal A) \coloneqq \mset{c_{\bar v}:\bar v\in V(\mathcal A)^k}$ and write $\mathcal A \equiv_{\kwl{}} \mathcal B$ if $\kwl{}(\mathcal A) = \kwl{}(\mathcal B)$. We say that $\kwl{}$ distinguishes $\mathcal{A}$ and $\mathcal{B}$ if $\mathcal A \not\equiv_{\kwl{}} \mathcal B$.
Specializing to graphs and to $k=1$, the resulting $\kwl{1}$ has the same graph-distinguishing power as the $\wl$ algorithm.
We also define the \emph{count-free} variant $\kwl{}_{cf}$, which replaces each multiset with its underlying set and is at most as expressive as its counting counterpart.
The terminology used above is recalled in~\Cref{app:wl}.

\begin{remark}\label{rem:wl-def}
The term $\atp_\A(\bar v,w)$ that records the atomic type of the $(k+1)$-tuple $(\bar v,w)$ is commonly omitted in related work.
Indeed, when every relation has arity at most $k$, the aggregate containing $\atp_\A(\bar v,w)$ is determined by the current color and the same aggregate without $\atp_\A(\bar v,w)$, and therefore it carries no additional information. We keep it to account for relations of arity $k+1$. In particular, the term is necessary to establish the equivalence between $\wl$ and $1$-$\wl$.
\end{remark}

We say that $\kwl{}$ \emph{identifies} $\mathcal{A}$ if it distinguishes $\mathcal{A}$ from every non-isomorphic relational structure over the same vocabulary. We say that $\kwl{}$ is \emph{complete} on a class $\mathfrak{C}$ if it distinguishes any two non-isomorphic members of $\mathfrak{C}$. It follows that if $\kwl{}$ identifies every member of $\mathfrak{C}$, then it is complete on $\mathfrak{C}$.
We extend the notion of $\wl$-dimension for graph classes introduced by~\citet{grohe2017descriptive} to classes of arbitrary relational structures.

\begin{definition}
    The \emph{$\wl$-dimension} of a class $\mathfrak{C}$ of relational structures over a common vocabulary is the least $k$ such that $\kwl{}$ identifies every member of $\mathfrak{C}$, or $\infty$ if no such $k$ exists.
\end{definition}

\textbf{The pebble game.}
Let $\A$ and $\B$ be relational structures with the same relational vocabulary $\xi$, and let $k\geq1$. The $k$-pebble Ehrenfeucht--Fra\"iss\'e game, denoted $\EF^k(\A,\B)$, is played by two players, \emph{Spoiler} and \emph{Duplicator}, with pebbles $p_1,\ldots,p_k$. Each pebble has two copies, one reserved for $\A$ and one for $\B$. Initially, no pebble is placed. Each round consists of two moves:
\begin{enumerate}[nosep,leftmargin=*]
    \item Spoiler chooses an index $i\in[k]$ and a structure $\mathcal C\in\{\A,\B\}$, and places the $\mathcal C$-copy of $p_i$ on an element of $V(\mathcal C)$, repositioning it if necessary.
    \item Duplicator places the other copy of $p_i$ on an element of the other structure, likewise repositioning it if necessary.
\end{enumerate}
Distinct pebbles may occupy the same element. If $p_i$ has been placed, let $x_i\in V(\A)$ and $y_i\in V(\B)$ denote the positions of its two copies. Duplicator has a \emph{winning strategy} in $\EF^k(\A,\B)$ if Duplicator can ensure that, after every round, the correspondence $\{(x_i,y_i):p_i\text{ is placed}\}$ is a partial isomorphism between $\A$ and $\B$. Explicitly, for all placed pebbles $p_i,p_j$, $x_i=x_j\iff y_i=y_j$, and, for every $R\in\xi$ and every $(i_1,\ldots,i_{a(R)})$ tuple of placed indices, we have $(x_{i_1},\ldots,x_{i_{a(R)}})\in R^\A
\iff
(y_{i_1},\ldots,y_{i_{a(R)}})\in R^\B$, where indices may repeat. Spoiler has a \emph{winning strategy} if Spoiler can force a violation of these conditions after finitely many rounds.

The following result establishes the connection between pebble games and WL.
\begin{theorem}[\citealp{immerman1999descriptive,cai1992}]\label{thm:pebble_wl}
Let $\A$ and $\B$ be two relational structures with the same vocabulary and let $k\geq1$. If Spoiler has a winning strategy in $\EF^{k+1}(\A,\B)$, then $\kwl{}_{cf}$ (and therefore $\kwl{}$) distinguishes $\A$ and $\B$.
\end{theorem}

\textbf{Embeddings.}\label{par:emb}
An \emph{embedding} of $G$ on $\S$ is a continuous injective map $\Gamma \colon G\hookrightarrow \S$ that is a homeomorphism onto its image. We write $(G,\Gamma)$ for an embedded graph $\Gamma(G)\subset \S$.
An embedding is \emph{cellular} if every connected component of $\S\setminus\Gamma(G)$ is homeomorphic to an open disk. These components are called \emph{faces}. We work exclusively with \textcolor{pGreen}{cellular} embeddings, as they allow us to recover the surface just from the local embedding information\footnote{Note that our approaches cover planar embeddings, as they are equivalent to embeddings on the sphere.}. As a consequence of cellularity, all our graphs are \textcolor{pGreen}{connected}. Two graphs $G$ and $G'$ embedded on $\S$ and $\S'$ via $\Gamma$ and $\Gamma'$, respectively, are \emph{homeomorphic as pairs}, written $(G,\Gamma) \isoh (G',\Gamma')$, if there exists an abstract isomorphism $\varphi\colon G \to G'$ and a homeomorphism $h\colon \S \to \S'$ such that $h \circ \Gamma = \Gamma' \circ \varphi$. A homeomorphism of pairs is \emph{orientation-preserving}, written $(G,\Gamma) \isohp (G',\Gamma')$, if the ambient homeomorphism $h$ preserves the orientations of $\S$ and $\S'$.

\textbf{Rotation Systems.}
A \emph{rotation system} for a simple graph $G=(V,E)$ is a family $\pi=(\pi_v)_{v\in V}$, where each $\pi_v$ specifies a cyclic order on the neighborhood $N(v)$. We also view $\pi_v$ as the cyclic permutation mapping each neighbor to its successor in this order, and write $(G,\pi)$ for the graph equipped with its rotation system. $(G,\pi)$ and $(G',\pi')$ are \emph{equivalent}, written $(G,\pi)\isor(G',\pi')$, if there exists a graph isomorphism $\varphi\colon G\to G'$ such that $\pi'_{\varphi(v)}\bigl(\varphi(u)\bigr)=\varphi\bigl(\pi_v(u)\bigr)$ for every $v\in V(G)$ and $u\in N(v)$ (we say that $\varphi$ \emph{commutes} with $\pi$ and $\pi'$).
Given an embedding $(G,\Gamma)$ on a closed oriented surface $\S$, the orientation of $\S$ induces a cyclic order on the neighbors of each vertex, and hence an \emph{induced rotation system} $\pi$. The following theorem allows us to use rotation systems to fully capture cellular embeddings up to orientation-preserving homeomorphisms of pairs.

\begin{theorem}[{\citealp{edmonds1960combinatorial,gross1987topological}}]\label{thm:edmonds}
Every rotation system of a connected graph $G$ is induced by a cellular embedding of $G$ on a closed connected oriented surface. Moreover, if $\Gamma\colon G\hookrightarrow\S$ and $\Gamma'\colon G'\hookrightarrow\S'$ are cellular embeddings with induced rotation systems $\pi$ and $\pi'$, then
\[
(G,\pi)\isor(G',\pi')
\iff
(G,\Gamma)\isohp(G',\Gamma').
\]
\end{theorem}

It follows that $\pi$ determines the ambient surface up to homeomorphism, allowing us to represent an embedded graph by $(G,\pi)$, omitting $\S$. We use two additional representations of $(G,\pi)$.

\begin{itemize}[nosep,leftmargin=*]
    \item The \emph{rotation structure} is a relational structure $\RR\coloneqq \langle V,E,T\rangle$, where $E(x,y)\iff xy\in E(G)$ and $T(v,u,w) \iff \pi_v(u)=w$.
    \item Let $D=\{(u,v):uv\in E(G)\} \cup \{(v,u):uv\in E(G)\}$ be the set of oriented edges, called \emph{darts}, where $u$ and $v$ are the \emph{tail} and the \emph{head}, respectively. Define the permutations $\sigma,\tau\colon D\to D$ by $\sigma(u,v)=(u,\pi_u(v))$ and $\tau(u,v)=(v,u)$: they map each dart to the cyclic successor around the tail and to its reverse, respectively. The \emph{dart structure} is a relational structure $\D\coloneqq\langle D,R_\sigma,R_\tau\rangle$, where $R_\sigma(d,e)\iff\sigma(d)=e$ and $R_\tau(d,e)\iff\tau(d)=e$.
\end{itemize}
The following lemma shows that the three representations are equivalent.
\begin{restatable}[]{lemma}{lemrotdart}
\label{prop:rotation-encodings}
\label{lem:representations}
Let $(G,\pi)$ and $(G',\pi')$ be two embedded graphs, with associated relational structures $\RR,\D$ and $\RR',\D'$, respectively. Then $ (G,\pi)\isor(G',\pi')
\iff
\RR\cong\RR'
\iff
\D\cong\D'. $
\end{restatable}

\Cref{thm:edmonds} reduces a topological notion to a combinatorial one. \Cref{prop:rotation-encodings}, in turn, allows us to represent an embedded graph $(G,\pi)$ as a relational structure: its rotation structure $\RR$ or, equivalently, its dart structure $\D$. We rely on these three equivalent representations throughout the rest of the paper.

\section{The Cyclic Weisfeiler--Leman Test}\label{sec:cwl}

As discussed in the previous section, embedded graphs can be described by their rotation systems.
In this section, we use this combinatorial representation to adapt the $\wl$ algorithm, the standard upper bound on the expressive power of message-passing GNNs~\citep{xu2019how}, to embedded graphs.
We introduce the \emph{Cyclic Weisfeiler--Leman} ($\cwl$), a color refinement algorithm that aggregates the neighbors of each vertex in their cyclic order. We establish its basic properties and outline the proof of our main expressivity result: $\cwl$ identifies all embedded trees.

A classical result states that $\wl$ identifies all trees~\citep{immerman1990,arvind2015graph}. We will show that proving the analogous result for embedded trees requires more effort. At the same time, the embedded setting is combinatorially richer than the abstract one: equipping a tree with cyclic orders at its vertices produces far more isomorphism classes\footnote{For $n=10,20,30$, the numbers of abstract trees are respectively in the order of $10^2$, $10^5$, and $10^{10}$, whereas the corresponding numbers of embedded trees are $10^2$, $10^7$, and $10^{13}$~\citep{harary1973graphical}.}.
Our result shows that incorporating these local cyclic orders into $\wl$, by replacing the multiset of neighbor colors with their cyclically ordered tuple, yields an invariant that identifies every embedded tree.

\begin{definition}\label{def:twlc}
Let $(G,\pi)$ be an embedded graph. Starting from a constant coloring $c_v^{(0)}=c^{(0)}$ on the vertices $v\in V(G)$, the \emph{Cyclic Weisfeiler--Leman} ($\cwl$) algorithm iteratively sets
\[
c_v^{(t+1)}
=
\hash\left(
c_v^{(t)},
(c_{v_1}^{(t)},\ldots,c_{v_d}^{(t)})_\sim
\right),
\]
where $d=\deg(v)$, the degree of node $v$, $\hash$ is an injective map to a color, as described in \Cref{app:wl}, and $v_1,\ldots,v_d$ are the neighbors of $v$ in the cyclic order $\pi_v$. $(\cdot)_\sim$ denotes equivalence under cyclic shifts, i.e., $(a_1,\ldots,a_d)_\sim = (a_{j+1},\ldots,a_d,a_1,\ldots,a_j)_\sim$ for every $0\leq j<d$.
\end{definition}

\colorlet{ballv}{pPurple}
\colorlet{ballB}{pGreen}
\colorlet{fbg}{pGold!30}   %
\tikzset{
  vtx/.style={circle,fill=black,inner sep=1.1pt},
  ge/.style ={line width=0.7pt},
  ball/.style={line width=1.2pt},
  lb/.style ={font=\small, inner sep=2pt, text height=1.75ex, text depth=0.35ex},
}
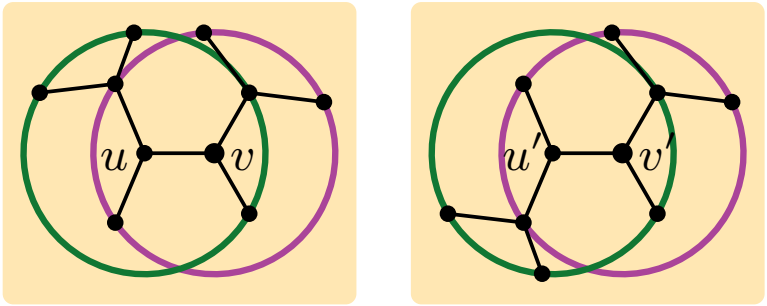
\begin{wrapfigure}[13]{r}{0.36\textwidth}
\vspace*{0.7\baselineskip}
\vspace*{-\intextsep}
\centering
\begin{tikzpicture}[scale=0.40]
\fill[fbg,rounded corners=2pt] (-3.5,-2.5) rectangle (2.35,2.5);   %
\fill[fbg,rounded corners=2pt] (3.25,-2.5) rectangle (9.1,2.5);     %
\begin{scope}[rotate=-30]
  \coordinate (v)  at (0,0);
  \coordinate (w)  at ( 90:1.1547);
  \coordinate (u)  at (210:1.1547);
  \coordinate (z)  at (330:1.1547);
  \coordinate (l2) at ( 55:2);   \coordinate (l1) at (125:2);
  \coordinate (x)  at (175:2);   \coordinate (p)  at (245:2);
  \path (u) ++(125:2) coordinate (q);
  \path (u) ++(180:2) coordinate (r);

  \draw[ball,ballv] (v) circle (2);
  \draw[ball,ballB] (u) circle (2);

  \draw[ge] (v)--(w) (v)--(u) (v)--(z)
            (w)--(l1) (w)--(l2)
            (u)--(x)  (u)--(p) (x)--(q) (x)--(r);

    \foreach \n in {w,u,z,l1,l2,x,p,q,r} \node[vtx] at (\n) {};
    \node[vtx,inner sep=1.35pt] at (v) {};
\end{scope}
\node[lb,right=0.8pt] at (v) {$v$};
\node[lb,left=0.8pt]  at (u) {$u$};

\begin{scope}[shift={(6.75,0)},rotate=-30]
  \coordinate (vp)  at (0,0);
  \coordinate (wp)  at ( 90:1.1547);
  \coordinate (up)  at (210:1.1547);
  \coordinate (zp)  at (330:1.1547);
  \coordinate (l2p) at ( 55:2);   \coordinate (l1p) at (125:2);
  \coordinate (sp)  at (175:2);   %
  \coordinate (yp)  at (245:2);   %
  \path (up) ++(240:2) coordinate (mp);
  \path (up) ++(295:2) coordinate (np);

  \draw[ball,ballv] (vp) circle (2);
  \draw[ball,ballB] (up) circle (2);

  \draw[ge] (vp)--(wp) (vp)--(up) (vp)--(zp)
            (wp)--(l1p) (wp)--(l2p)
            (up)--(sp)  (up)--(yp) (yp)--(mp) (yp)--(np);

    \foreach \n in {wp,up,zp,l1p,l2p,sp,yp,mp,np} \node[vtx] at (\n) {};
    \node[vtx,inner sep=1.35pt] at (vp) {};
\end{scope}
\node[lb,right=0.8pt] at (vp) {$v'$};
\node[lb,left=-0.8pt]  at (up) {$u'$};

\end{tikzpicture}
\caption{Example of non-equivalent embedded $3$-balls, rooted at $v,v'$ with $c_v^{(3)}=c_{v'}^{(3)}$. The radius-$2$ balls are equivalent, together with their intersections, but these local equivalences do not extend to the $3$-balls.}
\label{fig:cube_a}
\end{wrapfigure}

The fundamental difference from the usual $\wl$ algorithm is the aggregation: the unordered multiset of neighbor colors is replaced by their tuple, cyclically ordered according to the embedding. The basic properties of $\cwl$ are summarized in the following proposition, proofs are deferred to~\Cref{app:twlc}.
\begin{proposition}
    The following hold:
    \begin{enumerate}[label=(\roman*),nosep,leftmargin=*]
    \item At every iteration, $\cwl$ refines $\wl$, assuming the same constant initial coloring.
    \item $\cwl$ stabilizes. Writing $c_v$ for the stable color, we define $\cwl(G,\pi) \coloneqq \mset{c_v: v\in V(G)}$. We write $(G,\pi)\equiv_{\cwl}(G',\pi')$ if $\cwl(G,\pi)=\cwl(G',\pi')$.
    \item $\cwl$ is invariant under embedding equivalence: if $(G,\pi)\isor(G',\pi')$, then $\cwl(G,\pi)=\cwl(G',\pi')$.
\end{enumerate}
\end{proposition}

\begin{restatable}{theorem}{thmcwltrees}\label{thm:tree-complete}
    Let $(T,\pi)$ and $(G,\pi')$ be two embedded graphs, where $T$ is a tree. Then
    \[
    (T,\pi)\equiv_{\cwl}(G,\pi')
    \iff
    (T,\pi)\isor(G,\pi').
    \]
\end{restatable}

Although~\Cref{thm:tree-complete} is a direct analog of the corresponding result for $\wl$ on trees, its proof is non-trivial and requires significant effort.
For ordinary $\wl$ on abstract trees, the color of a vertex $v$ after $t$ iterations determines its $t$-ball, which is defined as the subgraph induced by the vertices at distance at most $t$ from $v$. 
This relies on the fact that a $t$-ball of a node is uniquely determined by the $(t-1)$-balls of its neighbors. In the presence of symmetries, the same argument may fail in the embedded setting, because different cyclic-shift alignments are possible between the smaller balls, producing non-equivalent embedded $t$-balls (see~\Cref{fig:cube_a}).
We resolve this ambiguity using \emph{eccentricity}, i.e., the maximum distance from a vertex to any other vertex, to identify the parent's position in the stable cyclic tuple.

\begin{proof}[Proof sketch of~\Cref{thm:tree-complete}]
A simple counting argument shows that $G$ is itself a tree (\Cref{cor:cwl-identifies-trees}).
For two embedded trees, the proof rests on two intermediate results. First, for trees, the stable $\wl$ color of a vertex determines its eccentricity.
Second, eccentricity strictly increases along every path moving away from the central vertices.
Together, these results imply a key structural fact: each non-central vertex can identify its parent, its unique neighbor on the path to the tree center, by its color.
This fixes a starting point for the cyclic order, allowing us to determine the cyclic-shift alignment and to construct the isomorphism that preserves the rotation system.
\end{proof}

Given the analogy with $\wl$, a natural question arises: can $\cwl$ distinguish larger classes of embedded graphs? And if not, are higher-dimensional versions of our approach more powerful? \Cref{fig:express_b} shows a simple example of two non-equivalent embedded planar graphs that $\cwl$ fails to distinguish.
On the other hand, higher-dimensional variants of $\cwl$ are not straightforward to define, as there is no obvious way to extend cyclic aggregation to tuples of vertices.
Therefore, as mentioned in~\Cref{sec:back}, in the next section we switch from $(G,\pi)$ to the relational structures $\RR$ and $\D$.

\section{The Topological Weisfeiler--Leman Tests}\label{sec:twl}

To overcome the discussed limitations of $\cwl$, we introduce our higher-dimensional \emph{Topological Weisfeiler--Leman} ($\twl$) algorithms based on the representation of embedded graphs as relational structures.
We show that $k$-$\twl$ identifies all embedded graphs at dimension $k=3$ on rotation structures and at dimension $k=2$ on dart structures, revealing a fundamental difference from abstract graphs, for which no fixed dimension makes $\kwl{}$ complete~\citep{cai1992}.
From a complexity perspective, on an embedded graph with $n$ vertices and $m$ edges, the running times\footnote{In the optimized implementation by~\citet{immerman2019k}, see~\Cref{sec:twlr}.} of $3$-$\twl$ on its rotation structure and $2$-$\twl$ on its dart structure are $O(n^4\log n)$ and $O(m^3\log m)$, respectively, making the former more efficient on dense graphs and the latter on sparse graphs.

\subsection{The \texorpdfstring{$\wl$}{WL} on the Rotation Structure}\label{sec:twlr}

\colorlet{ballv}{pWine}

\colorlet{ballv}{pWine}
\colorlet{ballA}{pGreen}
\colorlet{ballB}{pGold}
\colorlet{ballC}{pIndigo}
\tikzset{
  vtx/.style={circle,fill=black,inner sep=1.1pt},
  ge/.style ={line width=0.7pt},
  ball/.style={line width=0.9pt},
  lb/.style ={font=\small, inner sep=2pt,
              text height=1.75ex, text depth=0.35ex},
}
\colorlet{fA}{pRose!40}
\colorlet{fB}{pCyan!40}
\colorlet{fC}{pTeal!40}
\colorlet{fD}{pGold!30}
\colorlet{fE}{pPurple!40}
\colorlet{fF}{pIndigo!40}

\colorlet{bloodred}{pWine}
\colorlet{deepgreen}{pGreen}

\tikzset{
  pvtx/.style={circle, fill=black, inner sep=0.85pt},
  idarr/.style={line width=1.1pt, postaction={decorate},
                decoration={markings,
                  mark=at position 0.5 with {\arrow{Stealth[length=6pt,width=5pt]}}}},
}

\colorlet{degone}{pGold}
\colorlet{purpv}{pPurple}
\colorlet{fbg}{pCyan!40}
\colorlet{faceblue}{pCyan!40}
\tikzset{
  vone/.style={circle, draw=black, line width=0.3pt, fill=degone, inner sep=0pt, minimum size=4.4pt},
  vbig/.style={circle, draw=black, line width=0.3pt, fill=purpv,  inner sep=0pt, minimum size=5.6pt},
}

\begin{figure}[t]
\centering
\begin{tikzpicture}[scale=0.35]

\begin{scope}[shift={(2.04,0)}, xscale=0.96, yscale=0.54, rotate=90]
  \fill[fbg,rounded corners=2pt] (-4.75,-2.05) rectangle (4.75,2.05);

  \coordinate (b)  at (-2.500, 0.000);
  \coordinate (a)  at ( 0.000, 0.000);
  \coordinate (c)  at ( 2.500, 0.000);
  \coordinate (a1) at (-1.311,-0.918);   \coordinate (a2) at ( 0.000,-1.600);
  \coordinate (a3) at ( 1.311,-0.918);   \coordinate (a4) at ( 1.311, 0.918);
  \coordinate (a5) at ( 0.000, 1.600);   \coordinate (a6) at (-1.311, 0.918);
  \coordinate (b1) at (-3.919, 0.919);   \coordinate (b2) at (-3.919,-0.919);
  \coordinate (c1) at ( 3.919,-0.919);   \coordinate (c2) at ( 3.919, 0.919);

  \fill[fbg,rounded corners=2pt] (-4.8,-2.1) rectangle (4.8,2.1);

  \draw[ge] (a)--(b) (a)--(c)
            (a)--(a1) (a)--(a2) (a)--(a3) (a)--(a4) (a)--(a5) (a)--(a6)
            (b)--(b1) (b)--(b2) (c)--(c1) (c)--(c2);

  \foreach \n in {a1,a2,a3,a4,a5,a6,b1,b2,c1,c2} \node[vtx] at (\n) {};
  \foreach \n in {a,b,c}                          \node[vtx] at (\n) {};
\end{scope}

\begin{scope}[shift={(7.28,0)}, xscale=0.96, yscale=0.54, rotate=90]
  \fill[fbg,rounded corners=2pt] (-4.75,-2.05) rectangle (4.75,2.05);

  \coordinate (y)  at (-2.500, 0.000);
  \coordinate (x)  at ( 0.000, 0.000);
  \coordinate (z)  at ( 2.500, 0.000);
  \coordinate (x1) at (-1.028,-1.226);   \coordinate (x2) at ( 1.028,-1.226);
  \coordinate (x3) at ( 1.028, 1.226);   \coordinate (x4) at (-1.028, 1.226);
  \coordinate (y1) at (-3.000, 1.300);   \coordinate (y2) at (-4.300, 0.000);
  \coordinate (y3) at (-3.000,-1.300);
  \coordinate (z1) at ( 3.000,-1.300);   \coordinate (z2) at ( 4.300, 0.000);
  \coordinate (z3) at ( 3.000, 1.300);

  \fill[fbg,rounded corners=2pt] (-4.8,-2.1) rectangle (4.8,2.1);

  \draw[ge] (x)--(y) (x)--(z)
            (x)--(x1) (x)--(x2) (x)--(x3) (x)--(x4)
            (y)--(y1) (y)--(y2) (y)--(y3)
            (z)--(z1) (z)--(z2) (z)--(z3);

  \foreach \n in {x1,x2,x3,x4,y1,y2,y3,z1,z2,z3} \node[vtx] at (\n) {};
  \foreach \n in {x,y,z}                          \node[vtx] at (\n) {};
\end{scope}

\begin{scope}[shift={(14.13,0)}, xscale=0.78, yscale=0.65]
  \coordinate (q1) at (-1.6,-1.4);  \coordinate (q2) at ( 1.6,-1.4);
  \coordinate (q3) at ( 1.6, 1.4);  \coordinate (q4) at (-1.6, 1.4);
  \coordinate (qt) at ( 0.0, 3.0);  \coordinate (qs) at ( 0.0,-3.0);

  \fill[fD,rounded corners=2pt] (-2.6,-4) rectangle (2.6,4);   %
  \fill[fB] (q1)--(q2)--(q3)--(q4)--cycle;                 %
  \fill[fC] (q4)--(qt)--(q3)--cycle;                       %
  \fill[fA] (q1)--(qs)--(q2)--cycle;                       %

  \draw[ge] (q1)--(q2)--(q3)--(q4)--cycle
            (q4)--(qt)--(q3) (q1)--(qs)--(q2);
  \foreach \n in {q1,q2,q3,q4,qt,qs} \node[vtx] at (\n) {};
\end{scope}

\begin{scope}[shift={(19.4,0)}, xscale=0.78, yscale=0.65]
  \coordinate (q1p) at (-1.6,-2.5);  \coordinate (q2p) at ( 1.6,-2.5);
  \coordinate (q3p) at ( 1.6, 1.4);  \coordinate (q4p) at (-1.6, 1.4);
  \coordinate (qtp) at ( 0.0, 3.0);  \coordinate (qsp) at ( 0.0,-0.9);

  \fill[fD,rounded corners=2pt] (-2.6,-4) rectangle (2.6,4);   %
  \fill[fB] (q1p)--(q2p)--(q3p)--(q4p)--cycle;             %
  \fill[fC] (q4p)--(qtp)--(q3p)--cycle;                    %
  \fill[fA] (q1p)--(qsp)--(q2p)--cycle;                    %

  \draw[ge] (q1p)--(q2p)--(q3p)--(q4p)--cycle
            (q4p)--(qtp)--(q3p) (q1p)--(qsp)--(q2p);
  \foreach \n in {q1p,q2p,q3p,q4p,qtp,qsp} \node[vtx] at (\n) {};
\end{scope}

\begin{scope}[scale=0.65,shift={(40.94,0)}]
  \coordinate (n1) at ( 3.00, 3.00);  \coordinate (n2) at (-3.00, 3.00);
  \coordinate (n4) at (-3.00,-3.00);  \coordinate (n3) at ( 3.00,-3.00);
  \coordinate (n5) at ( 1.35, 1.35);  \coordinate (n6) at (-1.35, 1.35);
  \coordinate (n8) at (-1.35,-1.35);  \coordinate (n7) at ( 1.35,-1.35);

  \fill[fA,rounded corners=2pt] (-4,-4) rectangle (4,4);
  \fill[fB] (n1)--(n5)--(n6)--(n2)--cycle;   %
  \fill[fC] (n2)--(n6)--(n8)--(n4)--cycle;   %
  \fill[fD] (n3)--(n4)--(n8)--(n7)--cycle;   %
  \fill[fF] (n1)--(n3)--(n7)--(n5)--cycle;   %
  \fill[fE] (n5)--(n7)--(n8)--(n6)--cycle;   %

  \draw[ge] (n1)--(n2)--(n4)--(n3)--cycle;
  \draw[ge] (n5)--(n6)--(n8)--(n7)--cycle;
  \draw[ge] (n1)--(n5) (n2)--(n6) (n4)--(n8) (n3)--(n7);

  \foreach \n in {n1,n2,n3,n4,n5,n6,n7,n8} \node[vtx] at (\n) {};

  \node[lb,above right=-1pt] at (n1) {};
  \node[lb,above left=-1pt]  at (n2) {};
  \node[lb,below left=-1pt]  at (n4) {};
  \node[lb,below right=-1pt] at (n3) {};
  \node[lb,below left=-1pt]  at (n5) {};
  \node[lb,below right=-1pt] at (n6) {};
  \node[lb,above right=-1pt] at (n8) {};
  \node[lb,above left=-1pt]  at (n7) {};
\end{scope}

\begin{scope}[scale=0.65,shift={(47.94,-3)}]

  \begin{scope}
    \clip (0,0) rectangle (6,6);
    \foreach \fc/\cx/\cy in {fA/2.5/2.8, fB/5.5/2.8, fC/2.5/5.8, fD/5.5/5.8}{
      \foreach \dx in {-6,0}{
        \foreach \dy in {-6,0}{
          \fill[\fc,shift={({\cx+\dx},{\cy+\dy})}]
            (-1,-1)--(-2,1)--(-1,2)--(1,1)--(2,-1)--(1,-2)--cycle;
        }}}
  \end{scope}

  \draw[idarr,bloodred]  (0,0)--(6,0);
  \draw[idarr,bloodred]  (0,6)--(6,6);
  \draw[idarr,deepgreen] (0,0)--(0,6);
  \draw[idarr,deepgreen] (6,0)--(6,6);

  \node[lb,bloodred]  at (3,-0.5) {$a$};
  \node[lb,bloodred]  at (3, 7) {$a$};
  \node[lb,deepgreen] at (-0.5,3) {$b$};
  \node[lb,deepgreen] at ( 6.5,3) {$b$};

  \coordinate (m1) at (1.500,1.800);  \coordinate (m7) at (4.500,1.800);
  \coordinate (m6) at (1.500,4.800);  \coordinate (m4) at (4.500,4.800);
  \coordinate (m2) at (0.500,3.800);  \coordinate (m8) at (3.500,3.800);
  \coordinate (m5) at (0.500,0.800);  \coordinate (m3) at (3.500,0.800);

  \draw[ge] (m1)--(m2) (m1)--(m5) (m1)--(m3)
            (m7)--(m8) (m7)--(m3)
            (m6)--(m2) (m6)--(m8) (m4)--(m8);
  \draw[ge,] (m7)--(6,1.050);   \draw[ge,] (0,1.050)--(m5);
  \draw[ge,] (m4)--(6,4.050);   \draw[ge,] (0,4.050)--(m2);
  \draw[ge,] (m6)--(0.900,6);   \draw[ge,] (0.900,0)--(m5);
  \draw[ge,] (m4)--(3.900,6);   \draw[ge,] (3.900,0)--(m3);

  \foreach \n in {m1,m2,m3,m4,m5,m6,m7,m8} \node[vtx] at (\n) {};

  \foreach \c in {(0,0),(6,0),(0,6),(6,6)} \node[pvtx] at \c {};
  \node[lb,below left=-1pt]  at (0,0) {$P$};
  \node[lb,below right=-1pt] at (6,0) {$P$};
  \node[lb,above left=-1pt]  at (0,6) {$P$};
  \node[lb,above right=-1pt] at (6,6) {$P$};

  \node[lb,above right=-1pt] at (m1) {};
  \node[lb,above right=-1pt] at (m7) {};
  \node[lb,above right=-1pt] at (m6) {};
  \node[lb,above right=-1pt] at (m4) {};
  \node[lb,above left=-1pt]  at (m2) {};
  \node[lb,below left=-1pt]  at (m8) {};
  \node[lb,above left=-1pt]  at (m5) {};
  \node[lb,below left=-1pt]  at (m3) {};
\end{scope}

\node[font=\small,anchor=east] at (-0.33,0)  {(a)};
\node[font=\small,anchor=east] at (11.75,0) {(b)};
\node[font=\small,anchor=east] at (23.71,0) {(c)};

\end{tikzpicture}
\caption{(a) Two non-equivalent embedded trees that $\ktwld{1}$ fails to distinguish. (b) Two non-equivalent embeddings of the same planar graph that are distinguished by $\ktwld{1}$ and not by $\cwl$. (c) A planar and a toroidal embedding of the cube $Q_3$ that are not distinguished by $\ktwlr{2}$.}\label{fig:cube_gluing}
\sublabel{fig:express_a}\sublabel{fig:express_b}\sublabel{fig:express_c}
\end{figure}
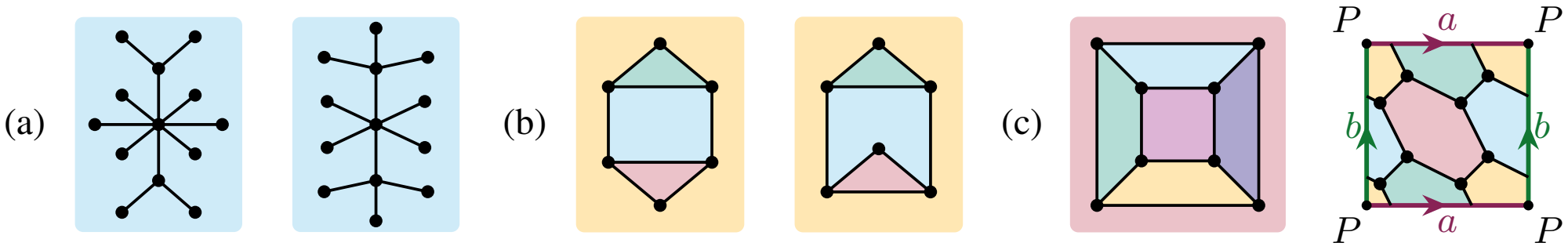

We rely on the rotation structure $\RR$ and write $\ktwlr{}$ ($\ktwlr{}_{cf}$) for $\kwl{}$ ($\kwl{}_{cf}$) operating on $\RR$. 
\citet{grohe2006testinggraphisomorphismparallel} studied this algorithm from a circuit-complexity perspective. Using the relationship between $\kwl{}$ and pebble games from \cref{thm:pebble_wl}, they show that $\ktwlr{4}$ distinguishes all embedded graphs, i.e., Spoiler has a winning strategy in the $5$-pebble game. We improve their result and prove that $\ktwlr{3}$ is equally expressive, by presenting a new winning strategy for Spoiler using $4$ pebbles.

\begin{restatable}{theorem}{thmfourpebbles}\label{thm:4_peb}
Let $\RR=\langle V,E,T\rangle$ and $\RR'=\langle V',E',T'\rangle$ be two non-isomorphic rotation structures and let $m=\min\{\abs{E},\abs{E'}\}$. Then, Spoiler has a winning strategy in the 4-pebble game $\EF^4(\RR,\RR')$ using at most $4m+2$ rounds.
\end{restatable}

By \cref{thm:pebble_wl}, it then follows as a corollary that $\ktwlr{3}$ is complete for embedded graphs.

\begin{corollary}\label{cor:3wl_complete}
    For any two rotation structures $\RR$ and $\RR'$,
    \[
    \RR\equiv_{\ktwlr{3}} \RR'
    \iff
    \RR\equiv_{\ktwlr{3}_{\mathrm{cf}}} \RR'
    \iff
    \RR \iso \RR'.
    \]
\end{corollary}

We note that the result by \citet{grohe2006testinggraphisomorphismparallel} using 5 pebbles achieves a Spoiler win in a logarithmic number of rounds, which is essential for their circuit complexity setting, while \Cref{thm:4_peb} requires a linear number of rounds. However, the number of rounds played in the game affects neither the expressivity analysis nor the running time of $\ktwlr{}$, when using the optimized implementation by~\citet{immerman2019k}, which computes the stable coloring in time $O(k^2n^{k+1}\log n)$.
We complement \cref{cor:3wl_complete} by showing that $\ktwlr{2}$ does not distinguish all embedded graphs (see \Cref{app:proptwltight} for the proof).

\begin{restatable}{proposition}{proptwltight}
\label{prop:twltight}
    $\ktwlr{2}$ cannot distinguish the two
    embeddings of the cube in~\Cref{fig:express_c}.
\end{restatable}

The full proof of \cref{thm:4_peb} can be found in \cref{app:proofthm4peb}, along with a generalization in which $\RR'$ can be any relational structure with the same vocabulary (\cref{thm:4_peb_general}), that is, $\ktwlr{3}$ identifies every embedded graph. Together with \cref{prop:twltight}, this shows that the $\wl$-dimension of embedded graphs is exactly $3$.\footnote{Since the universe of $\RR$ is the vertex set,
and $\RR$ simply adds $T$ to the abstract graph $\langle V,E\rangle$,
the $\wl$-dimension of rotation structures is directly comparable to the $\wl$-dimension of graphs. The universe of $\D$, instead, consists of darts, so the $\wl$-dimension of dart structures refers to tuples of darts rather than vertices and is not directly comparable to the $\wl$-dimension of graphs. We therefore refer to the $\wl$-dimension of embedded graphs as that of their rotation structures.}
In the rest of this section, we give an overview of the proof of \cref{thm:4_peb}.

Although in this section we work with the rotation structure, we use the dart formulation to establish a fundamental result underlying the completeness proofs of both this and the next sections.
Let $\W$ be the set of finite words over $\{\sigma,\sigma^{-1},\tau\}$. For $w \in \W$ and a dart $d\in D$, we write $d^w$ for the dart obtained by applying the permutations corresponding to the symbols of $w$ successively from left to right. A word $w$ is a \emph{loop} at dart $d$ if $d^w=d$. Spoiler's winning strategy will be to pick a suitable word $w$ and \emph{trace} it from a starting dart $d$ by iteratively putting pebbles on the endpoints of the dart obtained by applying the next letter from $w$. We will show that Spoiler tracing a word forces all moves by Duplicator. The following lemma shows Spoiler which word to trace.

\begin{restatable}{lemma}{lemmaword}
\label{lem:word}
    Let $\D=\langle D,R_\sigma,R_\tau\rangle$ and $\D'=\langle D',R'_\sigma,R'_\tau\rangle$ be two non-isomorphic dart structures, let $m=\min\{\abs{D},\abs{D'}\}/2$, and let $d_0\in D$ and $d_0'\in D'$. Then, there exists a word $w\in\W$ of length at most $4m-1$ such that $w$ is a loop at exactly one of $d_0$ and $d_0'$.
\end{restatable}

\begin{proof}[Proof sketch of~\Cref{thm:4_peb}]
Spoiler can win the game by first placing pebbles on an arbitrary dart $d$ and then tracing the word $w$ obtained from \cref{lem:word} using 3 pebbles, keeping the fourth pebble on a suitable endpoint of $d$. After tracing $w$, exactly one of $d$ and $d'$ will have an endpoint with the fourth pebble and one of the tracing pebbles placed on it, as $w$ is a loop on exactly one of them. Thus, the pebbles will not form a partial isomorphism, and Spoiler wins. See~\Cref{fig:pebble-trace} for a visualization of the game.
\end{proof}

\colorlet{fA}{pRose!40}
\colorlet{fB}{pCyan!40}
\colorlet{fC}{pTeal!40}
\colorlet{fD}{pGold!30}
\colorlet{fE}{pPurple!40}
\colorlet{fF}{pIndigo!40}
\colorlet{sigred}{pWine}
\colorlet{degone}{pGold}
\colorlet{degbig}{pGreen}
\colorlet{ancv}{pCyan}   %
\colorlet{ballv}{pRose}
\colorlet{ballA}{pGreen}
\colorlet{ballC}{pIndigo}
\colorlet{tyel}{pGold}
\tikzset{
  vtx/.style={circle,fill=black,inner sep=1.1pt},
  ge/.style ={line width=0.7pt},
  lb/.style ={font=\small, inner sep=2pt,
              text height=1.75ex, text depth=0.35ex},
  sig/.style={line width=0.7pt, sigred, -{Stealth[length=4pt,width=3.4pt]}},
  sigbold/.style={line width=1.1pt, sigred, -{Stealth[length=5pt,width=4.2pt]}},
  dart/.style={line width=0.8pt, black!55, -{Stealth[length=4pt,width=3.2pt]}},
  dartbold/.style={line width=1.2pt, black, -{Stealth[length=5pt,width=4pt]}},
}

\tikzset{peb/.style={circle,inner sep=0pt,minimum size=5.2pt,draw=black,line width=0.35pt},
         anc/.style={circle,inner sep=0pt,minimum size=9.4pt,draw=black,line width=0.9pt,fill=none},
         viol/.style={circle,inner sep=0pt,minimum size=15pt,draw=sigred,dashed,line width=0.7pt,fill=none}}
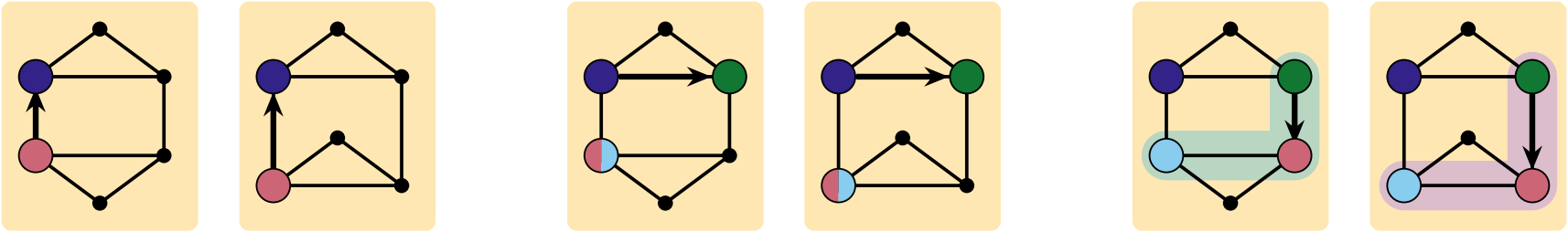
\begin{figure}[t]
\centering
\begin{tikzpicture}[scale=0.2898]
\begin{scope}[shift={(0.00,0)}]
  \fill[fD,rounded corners=2pt] (-2.45,-2.490) rectangle (2.45,3.240);
  \fill[fD] (-1.600,-0.610)--(1.600,-0.610)--(1.600,1.360)--(-1.600,1.360)--cycle;
  \fill[fD] (-1.600,1.360)--(0.000,2.550)--(1.600,1.360)--cycle;
  \fill[fD] (-1.600,-0.610)--(0.000,-1.800)--(1.600,-0.610)--cycle;
  \draw[ge] (-1.600,-0.610)--(1.600,-0.610)--(1.600,1.360)--(-1.600,1.360)--cycle (-1.600,1.360)--(0.000,2.550)--(1.600,1.360) (-1.600,-0.610)--(0.000,-1.800)--(1.600,-0.610);
  \draw[dartbold] (-1.600,-0.334)--(-1.600,1.084);
  \node[vtx] at (-1.600,-0.610) {};
  \node[vtx] at (1.600,-0.610) {};
  \node[vtx] at (1.600,1.360) {};
  \node[vtx] at (-1.600,1.360) {};
  \node[vtx] at (0.000,2.550) {};
  \node[vtx] at (0.000,-1.800) {};
  \fill[ballv] (-1.600,-0.610) circle (0.420);
  \draw[line width=0.35pt,black] (-1.600,-0.610) circle (0.420);
  \fill[ballC] (-1.600,1.360) circle (0.420);
  \draw[line width=0.35pt,black] (-1.600,1.360) circle (0.420);
\end{scope}
\begin{scope}[shift={(5.93,0)}]
  \fill[fD,rounded corners=2pt] (-2.45,-2.490) rectangle (2.45,3.240);
  \fill[fD] (-1.600,-1.360)--(1.600,-1.360)--(1.600,1.360)--(-1.600,1.360)--cycle;
  \fill[fD] (-1.600,1.360)--(0.000,2.550)--(1.600,1.360)--cycle;
  \fill[fD] (-1.600,-1.360)--(0.000,-0.170)--(1.600,-1.360)--cycle;
  \draw[ge] (-1.600,-1.360)--(1.600,-1.360)--(1.600,1.360)--(-1.600,1.360)--cycle (-1.600,1.360)--(0.000,2.550)--(1.600,1.360) (-1.600,-1.360)--(0.000,-0.170)--(1.600,-1.360);
  \draw[dartbold] (-1.600,-0.979)--(-1.600,0.979);
  \node[vtx] at (-1.600,-1.360) {};
  \node[vtx] at (1.600,-1.360) {};
  \node[vtx] at (1.600,1.360) {};
  \node[vtx] at (-1.600,1.360) {};
  \node[vtx] at (0.000,2.550) {};
  \node[vtx] at (0.000,-0.170) {};
  \fill[ballv] (-1.600,-1.360) circle (0.420);
  \draw[line width=0.35pt,black] (-1.600,-1.360) circle (0.420);
  \fill[ballC] (-1.600,1.360) circle (0.420);
  \draw[line width=0.35pt,black] (-1.600,1.360) circle (0.420);
\end{scope}
\begin{scope}[shift={(14.11,0)}]
  \fill[fD,rounded corners=2pt] (-2.45,-2.490) rectangle (2.45,3.240);
  \fill[fD] (-1.600,-0.610)--(1.600,-0.610)--(1.600,1.360)--(-1.600,1.360)--cycle;
  \fill[fD] (-1.600,1.360)--(0.000,2.550)--(1.600,1.360)--cycle;
  \fill[fD] (-1.600,-0.610)--(0.000,-1.800)--(1.600,-0.610)--cycle;
  \draw[ge] (-1.600,-0.610)--(1.600,-0.610)--(1.600,1.360)--(-1.600,1.360)--cycle (-1.600,1.360)--(0.000,2.550)--(1.600,1.360) (-1.600,-0.610)--(0.000,-1.800)--(1.600,-0.610);
  \draw[dartbold] (-1.152,1.360)--(1.152,1.360);
  \node[vtx] at (-1.600,-0.610) {};
  \node[vtx] at (1.600,-0.610) {};
  \node[vtx] at (1.600,1.360) {};
  \node[vtx] at (-1.600,1.360) {};
  \node[vtx] at (0.000,2.550) {};
  \node[vtx] at (0.000,-1.800) {};
  \fill[ballv] (-1.600,-0.610) -- (-1.600,-0.190) arc (90.0:270.0:0.420) -- cycle;
  \fill[ancv] (-1.600,-0.610) -- (-1.600,-1.030) arc (270.0:450.0:0.420) -- cycle;
  \draw[line width=0.35pt,black] (-1.600,-0.610) circle (0.420);
  \fill[ballC] (-1.600,1.360) circle (0.420);
  \draw[line width=0.35pt,black] (-1.600,1.360) circle (0.420);
  \fill[ballA] (1.600,1.360) circle (0.420);
  \draw[line width=0.35pt,black] (1.600,1.360) circle (0.420);
\end{scope}
\begin{scope}[shift={(20.03,0)}]
  \fill[fD,rounded corners=2pt] (-2.45,-2.490) rectangle (2.45,3.240);
  \fill[fD] (-1.600,-1.360)--(1.600,-1.360)--(1.600,1.360)--(-1.600,1.360)--cycle;
  \fill[fD] (-1.600,1.360)--(0.000,2.550)--(1.600,1.360)--cycle;
  \fill[fD] (-1.600,-1.360)--(0.000,-0.170)--(1.600,-1.360)--cycle;
  \draw[ge] (-1.600,-1.360)--(1.600,-1.360)--(1.600,1.360)--(-1.600,1.360)--cycle (-1.600,1.360)--(0.000,2.550)--(1.600,1.360) (-1.600,-1.360)--(0.000,-0.170)--(1.600,-1.360);
  \draw[dartbold] (-1.152,1.360)--(1.152,1.360);
  \node[vtx] at (-1.600,-1.360) {};
  \node[vtx] at (1.600,-1.360) {};
  \node[vtx] at (1.600,1.360) {};
  \node[vtx] at (-1.600,1.360) {};
  \node[vtx] at (0.000,2.550) {};
  \node[vtx] at (0.000,-0.170) {};
  \fill[ballv] (-1.600,-1.360) -- (-1.600,-0.940) arc (90.0:270.0:0.420) -- cycle;
  \fill[ancv] (-1.600,-1.360) -- (-1.600,-1.780) arc (270.0:450.0:0.420) -- cycle;
  \draw[line width=0.35pt,black] (-1.600,-1.360) circle (0.420);
  \fill[ballC] (-1.600,1.360) circle (0.420);
  \draw[line width=0.35pt,black] (-1.600,1.360) circle (0.420);
  \fill[ballA] (1.600,1.360) circle (0.420);
  \draw[line width=0.35pt,black] (1.600,1.360) circle (0.420);
\end{scope}
\begin{scope}[shift={(28.21,0)}]
  \fill[fD,rounded corners=2pt] (-2.45,-2.490) rectangle (2.45,3.240);
  \fill[fD] (-1.600,-0.610)--(1.600,-0.610)--(1.600,1.360)--(-1.600,1.360)--cycle;
  \fill[fD] (-1.600,1.360)--(0.000,2.550)--(1.600,1.360)--cycle;
  \fill[fD] (-1.600,-0.610)--(0.000,-1.800)--(1.600,-0.610)--cycle;
  \draw[pGreen!30,line width=0.359cm,line cap=round,line join=round] (1.600,1.360)--(1.600,-0.610)--(-1.600,-0.610);   %
  \draw[ge] (-1.600,-0.610)--(1.600,-0.610)--(1.600,1.360)--(-1.600,1.360)--cycle (-1.600,1.360)--(0.000,2.550)--(1.600,1.360) (-1.600,-0.610)--(0.000,-1.800)--(1.600,-0.610);
  \draw[dartbold] (1.600,1.084)--(1.600,-0.334);
  \node[vtx] at (-1.600,-0.610) {};
  \node[vtx] at (1.600,-0.610) {};
  \node[vtx] at (1.600,1.360) {};
  \node[vtx] at (-1.600,1.360) {};
  \node[vtx] at (0.000,2.550) {};
  \node[vtx] at (0.000,-1.800) {};
  \fill[ballv] (1.600,-0.610) circle (0.420);
  \draw[line width=0.35pt,black] (1.600,-0.610) circle (0.420);
  \fill[ballC] (-1.600,1.360) circle (0.420);
  \draw[line width=0.35pt,black] (-1.600,1.360) circle (0.420);
  \fill[ballA] (1.600,1.360) circle (0.420);
  \draw[line width=0.35pt,black] (1.600,1.360) circle (0.420);
  \fill[ancv] (-1.600,-0.610) circle (0.420);
  \draw[line width=0.35pt,black] (-1.600,-0.610) circle (0.420);
\end{scope}
\begin{scope}[shift={(34.14,0)}]
  \fill[fD,rounded corners=2pt] (-2.45,-2.490) rectangle (2.45,3.240);
  \fill[fD] (-1.600,-1.360)--(1.600,-1.360)--(1.600,1.360)--(-1.600,1.360)--cycle;
  \fill[fD] (-1.600,1.360)--(0.000,2.550)--(1.600,1.360)--cycle;
  \fill[fD] (-1.600,-1.360)--(0.000,-0.170)--(1.600,-1.360)--cycle;
  \draw[sigred!30,line width=0.359cm,line cap=round,line join=round] (1.600,1.360)--(1.600,-1.360)--(-1.600,-1.360);   %
  \draw[ge] (-1.600,-1.360)--(1.600,-1.360)--(1.600,1.360)--(-1.600,1.360)--cycle (-1.600,1.360)--(0.000,2.550)--(1.600,1.360) (-1.600,-1.360)--(0.000,-0.170)--(1.600,-1.360);
  \draw[dartbold] (1.600,0.979)--(1.600,-0.979);
  \node[vtx] at (-1.600,-1.360) {};
  \node[vtx] at (1.600,-1.360) {};
  \node[vtx] at (1.600,1.360) {};
  \node[vtx] at (-1.600,1.360) {};
  \node[vtx] at (0.000,2.550) {};
  \node[vtx] at (0.000,-0.170) {};
  \fill[ballv] (1.600,-1.360) circle (0.420);
  \draw[line width=0.35pt,black] (1.600,-1.360) circle (0.420);
  \fill[ballC] (-1.600,1.360) circle (0.420);
  \draw[line width=0.35pt,black] (-1.600,1.360) circle (0.420);
  \fill[ballA] (1.600,1.360) circle (0.420);
  \draw[line width=0.35pt,black] (1.600,1.360) circle (0.420);
  \fill[ancv] (-1.600,-1.360) circle (0.420);
  \draw[line width=0.35pt,black] (-1.600,-1.360) circle (0.420);
\end{scope}
\end{tikzpicture}
\caption{The pebble game in the proof of \Cref{thm:4_peb}. Spoiler pebbles a dart and Duplicator responds with a dart. Spoiler chooses the left side, pebbles an endpoint of the pebbled dart with the cyan pebble and traces the word $(\tau \sigma)^4$, which is a loop just on the left structure, with the other three pebbles. The partial isomorphism is violated after tracing $(\tau \sigma)^2$, before completing the loop.}
\label{fig:pebble-trace}
\end{figure}

\subsection{The \texorpdfstring{$\wl$}{WL} on the Dart Structure}\label{sec:twld}

While $\ktwlr{3}$ identifies all embedded graphs, it operates on vertex triples and can be expensive in practice. In this section, we consider $\kwl{}$ on the dart structure, denoted $\ktwld{}$, and show that it identifies all embedded graphs already at dimension $2$. For sparse graphs with $O(n)$ edges, e.g., graphs embedded on surfaces of bounded genus, this improves the running time by a factor of $n$. Furthermore, the representation of embedded graphs by the permutations $\sigma,\tau$ on darts is closely related to the Doubly Connected Edge List (DCEL) data structure used in computational geometry~\citep{muller1978dcel}.
The following theorem states that Spoiler has a winning strategy in the $3$-pebble game on any two non-isomorphic dart structures.

\begin{restatable}{theorem}{thmthreepebbles}\label{thm:3_peb}
Let $\D=\langle D,R_\sigma,R_\tau\rangle$ and $\D'=\langle D',R'_\sigma,R'_\tau\rangle$ be two non-isomorphic dart structures and let $m=\min\{\abs{D},\abs{D'}\}/2$. Then Spoiler has a winning strategy in the 3-pebble game $\EF^3(\D,\D')$ using at most $4m+1$ rounds.
\end{restatable}
The proof of \cref{thm:3_peb} is similar to that of \cref{thm:4_peb} and can be found in \cref{app:proof_of_thm3peb}.
By~\Cref{thm:pebble_wl}, $\ktwld{2}$ on the dart structure is complete.

\begin{corollary}\label{cor:2twl_complete}
    For any two dart structures $\D$ and $\D'$,
    \[
    \D\equiv_{\ktwld{2}}\D'
    \iff
    \D\equiv_{\ktwld{2}_{\mathrm{cf}}}\D'
    \iff
    \D \iso \D'.
    \]
\end{corollary}
Analogous to \cref{prop:twltight}, the dimension in \cref{cor:2twl_complete} is optimal: $\ktwld{1}$ is not complete, not even on embedded trees.
\begin{proposition}
\label{prop:1twld}
    $\ktwld{1}$ cannot distinguish the two embedded trees in~\Cref{fig:express_a}.
\end{proposition}
The proof is in \Cref{app:other-expressivity}, as part of \Cref{prop:cwl-twld1-incomparable}.
In analogy with~\Cref{thm:4_peb}, \cref{thm:3_peb} extends to any structure $\D'$ with the same vocabulary, so $\ktwld{2}$ identifies every dart structure, and the $\wl$-dimension of dart structures is exactly $2$ (see~\Cref{app:proof_of_thm3peb}).

\subsection{The expressivity hierarchy of our WL tests}\label{sec:theory-summary}

In the previous sections, we presented the theoretical results concerning our three WL tests.
In particular, the completeness of $\ktwlr{3}$ and $\ktwld{2}$, together with the examples on which their lower-dimensional variants fail, tightly characterizes their expressivity with respect to their dimension.
It is now natural to ask: how do the different algorithms compare in terms of expressive power?
The failure of $\ktwld{1}$, $\cwl$ and $\ktwlr{2}$ on the pairs in~\Cref{fig:express_a,fig:express_b,fig:express_c}, respectively, already provides a direct comparison with the complete tests.
Furthermore, a direct computation shows that $\ktwld{1}$ distinguishes the pair in \Cref{fig:express_b}, which $\cwl$ cannot (\Cref{prop:cwl-twld1-incomparable}).
These results, together with~\Cref{thm:tree-complete}, show that $\cwl$ and $\ktwld{1}$ are incomparable.
In~\Cref{app:other-expressivity} we complete our expressivity comparison by showing that $\ktwlr{2}$ is strictly more expressive than the $1$-dimensional methods. We summarize our full description in~\Cref{tab:expressivity-summary} and in the following theorem:

\begin{theorem}\label{thm:express_comp}
The following hold:
$
\{\ktwld{1} \not\simeq \cwl\} \prec \ktwlr{2} \prec \{\ktwlr{3} \simeq \ktwld{2}\}.
$
\end{theorem}

One may ask why we do not consider $\ktwlr{1}$. The answer lies in the fact that to fully account for a $(k+1)$-ary relation, we need at least $\kwl{}$, which incorporates the atomic types of $(k+1)$-tuples during the aggregation (see~\Cref{rem:wl-def}). Thus, our ternary relation $T$ requires at least dimension $2$.

\section{Experiments}\label{sec:experiments}

In the previous sections, we established the expressivity of our $\wl$ tests. However, whether these theoretical results translate into practical benefits remains an open question. We address this question through an empirical evaluation of novel GNNs built upon our $\wl$ algorithms.
Specifically, we ask:

\textbf{(Q1)} Does the expressivity of our GNNs align in practice with that of the respective $\wl$ algorithms?\\
\textbf{(Q2)} Are our GNNs able to learn topological properties?\\
\textbf{(Q3)} Are our GNNs competitive on tasks involving 3D geometry, where there is no obvious way to define a cyclic order on each node's neighbors?

We construct a synthetic dataset of embedded graphs to address (Q1) and (Q2), we consider MANTRA~\citep{ballester2025mantra}, a benchmark dataset for topological property predictions, to address (Q2), and finally we use ChIRo~\citep{chiro}, a standard benchmark dataset for chirality-sensitive tasks, to answer (Q3).
Our models are highlighted in \textcolor{pPurple}{purple}.

\textbf{Models.}\footnote{Our implementation is available at \href{https://github.com/fraflads/Topological-WL}{github.com/fraflads/Topological-WL}.}
We introduce three GNN architectures based on $\cwl$, $\ktwlr{2}$ and $\ktwld{2}$:
the \emph{Cyclic Graph Network} (CGN) and two \emph{Topological Graph Networks}, one operating on the vertices ($\tgnr$) and one on the darts ($\tgnd$).
CGN augments GIN \citep{xu2019how} with the cyclic-shift invariant aggregation of $\cwl$, implemented through windows of length $k$ in the style of ChiENN \citep{gainski2023chienn}.
$\tgnr$ augments the 2-WL-based architecture PPGN \citep{maron2019provably} with the ternary relation $T$ of $\ktwlr{2}$, while $\tgnd$ applies PPGN to the dart structure $\D$ and initializes each pair of darts with its atomic type.
See \Cref{app:models} for more details on the architectures.
Due to its runtime (\Cref{tab:runtime}), we evaluate $\tgnd$ only on the synthetic benchmarks.

\begin{wraptable}[13]{r}{0.39\textwidth}
\vspace*{-\intextsep}
\vspace*{-1.2pt}
\small
\captionsetup{position=top,skip=4pt}
\caption{Synthetic benchmarks: test accuracy (\%). Task $1$: identify the equivalence class of a randomly relabeled embedded graph, grouped by the weakest distinguishing test. Task $2$: predict the genus on unseen graphs.}
\label{tab:synthetic-summary}
\setlength{\tabcolsep}{3pt}
\centering
\begin{tabular}{@{}lcccc@{}}
\toprule
Model
& $\mathcal{G}_{\cwl}$
& $\mathcal{G}_{\ktwlr{2}}$
& $\mathcal{G}_{\ktwlr{3}}$
& Genus \\
\midrule
GIN          & 27.6           & 23.9          & 37.8 & 37.5 \\
PPGN         & 26.3           & 23.9          & 37.8 & 35.8 \\
\textcolor{pPurple}{CGN} & \textcolor{pPurple}{100.0} & \textcolor{pPurple}{23.9} & \textcolor{pPurple}{37.8} & \textcolor{pPurple}{50.8} \\
\textcolor{pPurple}{$\tgnr$} & \textcolor{pPurple}{100.0} & \textcolor{pPurple}{99.5} & \textcolor{pPurple}{40.5} & \textcolor{pPurple}{85.8} \\
\textcolor{pPurple}{$\tgnd$} & \textcolor{pPurple}{100.0} & \textcolor{pPurple}{100.0} & \textcolor{pPurple}{100.0} & \textcolor{pPurple}{99.5} \\
\bottomrule
\end{tabular}
\end{wraptable}

\textbf{Expressivity (Q1).} We generate $23$k cellular embeddings of $253$ graphs on surfaces of genus between $0$ and $13$ (\Cref{app:synthetic}) and collect pairs of non-equivalent embeddings of the same graph with matching face sizes and genus. We group these pairs by the weakest test that separates them, into $\mathcal{G}_{\cwl}$, $\mathcal{G}_{\ktwlr{2}}$ and $\mathcal{G}_{\ktwlr{3}}$, and extend $\mathcal{G}_{\ktwlr{3}}$ with constructed and searched pairs.
The task is to identify the equivalence class of an instance with randomly relabeled nodes.
The models closely follow the expressivity of their tests (\Cref{tab:synthetic-summary}).
On $\mathcal{G}_{\ktwlr{2}}$, $\tgnr$ succeeds ($99.5\%$) while CGN fails ($23.9\%$), reflecting the gap between $\cwl$ and $\ktwlr{2}$. On $\mathcal{G}_{\ktwlr{3}}$, every model reaches the upper bound of its test: $37.8\%$ for GIN, PPGN and CGN, $40.5\%$ for $\tgnr$, and $100\%$ for $\tgnd$, whose test is complete.

\begin{table}[t]
\small
\caption{\textbf{(a)} We report balanced accuracy\tablefootnote{While MANTRA claims to report AUROC, their public implementation computes balanced accuracy, i.e., AUROC after rounding the predictions to a binary classification.}, AUROC and accuracy, all in \%, and runtime.
\textbf{(b)} We report accuracy on the two tasks R/S and Ranking, and training time for Ranking.
Baseline results are taken from the literature unless marked with $\dagger$. Runtimes are measured from our reruns.}
\label{tab:main}
\begin{subtable}[t]{0.48\linewidth}
\caption{MANTRA orientability prediction}
\label{tab:mantra-main}
\setlength{\tabcolsep}{3pt}
\begin{tabular*}{\linewidth}{@{\extracolsep{\fill}}lr@{\extracolsep{0pt}}l@{\hspace{5\tabcolsep}\extracolsep{\fill}}r@{\extracolsep{0pt}}l@{\hspace{2\tabcolsep}\extracolsep{\fill}}r@{\extracolsep{0pt}}l@{\hspace{2\tabcolsep}\extracolsep{\fill}}r@{}}
\toprule
Model & \multicolumn{2}{c@{\hspace{5\tabcolsep}}}{\makebox[0pt]{Bal.\ acc.\ $\uparrow$}} & \multicolumn{2}{@{}c@{\hspace{2\tabcolsep}}}{\makebox[0pt]{AUROC $\uparrow$}} & \multicolumn{2}{@{}c@{\hspace{2\tabcolsep}}}{\makebox[0pt]{Acc.\ $\uparrow$}} & s/ep \\
\midrule
CellMP & 65 & \pmstd{7} & \multicolumn{2}{@{}c@{\hspace{2\tabcolsep}}}{--} & 64 & \pmstd{26} & -- \\
CellMP\smash{$^{\dagger}$} & 52 & \pmstd{2} & 84 & \pmstd{8} & 92 & \pmstd{0} & 54.9 \\
GIN\smash{$^{\dagger}$} & 54 & \pmstd{0} & 90 & \pmstd{0} & 93 & \pmstd{0} & 1.2 \\
PPGN\smash{$^{\dagger}$} & 56 & \pmstd{3} & 89 & \pmstd{0} & 93 & \pmstd{0} & 2.1 \\
\textcolor{pPurple}{CGN} & \textcolor{pPurple}{54} & \textcolor{pPurple}{\pmstd{0}} & \textcolor{pPurple}{90} & \textcolor{pPurple}{\pmstd{0}} & \textcolor{pPurple}{93} & \textcolor{pPurple}{\pmstd{0}} & \textcolor{pPurple}{1.5} \\
\textcolor{pPurple}{$\tgnr$} & \textcolor{pPurple}{100} & \textcolor{pPurple}{\pmstd{0}} & \textcolor{pPurple}{100} & \textcolor{pPurple}{\pmstd{0}} & \textcolor{pPurple}{100} & \textcolor{pPurple}{\pmstd{0}} & \textcolor{pPurple}{2.9} \\
\bottomrule
\end{tabular*}
\end{subtable}\hfill
\begin{subtable}[t]{0.48\linewidth}
\caption{ChIRo molecular chirality}
\label{tab:chiro-main}
\setlength{\tabcolsep}{1pt}
\begin{tabular*}{\linewidth}{@{\extracolsep{\fill}}lr@{\extracolsep{0pt}}l@{\hspace{2\tabcolsep}\extracolsep{\fill}}r@{\extracolsep{0pt}}l@{\hspace{2\tabcolsep}\extracolsep{\fill}}r@{}}
\toprule
Model & \multicolumn{2}{c@{\hspace{2\tabcolsep}}}{\makebox[0pt]{R/S (\%) $\uparrow$}} & \multicolumn{2}{@{}c@{\hspace{2\tabcolsep}}}{\makebox[0pt]{Ranking (\%) $\uparrow$}} & s/ep \\
\midrule
ChIRo & 98.5 & \pmstd{0.2} & 72.0 & \pmstd{0.5} & 26.6 \\
ChiDeK & 99.8 & \pmstd{0.1} & 72.8 & \pmstd{0.2} & 226.5 \\
ChiENN\smash{$^{\dagger}$} & 98.7 & \pmstd{0.3} & 73.3 & \pmstd{0.4} & 35.1 \\
ChiENN & 98.9 & \pmstd{0.0} & 76.0 & \pmstd{0.2} & 269.4 \\
\textcolor{pPurple}{CGN} & \textcolor{pPurple}{99.1} & \textcolor{pPurple}{\pmstd{0.1}} & \textcolor{pPurple}{75.6} & \textcolor{pPurple}{\pmstd{0.1}} & \textcolor{pPurple}{6.1} \\
\textcolor{pPurple}{$\tgnr$} & \textcolor{pPurple}{99.0} & \textcolor{pPurple}{\pmstd{0.1}} & \textcolor{pPurple}{73.5} & \textcolor{pPurple}{\pmstd{0.5}} & \textcolor{pPurple}{59.6} \\
\bottomrule
\end{tabular*}
\end{subtable}
\end{table}

\textbf{Topological property prediction (Q2).} MANTRA \citep{ballester2025mantra} contains $43$k triangulations of closed surfaces on at most $10$ vertices, each given as a list of triangles over indexed vertices, and poses three embedding-dependent prediction tasks: orientability, Betti numbers, and homeomorphism type of the surface.
We extract the rotation system from the given triangulation in the following way: we consider the \emph{vertex link} of each node, i.e., the cycle graph of its neighbors, which is encoded by the triangulation, and we give it a direction that is determined by the vertex indices.
$\tgnr$ reaches $100\%$ accuracy on every task.
In~\Cref{app:nonorientable}, we extend our theory to triangulations of non-orientable surfaces, and in~\Cref{app:mantra}, we provide further experiments. We establish the theoretical foundation for the perfect accuracy of $\tgnr$ and we empirically validate it by showing that it is robust to the choice of link directions.
\Cref{tab:mantra-main} presents the results for the prediction of the orientability of the triangulation, reported to be the most difficult task in the original benchmark.
We report the best-performing existing method, CellMP\footnote{We reran CellMP with the released code but could not reproduce the published score. Both our and the published results are in~\Cref{tab:mantra-main}.}~\citep{bodnar2021cellular}, which achieves $65\%$ balanced accuracy at about $19\times$ the runtime of our model.
As a second task, we classify the synthetic embeddings used for \textbf{(Q1)} by their genus ($14$ classes, from $0$ to $13$), split by graph so that no test graph occurs in training (see \Cref{app:synthetic} for more details). Here, the inputs are graphs with their rotation systems, so the genus is determined by the embedding, whereas the same graph can be embedded on surfaces of different genera. While graph-only models remain at $37.5\%$ and $35.8\%$, CGN, $\tgnr$ and $\tgnd$, which use the rotation system, reach $50.8\%$, $85.8\%$ and $99.5\%$ (see~\Cref{tab:synthetic-summary}). In particular, $\tgnr$ and $\tgnd$ generalize to embeddings of unseen graphs.

\textbf{3D Geometry: chirality (Q3).}
ChIRo \citep{chiro} is a standard benchmark dataset for chirality-aware models. It consists of pairs of enantiomers, molecules that are non-superimposable mirror images of each other, each with one labeled stereocenter and several conformers.
ChIRo poses two tasks: R/S classification (on $39$k pairs) and Ranking (on $35$k pairs). The first is to classify the stereocenter as $R$ or $S$, providing a basic test of chirality sensitivity.
The second is to rank the two enantiomers of a pair by their docking scores against a target protein.
We construct the rotation system by cyclically ordering the bonds at each atom using their directions and RDKit's canonical atom ordering~\citep{schneider2015canonical} (\Cref{app:chirality}).
The two enantiomers of a pair then correspond to different embeddings of the molecule, almost always in a surface of the same genus (\Cref{app:chirality-encoding}).
We compare against three state-of-the-art chirality-aware models, ChIRo~\citep{chiro}, ChiENN~\citep{gainski2023chienn} and ChiDeK~\citep{shi2026learning}. All of them solve R/S classification (\Cref{tab:chiro-main}). On ranking, CGN reaches $75.6\%$, above ChiDeK ($72.8\%$) and ChIRo ($72.0\%$).
ChiENN reports an accuracy of $76.0\%$ with regenerated conformers and random-walk positional encodings. For a further comparison, we also re-run the released ChiENN model on the dataset conformers and without the encoding (ChiENN$^{\dagger}$, in the table), obtaining $73.3\%$ accuracy.
Note that we compare our models to highly specialized chirality-aware methods of varying complexity. Our models are not only simpler, which is reflected in the runtime (CGN runs in $6.1$ seconds per epoch against $26.6$ for ChIRo, $35.1$ for ChiENN$^{\dagger}$, $226.5$ for ChiDeK, and $269.4$ for ChiENN), but also more general as they can be applied to other topology-aware tasks.

\textbf{Discussion.}
In the expressivity experiments, our models closely follow the theory: $\tgnd$ succeeds on all three groups, $\tgnr$ up to $\mathcal{G}_{\ktwlr{2}}$ and CGN up to $\mathcal{G}_{\cwl}$. The gap between CGN and the TGNs persists in the topological predictions: $\tgnr$ solves orientability, which CGN does not, and only $\tgnr$ and $\tgnd$ predict the genus of unseen graphs accurately. On chirality, CGN outperforms $\tgnr$, although $\ktwlr{2}$ is more expressive than $\cwl$. A possible reading is that the dense global aggregation of the TGNs is required for topological invariants, which are global, while the sparse local aggregation of CGN is enough for chirality, which is a local property of the cyclic order at the stereocenter.

\section{Conclusions}\label{sec:conclusions}

Our work connects topological graph theory with graph machine learning and is, to our knowledge, the first to study message passing on embedded graphs from this point of view.
We introduced three $\wl$ algorithms that incorporate the embedding using the rotation system, established a full hierarchy among them, and showed that $\cwl$ identifies all embedded trees and that $\ktwlr{3}$ and $\ktwld{2}$ identify all embedded graphs, both at the lowest possible dimension. Our GNNs outperform the best existing models on topological tasks and approach them on chirality-sensitive ones, at a fraction of their training time.

\textbf{Limitations and future work.} On the applied side, a major limitation comes from the scarcity of real-world benchmarks. Although embedded graphs arise in many fields other than chemistry, such as circuit design, medical image analysis and Earth observation, it is not easy to find datasets in which the embedding matters for the task.
On the theoretical side, the expressivity of the non-complete tests $\cwl$, $\ktwld{1}$ and $\ktwlr{2}$ is not yet fully characterized. Furthermore, our methods capture embeddings up to orientation-preserving homeomorphism of pairs. Addressing the finer equivalence relation of ambient isotopy is a challenge we leave for future work.

\subsection*{Reproducibility statement}
Our implementation is available at \href{https://github.com/fraflads/Topological-WL}{github.com/fraflads/Topological-WL}.
\Cref{app:models,app:synthetic,app:mantra,app:chirality} give details about the datasets, our models and the experimental setup.

\subsection*{AI use statement}

In this work, we used generative AI tools for generating synthetic datasets, providing critical ingredients for proving mathematical claims, assisting in proof writing, implementing our methods, and designing experiments. We have not used generative AI tools for developing theoretical models or frameworks, for formulating mathematical claims, for proposing or refining hypotheses, or for interpreting results. Translation, cleaning, and reformatting datasets and qualitative data analysis are not applicable to this work. Additionally, we used generative AI tools for creating software code, identifying relevant literature, and drafting parts of the appendix. We have reviewed all AI-assisted work. We take responsibility for the final content of this work, including text, claims, or artifacts produced with the aid of generative AI.

\subsubsection*{Acknowledgements}
This research has been funded by the Vienna Science and Technology Fund (WWTF) [Grant ID: 10.47379/VRG23013].
This research has been funded by the Vienna Science and Technology Fund (WWTF) and the City of Vienna [Grant ID: 10.47379/ICT22059].

\bibliographystyle{iclr2027_conference}
\bibliography{bibliography.bib}

\newpage

\appendix
\crefalias{section}{appendix}
\crefalias{subsection}{subappendix}

\section{The WL algorithm}\label{app:wl}

Let $A$ and $B$ be two algorithms acting on a common domain $X$ (graphs, embedded graphs or relational structures). We say that $B$ is at least as expressive as $A$, written $A \preceq B$, if $B(x)=B(y)$ implies $A(x)=A(y)$ for all $x,y \in X$; the two are equivalent, $A \simeq B$, if each is at least as expressive as the other, $B$ is strictly more expressive, $A \prec B$, if $A \preceq B$ but not $B \preceq A$, and they are incomparable, $A \not\simeq B$, if neither is at least as expressive as the other.

A \emph{coloring} of a finite set $X$ is a map $c$ from $X$ to a set of colors and induces a partition of $X$ into color classes. A coloring $c'$ \emph{refines} $c$ if $c'(x)=c'(y)\implies c(x)=c(y)$ for all $x,y\in X$. For an iterative color refinement algorithm, we denote its coloring at iteration $t$ by $c^{(t)}$. The algorithm \emph{stabilizes} at the first iteration $T$ for which $c^{(T)}$ and $c^{(T+1)}$ induce the same partition. We call $c^{(T)}$ its \emph{stable coloring}.

Let $G=(V,E)$ be a graph with vertex set $V$ and edge set $E$. Starting from a constant coloring $c_v^{(0)}=c^{(0)}$ on the vertices $v \in V$, the Weisfeiler--Leman algorithm (WL) iteratively sets:
\[
c_v^{(t+1)}
=
\hash\left(
c_v^{(t)},
\mset{c_u^{(t)}:u\in N(v)}
\right),
\]
where $\mset{\cdot}$ denotes a multiset, i.e., a collection in which elements may occur more than once, $\hash$ is an injective map to a color, and $N(v)$ denotes the set of neighbors of node $v$.
The same $\hash$ function is used within and across graphs, and two graphs are compared by refining them in parallel until their joint partition is stable, which for $\wl$ is the same as running the refinement on their disjoint union. All our tests compare their inputs in this way. Writing $c_v$ for the stable color, we define $\wl(G) \coloneqq \mset{c_v: v\in V}$ and write $G \equiv_\wl G'$ if $\wl(G) = \wl(G')$. We say that $\wl$ distinguishes $G$ and $G'$ if $G \not\equiv_\wl G'$.

\section{Results on \texorpdfstring{$\cwl$}{CWL}}\label{app:twlc}

In this section, we prove the three basic properties (i)--(iii) of $\cwl$ stated after \Cref{def:twlc}, and \Cref{thm:tree-complete}.

\subsection{Basic properties}

\begin{lemma}[$\cwl$ refines $\wl$]\label{lem:refines}
Let $(G,\pi)$ be an embedded graph. For every $t \geq 0$ and every pair $u, v \in V(G)$,
\[
    c_u^{\cwl,(t)} = c_v^{\cwl,(t)} \implies c_u^{\wl,(t)} = c_v^{\wl,(t)}.
\]
\end{lemma}
\begin{proof}
We prove by induction on $t$ the stronger claim that the $\cwl$ color determines the $\wl$ color: there exists $\Phi_t \colon \C \to \C$ with $c_v^{\wl,(t)} = \Phi_t(c_v^{\cwl,(t)})$ for every $v \in V(G)$.

\emph{Base case} ($t=0$). Both algorithms assign the same constant initial color, so $\Phi_0 = \id$.

\emph{Inductive step.} Assume $\Phi_{t-1}$ exists. By injectivity of the $\cwl$ hash, $c_v^{\cwl,(t)}$ determines
\[
    \big(c_v^{\cwl,(t-1)},\; (c_{v_1}^{\cwl,(t-1)}, \ldots, c_{v_d}^{\cwl,(t-1)})_\sim\big).   %
\]
A cyclic tuple determines its underlying multiset, and applying $\Phi_{t-1}$ pointwise converts these data into
\[
    \big(c_v^{\wl,(t-1)},\; \mset{c_{v_1}^{\wl,(t-1)}, \ldots, c_{v_d}^{\wl,(t-1)}}\big),   %
\]
which is the input to the $\wl$ hash producing $c_v^{\wl,(t)}$. The composition of the described maps yields $\Phi_t$.
\end{proof}

From now on, $c_v^{(t)}$ denotes the color of vertex $v$ at iteration $t$ computed by $\cwl$. When we need to distinguish between the two coloring schemes, we write $c_v^{\cwl,(t)}$ and $c_v^{\wl,(t)}$.

\begin{lemma}[$\cwl$ stabilizes]\label{lem:twl-stabilizes}
Let $(G,\pi)$ be an embedded graph with $n = \abs{V(G)}$. The sequence of colorings $(c^{(t)})_{t \geq 0}$ produced by $\cwl$ stabilizes, i.e., there exists $t_0 \leq n-1$ such that, for all $t \geq t_0$ and all $u,v \in V(G)$,
\[
    c_u^{(t)} = c_v^{(t)} \iff c_u^{(t_0)} = c_v^{(t_0)}.
\]
\end{lemma}

\begin{proof}
For each $t \geq 0$, the coloring $c^{(t)}$ induces a partition $P_t$ of $V(G)$, where $u$ and $v$ belong to the same block if and only if $c_u^{(t)} = c_v^{(t)}$. Since $\hash$ is injective and takes $c_v^{(t-1)}$ as its first argument, equal colors at iteration $t$ imply equal colors at iteration $t-1$, so $P_{t+1}$ refines $P_t$ for all $t \geq 0$. As $V(G)$ is finite, at most $n-1$ strict refinements can occur, so there exists $t_0 \leq n-1$ with $P_{t_0} = P_{t_0+1}$.

It remains to show that $P_{t_0} = P_{t_0+1}$ implies $P_{t_0+1} = P_{t_0+2}$. Since $P_{t_0} = P_{t_0+1}$, we have $c_u^{(t_0)} = c_v^{(t_0)} \iff c_u^{(t_0+1)} = c_v^{(t_0+1)}$ for all $u,v$. This makes the map $\beta$ sending $c_w^{(t_0)} \mapsto c_w^{(t_0+1)}$ a well-defined bijection between the sets of colors occurring at iterations $t_0$ and $t_0+1$. Since $c_w^{(t_0+1)} = \beta(c_w^{(t_0)})$ for all $w$, we can rewrite the iteration $t_0+2$ as
\[
    c_v^{(t_0+2)} = \hash\big(\beta(c_v^{(t_0)}),\, (\beta(c_{v_1}^{(t_0)}), \ldots, \beta(c_{v_d}^{(t_0)}))_\sim\big).   %
\]
Then the following chain of equivalences holds:
\begin{align*}
    c_u^{(t_0+2)} = c_v^{(t_0+2)}
    &\iff \begin{cases}\beta(c_u^{(t_0)}) = \beta(c_v^{(t_0)}) \\
          (\beta(c_{u_1}^{(t_0)}), \ldots)_\sim = (\beta(c_{v_1}^{(t_0)}), \ldots)_\sim
          \end{cases}
          &&(\text{injectivity of } \hash) \\
    &\iff \begin{cases} c_u^{(t_0)} = c_v^{(t_0)} \\
          (c_{u_1}^{(t_0)}, \ldots)_\sim = (c_{v_1}^{(t_0)}, \ldots)_\sim
          \end{cases}
          &&(\beta \text{ bijective}) \\
    &\iff c_u^{(t_0+1)} = c_v^{(t_0+1)}
          &&(\text{injectivity of } \hash)
\end{align*}
Therefore $P_{t_0+1} = P_{t_0+2}$.
\end{proof}

Consequently, stable $\cwl$ colors refine stable $\wl$ colors: apply~\Cref{lem:refines} at any iteration after which both algorithms have stabilized.

\begin{lemma}[$\cwl$ is invariant under equivalence of embeddings]\label{thm:twl-invariant}
Let $(G,\pi)$ and $(G',\pi')$ be two embedded graphs. If $(G,\pi) \isor (G',\pi')$, then $\cwl(G,\pi) = \cwl(G',\pi')$.
\end{lemma}
\begin{proof}
By definition of $\isor$, there exists a graph isomorphism $\varphi\colon G \to G'$ that commutes with $\pi$ and $\pi'$.

We want to show that, for every $t \geq 0$ and every $v \in V(G)$,
\[
c_v^{(t)} = c_{\varphi(v)}^{(t)},
\]
where the left-hand side is computed on $(G,\pi)$ and the right-hand side on $(G',\pi')$, using the same $\hash$ function.

\emph{Base case} ($t = 0$). Both vertices receive the constant initial color $c^{(0)}$.

\emph{Inductive step.} Assume $c_w^{(t-1)} = c_{\varphi(w)}^{(t-1)}$ for every $w \in V(G)$. Let $v \in V(G)$ have neighbors $(v_1, \ldots, v_d)$ in cyclic order under $\pi$. Since $\varphi$ preserves the rotation system, the neighbors of $\varphi(v)$ in cyclic order under $\pi'$ are $(\varphi(v_1), \ldots, \varphi(v_d))$. By the inductive hypothesis applied to $v$ and to each $v_i$,
\[
    c_v^{(t-1)} = c_{\varphi(v)}^{(t-1)}
    \quad\text{and}\quad
    c_{v_i}^{(t-1)} = c_{\varphi(v_i)}^{(t-1)} \ \text{ for } i = 1, \ldots, d.
\]
Hence, the cyclic tuples agree componentwise, and in particular as cyclic shift equivalence classes:
\[
    (c_{v_1}^{(t-1)}, \ldots, c_{v_d}^{(t-1)})_\sim = (c_{\varphi(v_1)}^{(t-1)}, \ldots, c_{\varphi(v_d)}^{(t-1)})_\sim.
\]
Applying $\hash$ to identical inputs yields $c_v^{(t)} = c_{\varphi(v)}^{(t)}$, completing the induction.

Choose $t_0$ large enough that both colorings have stabilized (\Cref{lem:twl-stabilizes}). Since $\varphi$ is a bijection, $\abs{V(G)} = \abs{V(G')} = n$, so $t_0 \leq n - 1$ suffices for both. Then $c_v = c_{\varphi(v)}$ for every $v \in V(G)$, and since $\varphi\colon V(G) \to V(G')$ is a bijection,

\begin{align*}
    \cwl(G,\pi) = \mset{c_v : v \in V(G)} &= \mset{c_{\varphi(v)} : v \in V(G)} \\
    &= \mset{c_{v'} : v' \in V(G')} = \cwl(G',\pi'). \qedhere
\end{align*}
\end{proof}

\subsection{Standard eccentricity results}

We collect the standard facts about eccentricity in trees that the proof of \Cref{thm:tree-complete} uses.

\begin{definition}[Eccentricity, radius, center]\label{def:eccentricity}
    Let $G$ be a finite connected graph and $d$ its graph distance. The \emph{eccentricity} of a vertex $v \in V(G)$ is
    \[
        \ecc(v) = \max_{u \in V(G)} d(v, u).
    \]
    The \emph{radius} of $G$ is $\rad(G) = \min_{v \in V(G)} \ecc(v)$, and the \emph{center} of $G$ is the set $C(G) = \{v \in V(G) : \ecc(v) = \rad(G)\}$.
    
\end{definition}

\begin{remark}\label{rem:leaf-stripping}
    For any tree $T$ with $\abs{V(T)} \geq 3$, let $\hat T = T - L(T)$, where $L(T)$ is the set of leaves. $\hat T$ is a nonempty tree, and every leaf of $T$ is adjacent to $\hat T$. Every eccentricity in $T$ is realized by a leaf, so $\ecc_T(v) \leq \ecc_{\hat T}(v) + 1$ for all $v \in V(\hat T)$. Conversely, a longest path from $v$ in $\hat T$ ends at a vertex of degree at most $1$ in $\hat T$ but at least $2$ in $T$ (or at $v$ itself, if $\hat T$ is a singleton), hence it extends by a leaf of $T$. Thus $\ecc_T(v) = \ecc_{\hat T}(v) + 1$. For a leaf $\ell$ with neighbor $p$, every path from $\ell$ passes through $p$, and $p$ has a neighbor other than $\ell$, so $\ecc_T(\ell) = \ecc_T(p) + 1$. In particular, no leaf is central. Consequently $\rad(T) = \rad(\hat T) + 1$ and $C(T) = C(\hat T)$.
\end{remark}

\begin{definition}[Rooted tree]\label{def:rooted-tree}
    Let $T$ be a finite tree and $U \subseteq V(T)$ a non-empty set of vertices such that the subgraph induced by $U$ is connected. We say $T$ is \emph{rooted at $U$} when we equip it with the \emph{parent function} $\mathrm{par}\colon V(T) \setminus U \to V(T)$ defined as follows: for each $v \notin U$, $\mathrm{par}(v)$ is the unique neighbor of $v$ lying on the path from $v$ to $U$. If $w$ is a neighbor of $v$ with $\mathrm{par}(w) = v$, we call $w$ a \emph{child} of $v$.

    The case $U = \{r\}$ recovers the usual notion of a tree rooted at a single vertex $r$, while the case $U = C$ (by Jordan's theorem, the center $C$ is either a single vertex or a pair of adjacent vertices) yields the tree \emph{rooted at its center}.
\end{definition}

\begin{lemma}\label{lem:ecc-formula}
    Let $T$ be a finite tree with center $C \subseteq V(T)$. For every $v \in V(T)$,
    \[
        \ecc(v) = \rad(T) + d(v, C),
    \]
    where $d(v, C) = \min_{x \in C} d(v, x)$.
\end{lemma}

\begin{proof}
    By induction on $\abs{V(T)}$. The cases $\abs{V(T)} = 1, 2$ are immediate.

    For $\abs{V(T)} \geq 3$, let $L \subseteq V(T)$ be the set of leaves and set $\hat T = T - L$. Since $\abs{V(T)} \geq 3$, $\hat T$ is a non-empty tree, and by~\Cref{rem:leaf-stripping} $C(\hat T) = C(T) \eqqcolon C$ and $\rad(\hat T) = \rad(T) - 1$.

    For every non-leaf vertex $v \in V(\hat T)$, the eccentricity of $v$ in $T$ is realized by some leaf of $T$ (any longest path from $v$ ends at a leaf), so $\ecc_T(v) = \ecc_{\hat T}(v) + 1$. Distances within $V(\hat T)$ coincide in $T$ and $\hat T$, so $d_T(v, C) = d_{\hat T}(v, C)$. The inductive hypothesis applied to $\hat T$ gives
    \[
        \ecc_T(v) = \ecc_{\hat T}(v) + 1
        = \rad(\hat T) + d_{\hat T}(v, C) + 1
        = \rad(T) + d_T(v, C).
    \]
    For a leaf $\ell \in L$, let $p$ be its unique neighbor. Then $p \in V(\hat T)$ (since $\abs{V(T)} \geq 3$ forces $p$ to be non-leaf), the path from $\ell$ to $C$ passes through $p$, so $d_T(\ell, C) = d_T(p, C) + 1$, and $\ecc_T(\ell) = \ecc_T(p) + 1$ (every path from $\ell$ passes through $p$, so $d_T(\ell, u) = d_T(p, u) + 1$ for all $u \neq \ell$). Combining with the formula for $p$:
    \[
        \ecc_T(\ell) = \ecc_T(p) + 1
        = \rad(T) + d_T(p, C) + 1
        = \rad(T) + d_T(\ell, C). \qedhere
    \]
\end{proof}

\begin{lemma}\label{lem:ecc-strictly-decreases}
    Let $T$ be a finite tree with center $C$. For every vertex $v \notin C$, let $p$ be the neighbor of $v$ on the (unique) path from $v$ to $C$. Then
    \[
        \ecc(p) = \ecc(v) - 1.
    \]
\end{lemma}

\begin{proof}
    By~\Cref{lem:ecc-formula}, $\ecc(x) = \rad(T) + d(x, C)$ for every $x \in V(T)$. Since $p$ lies on the path from $v$ to $C$, $d(p, C) = d(v, C) - 1$, hence $\ecc(p) = \ecc(v) - 1$.
\end{proof}

\subsection{\texorpdfstring{$\cwl$}{CWL} identifies all embedded trees}

The main result of this section is that $\cwl$ identifies all embedded trees:

\thmcwltrees*

While the backward implication follows directly from~\Cref{thm:twl-invariant}, the forward implication requires more work. We outline the argument here.

\begin{itemize}[leftmargin=*]

    \item The key structural fact, established in~\Cref{prop:parent-child-distinguishable}, is that, in a tree rooted at its center, along any path of length $2$ of the form \emph{parent--child--grandchild} the parent and the grandchild receive distinct $\wl$ (and hence $\cwl$) colors. This relies on the following results:
    \begin{itemize}
        \item \Cref{lem:ecc-formula,lem:ecc-strictly-decreases} show that the eccentricity strictly decreases along any path from a vertex toward the center.
        \item \Cref{prop:ecc-wl-invariant} shows that the eccentricity of a vertex is determined by its stable $\wl$ color. In particular, two vertices with different eccentricities have different stable colors.
    \end{itemize}
    \item With this distinguishability in hand, we can prove the case in which both $T$ and $G$ are trees: \Cref{prop:twl-iso-construction} constructs, recursively from the center outward, an isomorphism preserving both the $\cwl$ colors of the vertices and the rotation system: at each step, the parent's color is unique among the neighbors, which anchors the cyclic order of the children and converts it into a canonical linear order.
    \item A simple counting argument, given in~\Cref{cor:cwl-identifies-trees}, shows that, if $(T,\pi)\equiv_{\cwl}(G,\pi')$, then $G$ must be a tree, concluding the proof.
\end{itemize}

\begin{proposition}\label{prop:ecc-wl-invariant}
Let $F$ be a forest and let $c$ denote its stable $\wl$ coloring. Distances and eccentricities are computed within the component of the vertex in question. For all $u, w \in V(F)$,
\[
c_u = c_w \implies \ecc(u) = \ecc(w).
\]
\end{proposition}
\begin{proof}
By stability of $c$, any two vertices $x, x'$ with $c_x = c_{x'}$ have the same multiset of neighbor colors. Hence, the following quantities depend only on the color $\delta$, not on the choice of representative $x$ with $c_x = \delta$:

\[
\mu(\delta, \gamma) \coloneqq \abs{\{y \in N(x) : c_y = \gamma\}}, \qquad \deg(\delta) \coloneqq \sum_\gamma \mu(\delta, \gamma).
\]

For $v \in V(F)$ and $r \geq 0$, define the following quantity:
\[
D_v(\gamma, r) \coloneqq \abs{\{x \in V(F) : d(v, x) = r \text{ and } c_x = \gamma\}}
\]
i.e., the number of vertices at distance $r$ from $v$ of color $\gamma$.

Since $\ecc(v) = \max\bigl\{ r \geq 0 : \sum_\gamma D_v(\gamma, r) > 0 \bigr\}$, it suffices to prove the following.

\textbf{Claim.} $D_v(\gamma, r)$ depends only on $c_v$, $\gamma$, and $r$.

We argue by strong induction on $r$. Throughout, $\mathbbm 1[P]$ denotes the Iverson bracket ($1$ if $P$ holds, $0$ otherwise).

\emph{Base cases.}
\[
D_v(\gamma, 0) = \mathbbm 1[c_v = \gamma], \qquad D_v(\gamma, 1) = \mu(c_v, \gamma).
\]
Both depend only on $c_v$ and $\gamma$.

\emph{Inductive step.} Fix $r \geq 2$ and assume the claim for all $r' < r$. Root the component of $v$ at $v$. Every vertex $x$ with $d(v, x) = r$ has a unique parent $\mathrm{par}(x)$ with $d(v, \mathrm{par}(x)) = r - 1$. For each vertex $p$ at distance $r - 1$ from $v$, the children of $p$ are exactly $N(p) \setminus \{\mathrm{par}(p)\}$, so the number of color-$\gamma$ children of $p$ is
\[
\mu(c_p, \gamma) - \mathbbm 1[c_{\mathrm{par}(p)} = \gamma].
\]
Summing over all $p$ at distance $r - 1$ from $v$:
\[
D_v(\gamma, r) = \underbrace{\sum_\delta D_v(\delta, r-1)\,\mu(\delta, \gamma)}_{(A)} \; - \; \underbrace{\sum_{\substack{p \in V(F) \\ d(v,p) = r-1}} \mathbbm 1[c_{\mathrm{par}(p)} = \gamma]}_{(B)}.
\]
Term $(A)$ depends only on $c_v$, $\gamma$, and $r$ by the inductive hypothesis applied at depth $r-1$ together with the $\wl$ invariant $\mu$. For term $(B)$, group the sum by $q \coloneqq \mathrm{par}(p)$. Each vertex $q$ at distance $r-2$ from $v$ is the parent of $\deg(c_q) - \mathbbm 1[d(v,q) > 0]$ vertices at distance $r-1$, where the bracket accounts for $q$'s own parent (absent only when $q = v$, i.e., when $r = 2$). Therefore:
\[
(B) = \begin{cases}
\deg(c_v) \cdot \mathbbm 1[c_v = \gamma] & \text{if } r = 2, \\[2pt]
D_v(\gamma, r-2) \cdot (\deg(\gamma) - 1) & \text{if } r \geq 3.
\end{cases}
\]
In both cases $(B)$ depends only on $c_v$, $\gamma$, $r$, and the $\wl$ invariant $\deg$, using the inductive hypothesis at depth $r-2$ when $r \geq 3$. Hence $D_v(\gamma, r)$ depends only on $c_v$, $\gamma$, and $r$, completing the induction.

\emph{Conclusion.} If $c_u = c_w$, then $D_u(\gamma, r) = D_w(\gamma, r)$ for all $\gamma$ and $r$. Taking the maximum $r$ with nonzero total yields $\ecc(u) = \ecc(w)$.
\end{proof}

\begin{proposition}\label{prop:parent-child-distinguishable}
Let $T$ be a component of a forest $F$, rooted at its center $C$, and let $c$ be the stable $\wl$ coloring of $F$. For every $v\notin C$, the parent of $v$ and each child of $v$ have distinct colors. The same holds for the stable $\cwl$ coloring, which refines $c$.
\end{proposition}

\begin{proof}

Let $p$ be the parent of $v$ and $u$ a child of $v$. Since $v \notin C$ and $u$ is a child of $v$, neither $v$ nor $u$ lies in $C$. Applying \Cref{lem:ecc-strictly-decreases} to $v$ and $u$ gives $\ecc(p) = \ecc(v) - 1$ and $\ecc(v) = \ecc(u) - 1$, so
\[
    \ecc(u) > \ecc(v) > \ecc(p).
\]
By \Cref{prop:ecc-wl-invariant}, $c_u = c_p$ would force $\ecc(u) = \ecc(p)$, a contradiction.
\end{proof}

\begin{proposition}\label{prop:twl-iso-construction}
Let $(T,\pi)$ and $(T',\pi')$ be two embedded trees with centers $C$ and $C'$, both rooted at their respective centers. Let $c$ denote the stable $\cwl$ coloring of the disjoint union $(T,\pi) \sqcup (T',\pi')$.
\[
\text{If} \quad \cwl(T,\pi) = \cwl(T',\pi') \quad \text{then} \quad (T,\pi) \isor (T',\pi'),
\]
i.e., there exists a graph isomorphism $\varphi\colon T \to T'$ that commutes with $\pi$ and $\pi'$ and preserves the $\cwl$ coloring ($c_v = c_{\varphi(v)}$ for every $v \in V(T)$).
\end{proposition}

\begin{proof}
We first observe that the assumption $\cwl(T,\pi) = \cwl(T',\pi')$ implies the existence of a bijection $\psi\colon C \to C'$ with $c_x = c_{\psi(x)}$ for all $x \in C$. Indeed, $\cwl(T,\pi) = \cwl(T',\pi')$ means that the multisets of stable colors coincide. By~\Cref{lem:refines,prop:ecc-wl-invariant}, eccentricity is determined by the stable $\cwl$ color, so the sub-multiset of colors realizing the minimum eccentricity is also determined. Hence $\mset{c_x : x \in C} = \mset{c_{x'} : x' \in C'}$, and a color-matching bijection $\psi$ exists.

We construct $\varphi$ recursively by depth, where the depth of a vertex is its distance to $C$ (resp. $C'$).

\emph{Base case (depth $0$).} Set $\varphi|_C \coloneqq \psi$. We then specify $\varphi$ on the children of each $x \in C$. Fix $x \in C$ and write $x' \coloneqq \psi(x)$.

\emph{Case 1: $\abs{C} = 1$.} Then $C = \{x\}$, the children of $x$ are all of $N(x)$, and similarly for $x'$. List them as $u_1, \ldots, u_k$ in the cyclic order $\pi_x$ (starting from any reference) and $u'_1, \ldots, u'_{k'}$ in the cyclic order $\pi'_{x'}$. By stability of $c$ and $c_x = c_{x'}$,
\[
    \bigl( c_{u_1}, \ldots, c_{u_k} \bigr)_\sim = \bigl( c_{u'_1}, \ldots, c_{u'_{k'}} \bigr)_\sim.
\]
In particular, $k = k'$. Pick any cyclic shift $\rho \in \Z_k$ with $c_{u_i} = c_{u'_{\rho(i)}}$ for all $i$, and define $\varphi(u_i) \coloneqq u'_{\rho(i)}$.

\emph{Case 2: $\abs{C} = 2$.} Write $C = \{x, y\}$ and $C' = \{x', y'\}$ with $y' = \psi(y)$. The children of $x$ are $N(x) \setminus \{y\}$, and the children of $x'$ are $N(x') \setminus \{y'\}$. Since $\pi_x$ is a cyclic permutation of $N(x)$ containing $y$, it admits a unique linear representative starting at $y$. Write it as
\[
    \pi_x: y \mapsto u_1 \mapsto \cdots \mapsto u_k \mapsto y,
\]
and analogously
\[
    \pi'_{x'}: y' \mapsto u'_1 \mapsto \cdots \mapsto u'_{k'} \mapsto y'.
\]
By stability of $c$ and $c_x = c_{x'}$,
\begin{equation}\label{eq:cyclic-equality-center}
    \bigl( c_y, c_{u_1}, \ldots, c_{u_k} \bigr)_\sim = \bigl( c_{y'}, c_{u'_1}, \ldots, c_{u'_{k'}} \bigr)_\sim,
\end{equation}
so in particular $k = k'$. Each $u_i$ is at depth $1$, while $y$ is at depth $0$. By~\Cref{lem:ecc-strictly-decreases,prop:ecc-wl-invariant,lem:refines}, $c_y \neq c_{u_i}$ for every $i$ and $c_{y'} \neq c_{u'_j}$ for every $j$. Hence $c_y = c_{y'}$ appears exactly once in each tuple of~\eqref{eq:cyclic-equality-center}, so the two tuples are equal as linear tuples:
\[
    \bigl( c_y, c_{u_1}, \ldots, c_{u_k} \bigr) = \bigl( c_{y'}, c_{u'_1}, \ldots, c_{u'_k} \bigr).
\]
In particular $c_{u_i} = c_{u'_i}$ for $i = 1, \ldots, k$. Define $\varphi(u_i) \coloneqq u'_i$. Proceed analogously at $y$, anchoring on $x$.

In both cases, by construction $\varphi$ commutes with $\pi_x$ and $\pi'_{x'}$ at each $x \in C$.

\emph{Inductive step ($d \geq 1$).} Assume $\varphi$ is defined on every vertex of $T$ at depth $\leq d$, that it is color-preserving, that it maps depth-$j$ vertices of $T$ bijectively onto depth-$j$ vertices of $T'$ for every $j \leq d$, that it preserves the parent relation, and that it commutes with the rotation systems at every vertex of depth $\leq d - 1$.

Fix $v \in V(T)$ at depth $d \geq 1$ and set $v' \coloneqq \varphi(v)$. Since $v \notin C$, $\mathrm{par}(v) \in N(v)$ is well-defined and has depth $d-1$. The cyclic permutation $\pi_v$ admits a unique linear representative starting at $\mathrm{par}(v)$. Write it as
\[
    \pi_v : \mathrm{par}(v) \mapsto u_1 \mapsto \cdots \mapsto u_k \mapsto \mathrm{par}(v),
\]
so $(u_1, \ldots, u_k)$ is the linear order of the children of $v$. Analogously write
\[
    \pi'_{v'} : \mathrm{par}(v') \mapsto u'_1 \mapsto \cdots \mapsto u'_{k'} \mapsto \mathrm{par}(v'),
\]
where $\mathrm{par}(v') = \varphi(\mathrm{par}(v))$ by the inductive hypothesis.

By stability of $c$ and $c_v = c_{v'}$,
\begin{equation}\label{eq:cyclic-equality}
    \bigl( c_{\mathrm{par}(v)}, c_{u_1}, \ldots, c_{u_k} \bigr)_\sim = \bigl( c_{\mathrm{par}(v')}, c_{u'_1}, \ldots, c_{u'_{k'}} \bigr)_\sim,
\end{equation}
so $k = k'$. Set $\delta_p \coloneqq c_{\mathrm{par}(v)} = c_{\mathrm{par}(v')}$. Since $v \notin C$,~\Cref{prop:parent-child-distinguishable} applies to the path $u_i - v - \mathrm{par}(v)$: $\delta_p \neq c_{u_i}$ for every $i$ (and similarly $\delta_p \neq c_{u'_j}$ for every $j$). Hence $\delta_p$ appears exactly once in each tuple of~\eqref{eq:cyclic-equality}, so the two tuples are equal as linear tuples:
\[
    \bigl( c_{\mathrm{par}(v)}, c_{u_1}, \ldots, c_{u_k} \bigr) = \bigl( c_{\mathrm{par}(v')}, c_{u'_1}, \ldots, c_{u'_k} \bigr).
\]
In particular $c_{u_i} = c_{u'_i}$ for $i = 1, \ldots, k$. Define $\varphi(u_i) \coloneqq u'_i$.

This extends $\varphi$ to depth $d+1$ and preserves colors and the parent relation. If $k=0$, both cyclic permutations fix the already matched parents, so the commuting condition holds automatically. If $k\geq1$, it follows from:
\[
    \varphi\bigl(\pi_v(\mathrm{par}(v))\bigr) = \varphi(u_1) = u'_1 = \pi'_{v'}(\mathrm{par}(v')) = \pi'_{\varphi(v)}(\varphi(\mathrm{par}(v))),
\]
for $i < k$,
\[
    \varphi\bigl(\pi_v(u_i)\bigr) = \varphi(u_{i+1}) = u'_{i+1} = \pi'_{v'}(u'_i) = \pi'_{\varphi(v)}(\varphi(u_i)),
\]
and
\[
    \varphi\bigl(\pi_v(u_k)\bigr) = \varphi(\mathrm{par}(v)) = \mathrm{par}(v') = \pi'_{v'}(u'_k) = \pi'_{\varphi(v)}(\varphi(u_k)).
\]

\emph{Conclusion.} By induction, $\varphi$ is defined on all of $V(T)$, is a color-preserving bijection $V(T) \to V(T')$, and commutes with the rotation systems at every vertex. Every edge of $T$ is either an edge between two vertices of $C$ (only when $\abs{C} = 2$, namely the central edge, which is mapped to the central edge of $T'$ via $\psi$) or has the form $\{u, \mathrm{par}(u)\}$ and is mapped to $\{\varphi(u), \mathrm{par}(\varphi(u))\}$, an edge of $T'$. Conversely, every edge of $T'$ arises this way. Hence $\varphi$ is a graph isomorphism preserving the rotation system.
\end{proof}

\begin{lemma}
\label{cor:cwl-identifies-trees}
Let $(T,\pi)$ be an embedded tree and let $(G,\pi')$ be any connected embedded graph. Then if $\cwl(T,\pi)=\cwl(G,\pi')$, $G$ is a tree.
\end{lemma}

\begin{proof}
Every stable $\cwl$ color determines the corresponding first-round color, which in turn determines the vertex degree. Hence, $T$ and $G$ have the same number $n$ of vertices and the same degree multiset. Therefore
\[
2\abs{E(G)}
=\sum_{v\in V(G)}\deg(v)
=\sum_{v\in V(T)}\deg(v)
=2(n-1).
\]
Thus $\abs{E(G)}=n-1$. Since $G$ is connected, it is a tree.
\end{proof}

\begin{proof}[Proof of \Cref{thm:tree-complete}]
If $(T,\pi) \isor (G,\pi')$, then $\cwl(T,\pi) = \cwl(G,\pi')$ by \Cref{thm:twl-invariant}. Conversely, if $\cwl(T,\pi) = \cwl(G,\pi')$, then $G$ is a tree by \Cref{cor:cwl-identifies-trees}, and \Cref{prop:twl-iso-construction} gives $(T,\pi) \isor (G,\pi')$.
\end{proof}

\section{Pebble game proofs}\label{app:pebble}

\subsection{Proof of Lemma \ref{lem:representations}}
\lemrotdart*
\begin{proof}
Let $\RR=\langle V,E,T\rangle$ and $\RR'=\langle V',E',T'\rangle$ be the rotation structures. Suppose first that $\varphi\colon(G,\pi)\to(G',\pi')$ is a rotation-system isomorphism. Since $\varphi$ is a graph isomorphism, it preserves $E$, and
\[
T(v,u,w)
\iff
\pi_v(u)=w
\iff
\pi'_{\varphi(v)}(\varphi(u))=\varphi(w)
\iff
T'(\varphi(v),\varphi(u),\varphi(w)).
\]
Hence $\varphi$ is an isomorphism $\RR\to\RR'$.

Conversely, let $\varphi\colon\RR\to\RR'$ be an isomorphism. Preservation of $E$ makes $\varphi$ a graph isomorphism. For $u\in N(v)$, let $w=\pi_v(u)$. Since $T(v,u,w)$, preservation of $T$ gives
\[
T'(\varphi(v),\varphi(u),\varphi(w)).
\]
By the uniqueness of the successor in the cyclic order at $\varphi(v)$,
\[
\pi'_{\varphi(v)}(\varphi(u))=\varphi(w)
=\varphi(\pi_v(u)).
\]
Thus $\varphi$ is a rotation-system isomorphism, proving
\[
(G,\pi)\isor(G',\pi')\iff\RR\cong\RR'.
\]

Now suppose that $\varphi\colon(G,\pi)\to(G',\pi')$ is a rotation-system isomorphism. Define
\[
\widehat\varphi\colon D\to D',
\qquad
\widehat\varphi(v,u)\coloneqq(\varphi(v),\varphi(u)).
\]
This is a bijection because $\varphi$ is a graph isomorphism. Moreover,
\[
\begin{aligned}
\widehat\varphi\bigl((v,u)^\sigma\bigr)
&=\widehat\varphi(v,\pi_v(u))\\
&=(\varphi(v),\varphi(\pi_v(u)))\\
&=(\varphi(v),\pi'_{\varphi(v)}(\varphi(u)))
=\widehat\varphi(v,u)^{\sigma'},
\end{aligned}
\]
and
\[
\widehat\varphi\bigl((v,u)^\tau\bigr)
=\widehat\varphi(u,v)
=(\varphi(u),\varphi(v))
=\widehat\varphi(v,u)^{\tau'}.
\]
Therefore $\widehat\varphi$ preserves $R_\sigma$ and $R_\tau$, and hence is an isomorphism $\D\to\D'$.

Conversely, let $\Phi\colon\D\to\D'$ be an isomorphism. Since it preserves $R_\sigma$ and $R_\tau$,
\[
\Phi(d^\sigma)=\Phi(d)^{\sigma'}
\quad\text{and}\quad
\Phi(d^\tau)=\Phi(d)^{\tau'}
\qquad\text{for every }d\in D.
\]
The $\sigma$-orbits are precisely the nonempty stars $D_v=\{(v,u):u\in N(v)\}$. Hence $\Phi$ induces a bijection $\varphi\colon V\to V'$ determined by
\[
\Phi(D_v)=D'_{\varphi(v)}.
\]
For a dart $(v,u)$, write $\Phi(v,u)=(\varphi(v),x)$. Commutation with $\tau$ gives
\[
\Phi(u,v)=\Phi(v,u)^{\tau'}=(x,\varphi(v)).
\]
Since $\Phi(u,v)\in D'_{\varphi(u)}$, we obtain $x=\varphi(u)$, and therefore
\[
\Phi(v,u)=(\varphi(v),\varphi(u)).
\]
It follows that $\varphi$ preserves adjacency. Finally,
\[
\begin{aligned}
(\varphi(v),\varphi(\pi_v(u)))
&=\Phi(v,\pi_v(u))
=\Phi\bigl((v,u)^\sigma\bigr)\\
&=\Phi(v,u)^{\sigma'}
=(\varphi(v),\pi'_{\varphi(v)}(\varphi(u))),
\end{aligned}
\]
so $\varphi(\pi_v(u))=\pi'_{\varphi(v)}(\varphi(u))$. Thus $\varphi$ is a rotation-system isomorphism. This proves
\[
(G,\pi)\isor(G',\pi')
\iff
\D\cong\D',
\]
and completes the proof.
\end{proof}

\subsection{Proof of Theorem \ref{thm:4_peb}}
\label{app:proofthm4peb}

In this section, we prove \cref{thm:4_peb}, which we restate here.

\thmfourpebbles*

The proof makes use of the idea of \emph{tracing a word}: Recall that a rotation system is defined by the two maps on darts $\sigma$ and $\tau$. Any word $w$ on the alphabet $\A=\{\sigma,\sigma^{-1},\tau\}$ defines a new map $w\colon D\to D$ by concatenation. For a given word $w$ of length $k$, we denote its letters by $w=w_1w_2\cdots w_k$.

For a dart $d_0$, for which a player has placed a pebble on both endpoints, and a word $w$, the player can \emph{trace}  $w$ starting from dart $d_0$ using one additional pebble. Let $d_0$ be the current dart. For $i=1$ to $k$, the player does the following depending on the next letter $w_i$. If $w_i=\tau$ no pebbles are placed, but the new current dart is $d_i:=w_i(d_{i-1})$. If $w_i\in\{\sigma,\sigma^{-1}\}$, the dart $d_i:=w_i(d_{i-1})$ contains a node $v$, which is not part of the current dart $d_{i-1}$, unless the tail of $d_{i-1}$ has degree~$1$, in which case $d_i=d_{i-1}$ and $v$ is its head. The player places a pebble on $v$ using an unused pebble at the first step or, in any later step, the unique pebble out of the three tracing pebbles that is not placed on $d_{i-1}$, or one of the two that share a node if all three are placed on $d_{i-1}$. The dart $d_i$ becomes the new current dart.

We say a pair of darts $(u_1,u_2)\in D$, $(v_1,v_2)\in D'$ is \emph{pebbled} if two pebbles lie on $u_1$ and $u_2$, and their counterparts on $v_1$ and $v_2$.

\begin{lemma}
    \label{lemma:tracing}
    Let $d$, $d'$ be a pebbled pair of darts. If Spoiler traces a word $w$ in $G$ from $d$, then Duplicator has to trace $w$ in $G'$ from $d'$ to avoid losing the game.
\end{lemma}
\begin{proof}
At any point in the game, let $d=(u_1,u_2)$, $d'=(v_1,v_2)$ be the pair of current darts in the tracing of $w$ for Spoiler and Duplicator.
Consider a situation where Spoiler places the third pebble on node $u_3$. Since this corresponds to a letter $\sigma$ (resp. $\sigma^{-1}$) in $w$, we have $T(u_1,u_2,u_3)$ (resp. $T(u_1,u_3,u_2)$).
Now there exists a unique node $v_3$ such that $T'(v_1,v_2,v_3)$ (resp. $T'(v_1,v_3,v_2)$).
Since the pebbles are named, 
Duplicator must place the pebble on $v_3$, as otherwise, the partial isomorphism would be violated.
\end{proof}
We say a word $w$ is a \emph{loop} at dart $d$ if $d^w:=w(d)$ is equal to $d$. To win the game, Spoiler will select a dart $d$ (by putting pebbles on its endpoints), and for any dart $d'$ that Duplicator may choose as a response, trace a word $w$, which is a loop at exactly one of $d$ and $d'$. After tracing the word, Spoiler will be able to force a violation and win the game. The following lemma, restated from \cref{sec:twlr}, shows the existence of such a word.

\lemmaword*
\begin{proof}
    Without loss of generality, assume that $m=|D|/2$.
    For each $d\in D$ fix a shortest word $r_d\in\W$ with $d_0^{r_d}=d$. We get $\abs{r_d}\le 2m-1$ as the underlying graph is connected.
    Define $\Phi\colon D\to D'$ by $\Phi(d)\coloneqq(d_0')^{r_d}$. In particular $\Phi(d_0)=d_0'$. We distinguish three cases.

    \emph{Case 1: $\Phi$ is not injective.} Pick $d\neq e$ with $\Phi(d)=\Phi(e)$ and set $w\coloneqq r_d\,r_e^{-1}$. Then $(d_0')^{w}=\Phi(d)^{r_e^{-1}}=\Phi(e)^{r_e^{-1}}=(d_0')^{r_e\,r_e^{-1}}=d_0'$, while $d_0^{w}=d^{\,r_e^{-1}}\neq d_0$, since $d^{\,r_e^{-1}}=d_0$ would give $d=d_0^{r_e}=e$. Here $\abs{w}\le 4m-2$.
    
    \emph{Case 2: $\Phi$ is injective but does not commute with the action of $\W$.} There are $d\in D$ and $s\in\A$ with $\Phi(d^{s})\neq \Phi(d)^{s}$. Set $w\coloneqq r_d\,s\,r_{d^{s}}^{-1}$. It is a loop at $d_0$, since $d_0^{w}=(d^{s})^{r_{d^{s}}^{-1}}=d_0$. It is not a loop at $d_0'$:
    \[
    (d_0')^{w}=\big(\Phi(d)^{s}\big)^{r_{d^{s}}^{-1}}\neq\big(\Phi(d^{s})\big)^{r_{d^{s}}^{-1}}=(d_0')^{r_{d^{s}}\,r_{d^{s}}^{-1}}=d_0',
    \]
    the middle inequality because $\Phi(d)^{s}\neq \Phi(d^{s})$ and $r_{d^{s}}^{-1}$ acts injectively. Here $\abs{w}\le 4m-1$.
    
    \emph{Case 3: $\Phi$ is injective and commutes with the action of $\W$}, i.e.\ $\Phi(d^{s})=\Phi(d)^{s}$ for all $d\in D$, $s\in\A$. Then $\Phi$ is a bijection: The image of $\Phi$ contains $d_0'$ and is closed under $\sigma$ and $\tau$. Since the underlying graph is connected, $\Phi$ is surjective. Moreover, for $s\in\{\sigma,\tau\}$, 
    $$R_s(d,e)\Leftrightarrow e=d^s \Leftrightarrow \Phi(e)=\Phi(d)^s \Leftrightarrow R_s'(\Phi(d),\Phi(e)).$$

    Hence $\Phi$ is an isomorphism between relational structures $\D\cong\D'$, contradicting the lemma assumption.

\end{proof}

\input{figures/pebble_cube}

Now, we can prove the theorem. See \Cref{fig:pebble-trace,fig:pebble-cube} for a visualization of Spoiler's strategy.

\begin{proof}[Proof of \cref{thm:4_peb}]
    Let $(G,\pi)$ and $(G',\pi')$ be connected embedded graphs with non-isomorphic rotation structures $\RR$ and $\RR'$. We present a strategy for Spoiler and show that it is a winning strategy. 

    Spoiler starts by setting the first pebble on an arbitrary node $u_1\in V(G)$. Duplicator may respond with node $v_1\in V(G')$. Spoiler sets a second pebble on a node $u_2$ that is adjacent to $u_1$. Duplicator has to respond with a node $v_2$ adjacent to $v_1$. These four pebbles define the two darts $d:=(u_1,u_2)$ in $G$ and $d':=(v_1,v_2)$ in $G'$.

    By \cref{lem:word}, there exists a word $w$, which is a loop at exactly one of $d$ and $d'$. Without loss of generality, assume it loops at $d$. Consider the non-equal darts $d'$ and $w(d')=:(v_3,v_4)$. We assume $v_1\neq v_3$. The case $v_2\neq v_4$ is proven analogously. Now, Spoiler places a pebble on $u_1$, which we call the \emph{anchor} and which will never be moved. Duplicator has to respond by placing a pebble on $v_1$.
    
    Spoiler continues by tracing the word $w$ in $G$. By \cref{lemma:tracing}, Duplicator's moves are forced to be tracing $w$ in $G'$.
    
    Then, as $w$ is a loop in $G$, the anchor pebble and one of the three pebbles used for tracing by Spoiler lie on the node $u_1$. However, in $G'$, the anchor lies on $v_1$, while the tracing pebble arrives at $v_3$, which are distinct. Hence, after tracing $w$, the pebbles do not form a partial isomorphism from $G$ to $G'$ and Spoiler wins.
    As $|w|\leq 4m-1$ and there are 3 initial moves before $w$ is traced, the total number of rounds is at most $4m+2$.
\end{proof}

We now generalize the theorem statement to the more general case where we not only distinguish connected rotation structures, but also rotation structures from any other relational structure with the same vocabulary.

\begin{theorem}
    \label{thm:4_peb_general}
    Let $\RR=\langle V,E,T\rangle$ be a rotation structure and $\RR'=\langle V',E',T'\rangle$ be a non-isomorphic relational structure with the same vocabulary, and let $m=\min\{\abs{E},\abs{E'}\}$. Then Spoiler has a winning strategy in the 4-pebble game $\EF^4(\RR,\RR')$ using at most $4m+2$ rounds.
\end{theorem}

\begin{proof}
We only need to consider the case where $\RR'$ is not a rotation structure, the underlying graph $G'$ is disconnected, $G'$ is not a simple graph, or $E' = \varnothing$, as all other cases are covered by \cref{thm:4_peb}.

If $E'(x',x')$ holds for some $x'$, Spoiler pebbles $x'$. If $E'(x',y')$ holds but $E'(y',x')$ does not, Spoiler pebbles $x'$ and $y'$. If $E'=\varnothing$, Spoiler pebbles the endpoints of an edge of $G$. In each case, Duplicator cannot respond without violating the partial isomorphism, as $E$ is irreflexive, symmetric and non-empty. Otherwise, $E'$ is the edge relation of a simple graph $G'$ with at least one edge.

We distinguish four cases:

(1) {There exist $x',y',z'$ with $T'(x',y',z')$ and $y'\not\in N(x')$ or $z' \not\in N(x')$:} Spoiler pebbles $x',y',z'$. No matter where Duplicator chooses to place the corresponding $3$ pebbles, either the adjacency or the rotation relation is violated, and Spoiler wins.

(2) {$T'$ is not a permutation of the neighbors of a node $x'$, i.e. $T'(x',y',\cdot)$ or $T'(x',\cdot,y')$ does not have a unique solution for $y'\in N_{G'}(x')$:} We only consider the former case, as the latter is proven analogously. If both $T'(x',y',z'_1)$ and $T'(x',y',z'_2)$ hold for some $x',y',z'_1,z'_2$, then Spoiler pebbles these 4 vertices and wins as $T(x,y,\cdot)$ has a unique solution. If $T'(x',y',\cdot)$ does not have any solution, then Spoiler pebbles \(x'\) and \(y'\). After Duplicator responds with \(x\) and \(y\), Spoiler pebbles the unique successor \(z\) of \(y\) around \(x\), for which \(T(x,y,z)\) holds, and Duplicator cannot respond without violating the partial isomorphism for $T'$.

(3) {$T'$ is a permutation but not a single cycle of the neighbors of a node $x'$.} First suppose $|E|\leq |E'|$. Let $T'_{x'}$ denote the permutation at $x'$. Spoiler pebbles $x'$. Let $x$ be Duplicator's answer. Spoiler pebbles $y_1',y_2'\in N_{G'}(x')$ in distinct $T'_{x'}$-cycles. Duplicator is forced to answer $y_1,y_2\in N_G(x)$.
As $T$ is a cyclic permutation of $N_G(x)$, there is $r$ such that the word $\sigma^r$ satisfies $(x,y_2)=\sigma^r(x,y_1)$. Then, Spoiler traces $\sigma^r$ and wins the game: Duplicator's moves are forced by \cref{lemma:tracing} to stay in the $T'_{x'}$-cycle of $y_1'$, and there will be 2 pebbles on $y_2$, but only one on $y_2'$.
If instead $|E'|\leq |E|$, then the word $\sigma^r$ might have length exceeding $4m-1$. In that case, there is an $r'<r$ such that $\sigma^{r'}$ loops at $y_2'$, but not at $y_2$, namely the length $r'$ of the $T'_{x'}$-cycle of $y_2'$, as $r'\leq\deg(x')-1\leq m-1<r<\deg(x)$. Thus, Spoiler wins after moving the pebble from $y_1'$ onto $y_2'$, where it stays, and tracing $\sigma^{r'}$ from $(x',y_2')$. Since $r'\leq|E'|=m$, Spoiler wins in at most $4m+2$ rounds.

(4) {$G'$ is disconnected.} Recall that $G$ is connected. First suppose $|E|\leq |E'|$. Spoiler pebbles two vertices $u',v'$ of $V'$ which are not connected. Let $u,v$ be Duplicator's responses. Let $P$ be a path connecting $ u$ and $ v$ in $G$. Using the 2 remaining pebbles and the one on $u'$, Spoiler places pebbles moving along $P$ and wins, as Duplicator's moves are forced to preserve the edge relation, so they stay in the component of $u'$, and there will be 2 pebbles on $v$, but only one on $v'$.
If $|E'|\leq |E|$, then choose a component $H'$ of $G'$ with at least one edge. By the previous cases, we can assume that $\RR'$ restricted to $H'$ is a rotation structure $\RR'_{H'}$. By \cref{thm:4_peb}, played from a dart of $H'$, Spoiler wins in $4\min\{|E|,|E(H')|\}+2\leq 4m+2$ moves, as the anchor and the tracing moves keep all pebbles of $\RR'$ in $H'$. If $\RR'_{H'}\cong\RR$ instead, then $|E(H')|=|E|\geq|E'|$, so the other components of $G'$ are isolated vertices, and Spoiler wins by pebbling one of them and then a neighbor of Duplicator's answer.
\end{proof}

Together with~\Cref{thm:pebble_wl} and~\Cref{prop:twltight}, this result allows us to state that the $\wl$-dimension of embedded graphs is exactly $3$.

\subsection{Proof of Proposition \ref{prop:twltight}} \label{app:proptwltight}
Our next result in this section is an example showing that \cref{thm:4_peb,thm:4_peb_general} are tight in the sense that reducing the $k$-TWL$^\RR$ dimension to $k=2$, i.e., the number of pebbles to three, does not yield completeness.

\proptwltight*

\begin{proof}
The planar embedding of $Q_3$ in~\Cref{fig:express_c} has six faces of degree $4$, whereas the toroidal embedding has four faces of degree $6$. Hence, they are non-equivalent.

A direct computation, reproducible with \emph{twl-compare} on \emph{figure2c\_cube\_planar\_and\_toroidal} in \emph{twl/express/paper\_examples} of our \href{https://github.com/fraflads/Topological-WL}{implementation}, shows that joint refinement with shared hashes assigns the ordered pairs within each embedding four common stable colors, indexed by graph distance. Their multiplicities are $8,24,24,8$ for distances $0,1,2,3$, respectively. The colors depend only on the distance because, as all degrees are $3$, the relation $T$ only orders the endpoints of paths of length two around their middle vertex, and for every pair $x,y$ and each choice of the middle vertex among $x$, $y$ and $z$, the vertices $z$ completing such a path realize both orders equally often in each embedding.
Thus, $\ktwlr{2}$ does not distinguish the embeddings, and consequently neither does $\ktwlr{2}_{cf}$.
\end{proof}

\subsection{Proof of Theorem \ref{thm:3_peb}}
\label{app:proof_of_thm3peb}
In this section, we prove \cref{thm:3_peb}, which we restate here.

\thmthreepebbles*

The proof of \cref{thm:3_peb} follows the proof of \cref{thm:4_peb} closely. Instead of pebbling the two endpoints of a dart, Spoiler and Duplicator place pebbles on the darts themselves. The definition of \emph{tracing} is adapted from \cref{app:proofthm4peb} for dart structures in the following way: A player can trace a word $w$ of length $k$ starting from a pebbled dart $d_0$ with pebble $p$ using one additional pebble $q$. For $i=1$ to $k$, the player pebbles the dart $d_i=w_i(d_{i-1})$ using $q$ if $i$ is odd and $p$ if $i$ is even.

\begin{proof}[Proof of Theorem \ref{thm:3_peb}]
The following describes Spoiler's strategy and proves that it is a winning strategy. Spoiler starts by placing the first pebble on an arbitrary dart $d\in D$. Let $d'$ be Duplicator's response. Spoiler puts another pebble on $d$, which we call the anchor, and Duplicator has to respond by pebbling $d'$. Now, Spoiler traces the word $w$ given by \cref{lem:word}, starting from $d$ with $p$ the first pebble. Analogously to \cref{lemma:tracing}, Duplicator has to respond by tracing $w$. As $w$ is a loop in $\D$, but not in $\D'$ (the other case is symmetric), Spoiler has one more pebble on $d$ after tracing $w$ than Duplicator has on $d'$, thus violating the partial isomorphism. The number of rounds is bounded by two initial rounds for pebbling $d$ twice and the length of $w$, which is at most $4m-1$.
\end{proof}

Analogously to~\Cref{thm:4_peb}, we now generalize the theorem statement to the general case where $\D'$ is any relational structure with the same vocabulary.
The proof follows the same pattern. An empty universe is detected directly, and so is the case where $R'_\sigma$ and $R'_\tau$ are not of the form $R'_\sigma(d,e)\iff\sigma(d)=e$ and $R'_\tau(d,e)\iff\tau(d)=e$ for a permutation $\sigma$ and an involution $\tau$ of $D'$. Otherwise, disconnectedness or a loop edge is detected by tracing a word.
The only case requiring a separate argument is that of parallel edges treated below, where two distinct darts in one $\sigma$-orbit have reverses in a common $\sigma$-orbit. This case does not arise for rotation structures: there, edges are given by the binary relation $E'$, so two vertices are joined by at most one edge.

\begin{lemma}\label{lem:parallel-darts}
Let $\D=\langle D,R_\sigma,R_\tau\rangle$ be a dart structure and $\D'=\langle D',R'_\sigma,R'_\tau\rangle$ be a non-isomorphic relational structure with the same vocabulary, and let $m=\min\{\abs{D},\abs{D'}\}/2$.
Suppose distinct elements $d',e'$ lie in the same $\sigma$-orbit, and $(d')^{\tau},(e')^{\tau}$ also lie in the same $\sigma$-orbit.
Then Spoiler has a winning strategy in the 3-pebble game $\EF^3(\D,\D')$ using at most $2m+1$ rounds.
\end{lemma}

\begin{proof}

Spoiler pebbles $d'$ and keeps this pebble there, every word below is traced from $d'$ with the other two pebbles. Let $d$ be the dart pebbled with Duplicator's response, let $k$ and $l$ be the lengths of the $\sigma$-orbits of $d$ and $d^{\tau}$, and let $k'$ and $l'$ be those of $d'$ and $(d')^{\tau}$. If $k\neq k'$, then $\sigma^{\min\{k,k'\}}$ is a loop at exactly one of $d$ and $d'$, and Spoiler wins tracing it. If $k=k'$ and $l\neq l'$, the same holds for $\tau\sigma^{\min\{l,l'\}}\tau$. Otherwise, choose the least $r,s\geq 0$ with $(d')^{\sigma^r}=e'$ and $(d')^{\tau\sigma^s}=(e')^{\tau}$. Since $e'\neq d'$, we have $0<r<k'=k$ and $s<l'=l$, so $d$ and $d^{\sigma^r}$ are distinct darts with the same tail. By the simplicity of the underlying graph, their heads differ, so their reverses lie in different $\sigma$-orbits. Thus Spoiler wins tracing $\sigma^r\tau\sigma^{-s}\tau$, since $(d')^{\sigma^r\tau\sigma^{-s}\tau}=d'$ but $d^{\sigma^r\tau\sigma^{-s}\tau}\neq d$.

The first word has length $\min\{k,k'\}\leq 2m$. Since neither underlying graph has self-loops, $k+l\leq\abs{D}$ and $k'+l'\leq\abs{D'}$, so the second word, of length $\min\{l,l'\}+2$ with $k=k'\geq 2$, and the third, of length $r+s+2\leq k+l=k'+l'$, also have length at most $2m=\min\{\abs{D},\abs{D'}\}$.
Therefore, counting the first move, Spoiler wins after at most $2m+1$ rounds.
\end{proof}

Together with~\Cref{thm:pebble_wl} and the failure of $\ktwld{1}$ on the example of~\Cref{fig:express_a} (see \Cref{prop:cwl-twld1-incomparable} and~\Cref{fig:two-brooms-darts-full}), this result allows us to state that the $\wl$-dimension of dart structures is exactly $2$.

\section{The full expressivity hierarchy}\label{app:other-expressivity}

In this section, we present the expressivity relationships across different algorithms. Note that, since $\ktwlr{3}$ and $\ktwld{2}$ are complete, when comparing another algorithm against them, it suffices to provide a pair of non-equivalent embedded graphs that the algorithm fails to distinguish.

\colorlet{degone}{pGold}
\colorlet{degtwo}{pRose}
\colorlet{degbig}{pGreen}
\colorlet{sigred}{pWine}
\colorlet{purpv}{pPurple}
\colorlet{fbg}{pCyan!40}   %
\colorlet{faceblue}{pCyan!40}

\tikzset{
  vone/.style={circle, draw=black, line width=0.3pt, fill=degone,
               inner sep=0pt, minimum size=4.4pt},
  vtwo/.style={circle, draw=black, line width=0.3pt, fill=degtwo,
               inner sep=0pt, minimum size=4.4pt},
  vbig/.style={circle, draw=black, line width=0.3pt, fill=purpv,
               inner sep=0pt, minimum size=5.6pt},
  dv/.style  ={circle, fill=degbig, inner sep=0pt, minimum size=2.6pt},
  tau/.style ={line width=0.7pt, black},
  sig/.style ={line width=0.7pt, sigred,
               -{Stealth[length=4pt,width=3.4pt]}},
}

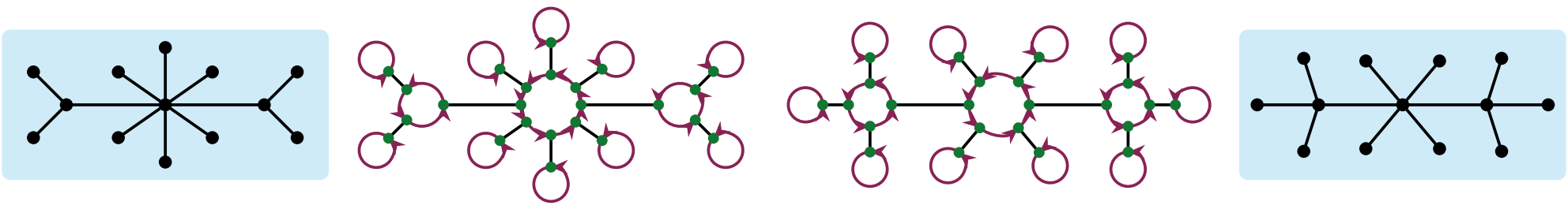
\begin{figure}[t]
\centering
\begin{tikzpicture}[scale=0.3]

\begin{scope}[shift={(0.24,0)}]
  \fill[faceblue,rounded corners=2pt] (-4.51,-2.05) rectangle (4.51,2.05);

  \coordinate (b)  at (-2.760, 0.000);
  \coordinate (a)  at ( 0.000, 0.000);
  \coordinate (c)  at ( 2.760, 0.000);
  \coordinate (a1) at (-1.311,-0.918);   \coordinate (a2) at ( 0.000,-1.600);
  \coordinate (a3) at ( 1.311,-0.918);   \coordinate (a4) at ( 1.311, 0.918);
  \coordinate (a5) at ( 0.000, 1.600);   \coordinate (a6) at (-1.311, 0.918);
  \coordinate (b1) at (-3.679, 0.919);   \coordinate (b2) at (-3.679,-0.919);
  \coordinate (c1) at ( 3.679,-0.919);   \coordinate (c2) at ( 3.679, 0.919);

  \fill[fbg,rounded corners=2pt] (-4.56,-2.1) rectangle (4.56,2.1);

  \draw[ge] (a)--(b) (a)--(c)
            (a)--(a1) (a)--(a2) (a)--(a3) (a)--(a4) (a)--(a5) (a)--(a6)
            (b)--(b1) (b)--(b2) (c)--(c1) (c)--(c2);

  \foreach \n in {a1,a2,a3,a4,a5,a6,b1,b2,c1,c2} \node[vtx] at (\n) {};
  \foreach \n in {a,b,c}                          \node[vtx] at (\n) {};
\end{scope}

\begin{scope}[shift={(11,0)}]
  \draw[tau] (-0.840,0.000)--(-3.000,0.000);
  \draw[tau] (-0.688,-0.482)--(-1.425,-0.998);
  \draw[tau] (-0.000,-0.840)--(-0.000,-1.740);
  \draw[tau] (0.688,-0.482)--(1.425,-0.998);
  \draw[tau] (0.840,0.000)--(3.000,0.000);
  \draw[tau] (0.688,0.482)--(1.425,0.998);
  \draw[tau] (0.000,0.840)--(0.000,1.740);
  \draw[tau] (-0.688,0.482)--(-1.425,0.998);
  \draw[tau] (-4.024,0.424)--(-4.533,0.933);
  \draw[tau] (-4.024,-0.424)--(-4.533,-0.933);
  \draw[tau] (4.024,-0.424)--(4.533,-0.933);
  \draw[tau] (4.024,0.424)--(4.533,0.933);
  \draw[sig] (-0.840,0.000) arc (180.00:215.00:0.840);
  \draw[sig] (-0.688,-0.482) arc (215.00:270.00:0.840);
  \draw[sig] (-0.000,-0.840) arc (270.00:325.00:0.840);
  \draw[sig] (0.688,-0.482) arc (325.00:360.00:0.840);
  \draw[sig] (0.840,0.000) arc (0.00:35.00:0.840);
  \draw[sig] (0.688,0.482) arc (35.00:90.00:0.840);
  \draw[sig] (0.000,0.840) arc (90.00:145.00:0.840);
  \draw[sig] (-0.688,0.482) arc (145.00:180.00:0.840);
  \draw[sig] (-3.000,0.000) arc (0.00:135.00:0.600);
  \draw[sig] (-4.024,0.424) arc (135.00:225.00:0.600);
  \draw[sig] (-4.024,-0.424) arc (225.00:360.00:0.600);
  \draw[sig] (3.000,0.000) arc (180.00:315.00:0.600);
  \draw[sig] (4.024,-0.424) arc (315.00:405.00:0.600);
  \draw[sig] (4.024,0.424) arc (45.00:180.00:0.600);
  \draw[sig] (-1.425,-0.998) arc (35.00:395.00:0.480);
  \draw[sig] (-0.000,-1.740) arc (90.00:450.00:0.480);
  \draw[sig] (1.425,-0.998) arc (145.00:505.00:0.480);
  \draw[sig] (1.425,0.998) arc (215.00:575.00:0.480);
  \draw[sig] (0.000,1.740) arc (270.00:630.00:0.480);
  \draw[sig] (-1.425,0.998) arc (325.00:685.00:0.480);
  \draw[sig] (-4.533,0.933) arc (315.00:675.00:0.480);
  \draw[sig] (-4.533,-0.933) arc (45.00:405.00:0.480);
  \draw[sig] (4.533,-0.933) arc (135.00:495.00:0.480);
  \draw[sig] (4.533,0.933) arc (225.00:585.00:0.480);
  \node[dv] at (-0.840,0.000) {};
  \node[dv] at (-0.688,-0.482) {};
  \node[dv] at (-0.000,-0.840) {};
  \node[dv] at (0.688,-0.482) {};
  \node[dv] at (0.840,0.000) {};
  \node[dv] at (0.688,0.482) {};
  \node[dv] at (0.000,0.840) {};
  \node[dv] at (-0.688,0.482) {};
  \node[dv] at (-3.000,0.000) {};
  \node[dv] at (-4.024,0.424) {};
  \node[dv] at (-4.024,-0.424) {};
  \node[dv] at (3.000,0.000) {};
  \node[dv] at (4.024,-0.424) {};
  \node[dv] at (4.024,0.424) {};
  \node[dv] at (-1.425,-0.998) {};
  \node[dv] at (-0.000,-1.740) {};
  \node[dv] at (1.425,-0.998) {};
  \node[dv] at (1.425,0.998) {};
  \node[dv] at (0.000,1.740) {};
  \node[dv] at (-1.425,0.998) {};
  \node[dv] at (-4.533,0.933) {};
  \node[dv] at (-4.533,-0.933) {};
  \node[dv] at (4.533,-0.933) {};
  \node[dv] at (4.533,0.933) {};
\end{scope}

\begin{scope}[shift={(23.5,0)}]
  \draw[tau] (-0.840,0.000)--(-3.000,0.000);
  \draw[tau] (-0.540,-0.643)--(-1.118,-1.333);
  \draw[tau] (0.540,-0.643)--(1.118,-1.333);
  \draw[tau] (0.840,0.000)--(3.000,0.000);
  \draw[tau] (0.540,0.643)--(1.118,1.333);
  \draw[tau] (-0.540,0.643)--(-1.118,1.333);
  \draw[tau] (-3.600,0.600)--(-3.600,1.320);
  \draw[tau] (-4.200,0.000)--(-4.920,0.000);
  \draw[tau] (-3.600,-0.600)--(-3.600,-1.320);
  \draw[tau] (3.600,-0.600)--(3.600,-1.320);
  \draw[tau] (4.200,0.000)--(4.920,0.000);
  \draw[tau] (3.600,0.600)--(3.600,1.320);
  \draw[sig] (-0.840,0.000) arc (180.00:230.00:0.840);
  \draw[sig] (-0.540,-0.643) arc (230.00:310.00:0.840);
  \draw[sig] (0.540,-0.643) arc (310.00:360.00:0.840);
  \draw[sig] (0.840,0.000) arc (0.00:50.00:0.840);
  \draw[sig] (0.540,0.643) arc (50.00:130.00:0.840);
  \draw[sig] (-0.540,0.643) arc (130.00:180.00:0.840);
  \draw[sig] (-3.000,0.000) arc (0.00:90.00:0.600);
  \draw[sig] (-3.600,0.600) arc (90.00:180.00:0.600);
  \draw[sig] (-4.200,0.000) arc (180.00:270.00:0.600);
  \draw[sig] (-3.600,-0.600) arc (270.00:360.00:0.600);
  \draw[sig] (3.000,0.000) arc (180.00:270.00:0.600);
  \draw[sig] (3.600,-0.600) arc (270.00:360.00:0.600);
  \draw[sig] (4.200,0.000) arc (0.00:90.00:0.600);
  \draw[sig] (3.600,0.600) arc (90.00:180.00:0.600);
  \draw[sig] (-1.118,-1.333) arc (50.00:410.00:0.480);
  \draw[sig] (1.118,-1.333) arc (130.00:490.00:0.480);
  \draw[sig] (1.118,1.333) arc (230.00:590.00:0.480);
  \draw[sig] (-1.118,1.333) arc (310.00:670.00:0.480);
  \draw[sig] (-3.600,1.320) arc (270.00:630.00:0.480);
  \draw[sig] (-4.920,0.000) arc (360.00:720.00:0.480);
  \draw[sig] (-3.600,-1.320) arc (90.00:450.00:0.480);
  \draw[sig] (3.600,-1.320) arc (90.00:450.00:0.480);
  \draw[sig] (4.920,0.000) arc (180.00:540.00:0.480);
  \draw[sig] (3.600,1.320) arc (270.00:630.00:0.480);
  \node[dv] at (-0.840,0.000) {};
  \node[dv] at (-0.540,-0.643) {};
  \node[dv] at (0.540,-0.643) {};
  \node[dv] at (0.840,0.000) {};
  \node[dv] at (0.540,0.643) {};
  \node[dv] at (-0.540,0.643) {};
  \node[dv] at (-3.000,0.000) {};
  \node[dv] at (-3.600,0.600) {};
  \node[dv] at (-4.200,0.000) {};
  \node[dv] at (-3.600,-0.600) {};
  \node[dv] at (3.000,0.000) {};
  \node[dv] at (3.600,-0.600) {};
  \node[dv] at (4.200,0.000) {};
  \node[dv] at (3.600,0.600) {};
  \node[dv] at (-1.118,-1.333) {};
  \node[dv] at (1.118,-1.333) {};
  \node[dv] at (1.118,1.333) {};
  \node[dv] at (-1.118,1.333) {};
  \node[dv] at (-3.600,1.320) {};
  \node[dv] at (-4.920,0.000) {};
  \node[dv] at (-3.600,-1.320) {};
  \node[dv] at (3.600,-1.320) {};
  \node[dv] at (4.920,0.000) {};
  \node[dv] at (3.600,1.320) {};
\end{scope}

\begin{scope}[shift={(34.76,0)}]
  \fill[faceblue,rounded corners=2pt] (-4.51,-2.05) rectangle (4.51,2.05);

  \coordinate (y)  at (-2.346, 0.000);
  \coordinate (x)  at ( 0.000, 0.000);
  \coordinate (z)  at ( 2.346, 0.000);
  \coordinate (x1) at (-1.028,-1.226);   \coordinate (x2) at ( 1.028,-1.226);
  \coordinate (x3) at ( 1.028, 1.226);   \coordinate (x4) at (-1.028, 1.226);
  \coordinate (y1) at (-2.760, 1.300);   \coordinate (y2) at (-4.060, 0.000);
  \coordinate (y3) at (-2.760,-1.300);
  \coordinate (z1) at ( 2.760,-1.300);   \coordinate (z2) at ( 4.060, 0.000);
  \coordinate (z3) at ( 2.760, 1.300);

  \fill[fbg,rounded corners=2pt] (-4.56,-2.1) rectangle (4.56,2.1);

  \draw[ge] (x)--(y) (x)--(z)
            (x)--(x1) (x)--(x2) (x)--(x3) (x)--(x4)
            (y)--(y1) (y)--(y2) (y)--(y3)
            (z)--(z1) (z)--(z2) (z)--(z3);

  \foreach \n in {x1,x2,x3,x4,y1,y2,y3,z1,z2,z3} \node[vtx] at (\n) {};
  \foreach \n in {x,y,z}                          \node[vtx] at (\n) {};
\end{scope}

\end{tikzpicture}
\caption{The two embedded trees of~\Cref{fig:express_a} and their corresponding dart structures that $\ktwld{1}$ fails to distinguish. The green vertices represent the darts, the black (undirected) edges are the $R_\tau$ relations, and the red (directed) edges the $R_\sigma$ relations.}
\label{fig:two-brooms-darts-full}
\end{figure}

\begin{proposition}\label{prop:twlr2-refines-cwl}
$\cwl \preceq \ktwlr{2}$: for any embedded graphs $(G,\pi)$ and $(G',\pi')$ with rotation structures $\RR,\RR'$, we have:
$$\RR\equiv_{\ktwlr{2}}\RR' \implies (G,\pi)\equiv_{\cwl}(G',\pi').$$
\end{proposition}

\begin{proof}

Let $c_{uv}$ denote the pair colors after joint stabilization, using shared hashes, and define the \emph{diagonal color} of $u$ as $b_u=c_{uu}$. Stability means that the partition of the pairs no longer changes, so $c_{uv}$ determines the aggregate $\mset{(\atp_\RR(u,v,w),c_{wv},c_{uw}):w\in V}$ that produced the next color. The substitutions $w=u,v$, identifiable through the equality atoms, show that $c_{uv}$ determines $b_u$ and $b_v$. For $uv\in E(G)$, the unique substitution satisfying $T(u,v,w)$, namely $w=\pi_u(v)$, similarly shows that $c_{uv}$ determines $c_{u,\pi_u(v)}$.

Suppose $b_u=b_{u'}$. This means that their aggregate multisets agree. Restricting to substitutions corresponding to neighbors, identifiable through the edge atoms, and considering just the third component of the aggregate tuples, we get that $\mset{c_{uv}:v\in N(u)}=\mset{c_{u'v'}:v'\in N(u')}$. In particular, both vertices have the same degree $d$.

Choose $v\in N(u)$ and $v'\in N(u')$ with $c_{uv}=c_{u'v'}$. Iterating the successor argument gives $c_{u,\pi_u^i(v)}=c_{u',(\pi'_{u'})^i(v')}$ for $0\leq i<d$. Since pair colors determine the two corresponding diagonal colors, the cyclic tuples of $b$-colors around $u$ and $u'$ coincide.

We are ready to prove by induction that $b$ determines the $\cwl$ coloring at every iteration.
Denoting by $a_u^{(t)}$ the $\cwl$ color of $u$ at iteration $t$, we show that, for every $t\geq0$, there exists $f_t$ such that $a_u^{(t)}=f_t(b_u)$ for every vertex $u$ in either graph.

For the base case, we can take $f_0$ as a constant. Given $f_t$, the color $b_u$ determines both $f_t(b_u)$ and the cyclic tuple of neighbor colors $f_t(b_v)$, i.e., the $\cwl$ color of $u$ and the cyclic tuple of its neighbors' $\cwl$ colors at iteration $t$, which in turn determine the next $\cwl$ color, defining $f_{t+1}(b_u)$.

Equality atoms distinguish diagonal from off-diagonal pairs, so equal pair-color multisets imply equal diagonal-color multisets, and hence $(G,\pi)\equiv_{\cwl}(G',\pi')$.
\end{proof}

\begin{proposition}\label{prop:twlr2-refines-twld1}
$\ktwld{1} \preceq \ktwlr{2}$: for two embedded graphs with rotation structures $\RR,\RR'$ and dart structures $\D,\D'$, we have:
$$\RR\equiv_{\ktwlr{2}}\RR' \implies \D\equiv_{\ktwld{1}}\D'.$$
\end{proposition}

\begin{proof}
Assume $\RR\equiv_{\ktwlr{2}}\RR'$. Let $c_{uv}$ denote their $\ktwlr{2}$ jointly stable pair colors, and write $c_d=c_{uv}$ for a dart $d=(u,v)$. Adjacency atoms identify darts, so the multiset $M=\mset{c_d:d\in D}$ agrees in both structures.

Remember that $c_d=c_{uv}$ determines $\mset{(\atp_\RR(u,v,w),c_{wv},c_{uw}):w\in V}$.
Retracing the proof of~\Cref{prop:twlr2-refines-cwl}, $c_d$ determines $\deg(u)$. The unique substitutions satisfying $T(u,v,w)$ and $T(u,w,v)$ show that it also determines $c_{d^\sigma}$ and $c_{d^{\sigma^{-1}}}$.

We show by induction that there exists a map $r_t$ such that $r_t(c_{uv}^{(t)})=c_{vu}^{(t)}$. At $t=0$, reversing the coordinates permutes the entries of the atomic type, so $r_0$ is well-defined. Suppose $r_t$ is well-defined. Each term in the aggregate for $(u,v)$ determines a term in the aggregate for $(v,u)$ via
\[
(\atp_\RR(u,v,w),c_{wv}^{(t)},c_{uw}^{(t)})
\longmapsto
(\atp_\RR(v,u,w),r_t(c_{uw}^{(t)}),r_t(c_{wv}^{(t)}))
=
(\atp_\RR(v,u,w),c_{wu}^{(t)},c_{vw}^{(t)}).
\]
Here the atomic type is transformed by swapping the first two coordinates of $(u,v,w)$, while the second and third components of the aggregate tuple are exchanged and then reversed. Since hashing is injective, $c_{uv}^{(t+1)}$ determines $c_{uv}^{(t)}$ and its aggregate, hence $c_{vu}^{(t)}$ (by inductive hypothesis) and its aggregate, and therefore $c_{vu}^{(t+1)}$. Thus $r_{t+1}$ is well-defined. At stabilization, this shows that $c_d$ determines $c_{d^\tau}$. 

Therefore $c_d$ determines the $\ktwlr{2}$ colors of $d,d^\sigma,d^{\sigma^{-1}},d^\tau$ and which of these darts are equal: these equalities depend only on whether $\deg(u)=1$, $2$, or at least $3$. Let $S_d$ denote their set of distinct elements.

So far we worked with darts as an ordered pair of vertices, i.e., from the $\ktwlr{2}$ perspective. Now we switch to the dart structure itself, i.e., to the $\ktwld{1}$ perspective.

The unary atomic type of $d$ records only whether $\deg(u)=1$, i.e., whether $d^\sigma = d$. The atomic type of $(d,e)$ is determined by the unary types and which equalities $e=d,d^\sigma,d^{\sigma^{-1}},d^\tau$ hold. Hence $c_d$ and $M$ determine $\mset{(\atp_\D(d,e),c_e):e\in D}$, where the contributions outside $S_d$ follow by subtracting those of its distinct elements from $M$.

We are ready to prove by induction that $c_d$ and $M$ determine the $\ktwld{1}$ color of $d$ at every iteration.
Denoting by $a_d^{(t)}$ the $1$-TWL$^\D$ color of $d$ at iteration $t$, we show that, for every $t\geq0$, there exists $f_t$ such that $a_d^{(t)}=f_t(c_d,M)$ for every dart $d$ in either structure.

For the base case, $a_d^{(0)}=\atp_\D(d)$ is determined just by $c_d$.
Given $f_t$, by induction we have:
\begin{align*}
a_d^{(t+1)}
&=
\hash\left(
a_d^{(t)},
\mset{(\atp_\D(d,e),a_e^{(t)}):e\in D}
\right)\\
&=
\hash\left(
f_t(c_d,M),
\mset{(\atp_\D(d,e),f_t(c_e,M)):e\in D}
\right).
\end{align*}

Since the aggregate $\mset{(\atp_\D(d,e),c_e):e\in D}$ is determined by $c_d$ and $M$, the same holds for $\mset{(\atp_\D(d,e),f_t(c_e,M)):e\in D}$, so the update defines $f_{t+1}(c_d,M)$ consistently in both structures. Thus, at every iteration $t$, both dart-color multisets are obtained by applying the same map $f_t(\cdot,M)$ to the entries of the common multiset $M$. In particular, they agree at stabilization, proving $\D\equiv_{\ktwld{1}}\D'$.
\end{proof}

The following proposition completes our expressivity comparison across different algorithms, adding strictness to the previous two results and showing the incomparability of $\cwl$ and $\ktwld{1}$.

\input{figures/cwl_1twlD_computations}

\begin{proposition}\label{prop:cwl-twld1-incomparable}
The following hold:
\begin{enumerate}[label=(\roman*),leftmargin=*,nosep]
  \item The two planar embeddings in~\Cref{fig:express_b} are distinguished by $\ktwlr{2}$ and $\ktwld{1}$, but not by $\cwl$.
  \item The two embedded trees in~\Cref{fig:express_a} are distinguished by $\ktwlr{2}$ and $\cwl$, but not by $\ktwld{1}$ (their dart structures are shown in \Cref{fig:two-brooms-darts-full}).
\end{enumerate}
Consequently, $\cwl \prec \ktwlr{2}$, $\ktwld{1} \prec \ktwlr{2}$, and $\cwl \not\simeq \ktwld{1}$.
\end{proposition}

\begin{proof}
    We prove the claims about $\cwl$ and $\ktwld{1}$ with the refinements shown in \Cref{fig:prop-d3}; those about $\ktwlr{2}$ follow from them by \Cref{prop:twlr2-refines-cwl,prop:twlr2-refines-twld1}.

    $(i)$ Under $\cwl$ (\Cref{fig:prop-d3-planar}, top), the vertices of degree $3$ and $2$ receive different colors at $t=1$. In the next iteration, a vertex of degree $3$ aggregates two neighbors of degree $3$ and one of degree $2$, and all cyclic arrangements of these three colors are cyclic shifts of each other, while a vertex of degree $2$ aggregates two neighbors of degree $3$. Hence no class gets refined: the coloring at $t=1$ is stable, and the two multisets are equal.
    Under $\ktwld{1}$ (\Cref{fig:prop-d3-planar}, bottom), the atomic type of $(d,\sigma(d))$ records whether $\sigma^2(d)=d$, so $t=1$ separates the set $X$ of darts whose tail has degree $2$ (gold). Then $t=2$ separates the darts whose reverse lies in $X$ (cyan), and $t=3$ splits the remaining ones into $P=\{d:\sigma^{-1}(d)\text{ cyan}\}$ (green) and $S=\{d:\sigma(d)\text{ cyan}\}$ (wine). Up to $t=3$ the multisets agree. At $t=4$, the color of $\tau(d)$ makes the difference: in the first embedding, every dart of $P$ has its reverse in $S$, whereas in the second, the two darts of $wy$ lie in the same class, and so do those of $xz$, which therefore receive new colors. The multisets differ, and $\ktwld{1}$ distinguishes the embeddings.

    $(ii)$ The trees have different degree multisets, so $\wl$, and hence $\cwl$, distinguishes them after one iteration. Under $\ktwld{1}$ (\Cref{fig:prop-d3-trees}), the multisets agree at every iteration, and the coloring at $t=4$ is stable: in both trees, every color class has two darts, and the colors of $\sigma(d)$, $\sigma^{-1}(d)$ and $\tau(d)$ are the same functions of the color of $d$. Hence $\ktwld{1}$ does not distinguish the trees. This also proves \Cref{prop:1twld}.
    
    The conclusion follows from~\Cref{prop:twlr2-refines-cwl,prop:twlr2-refines-twld1}.
\end{proof}

A direct computation of the examples shown in the proof above is reproducible with \emph{twl-compare} on \emph{figure2a\_two\_embedded\_trees} and \emph{figure2b\_two\_planar\_embeddings} in \emph{twl/express/paper\_examples} of our \href{https://github.com/fraflads/Topological-WL}{implementation}.

\section{Non-orientable surfaces and triangulations}\label{app:nonorientable}

So far, we have considered cellular embeddings on oriented surfaces and, equivalently, their rotation structures (\Cref{sec:back}). Here, we extend our encoding to non-orientable surfaces, and in particular to simplicial triangulations of surfaces. This provides the theoretical basis for our experiments on MANTRA (\Cref{app:mantra}), which also contains triangulations of non-orientable surfaces. 

\subsection{Signed rotation systems}\label{app:nonorientable-rotation}
Any embedding of a graph on a surface determines a cyclic order of the neighbors of each vertex up to reversal. To obtain a rotation system, we need to select the orientation of this cyclic order at each vertex locally.
On orientable surfaces, a global orientation of the surface provides this local orientation at each vertex.
For non-orientable surfaces, we need to choose the local orientations.

Unlike in the oriented case, these choices do not yet fully describe the original embedding, as we do not specify how the local orientations are related for adjacent vertices. In particular, a rotation system can correspond to multiple graph embeddings on different surfaces. To remove this ambiguity, we assign each edge of the graph a binary label indicating whether moving along the edge preserves or reverses the local orientations. See~\Cref{fig:möbius} for a simple visualization of local orientations\footnote{In this paper, we assume all surfaces to be closed and all embeddings to be cellular. This is not the case in this example for ease of visualization. The same construction of an embedded triangle still works after making these two surfaces closed by gluing a disk to each boundary circle. The triangle is then cellularly embedded on the sphere and on the projective plane, and the two embeddings still have equal rotation systems.}. For a comprehensive overview of the topological aspects of graphs embedded on surfaces, we refer to \citet{mohar2001graphs}.

\colorlet{fD}{pGold!30}
\usepgfmodule{bending} %
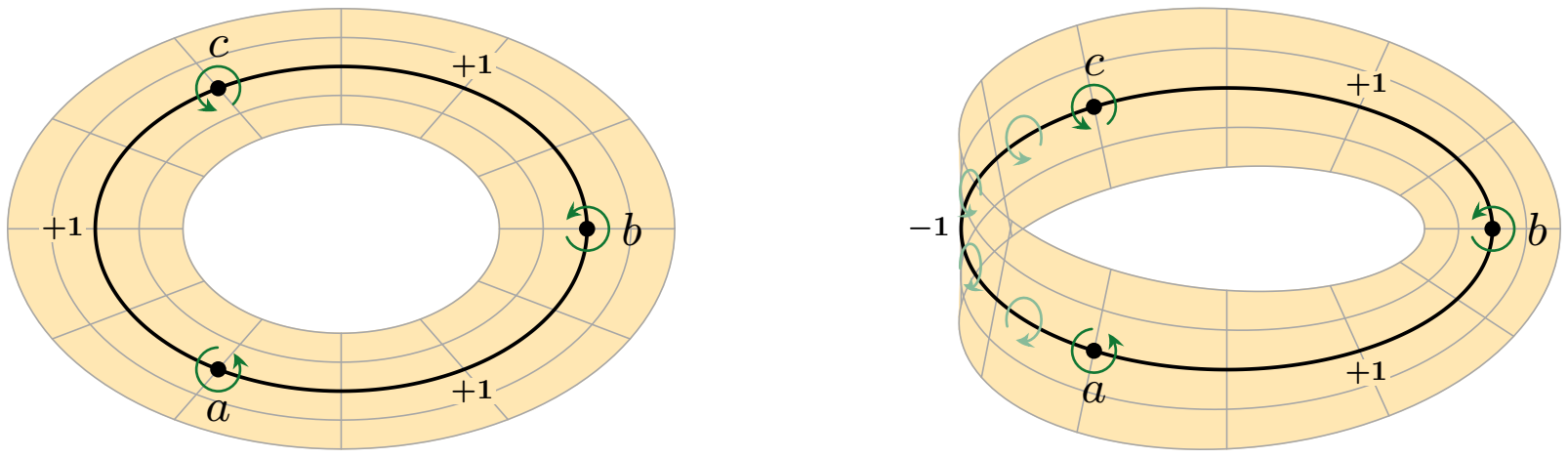
\begin{figure}
    \centering
    \begin{tikzpicture}[line cap=round,line join=round,
        vtx/.style ={circle,fill=black,inner sep=1.1pt},
        ge/.style  ={line width=0.7pt},
        wire/.style={line width=0.3pt,black!35},
        orarr/.style={line width=0.5pt,pGreen,-{Stealth[length=3.2pt,width=3pt,bend]}},
        orarrl/.style={orarr,pGreen!50}]
  \def\bR{1.8}  %
  \def\bW{0.46} %
  \def\bH{0.53} %
  \def\bZ{1.12} %
  \def\annpt#1#2{({(\bR+(#2))*cos(#1)},{\bH*(\bR+(#2))*sin(#1)})}
  \def\mobpt#1#2{({(\bR+(#2)*cos((#1)/2))*cos(#1)},{\bH*(\bR+(#2)*cos((#1)/2))*sin(#1)+\bZ*(#2)*sin((#1)/2)})}
  \def\triangleK{%
    \foreach \from/\to in {0/120,120/240,240/360}{
      \draw[ge] plot[domain=\from:\to,samples=80,variable=\t] ({\bR*cos(\t)},{\bH*\bR*sin(\t)});}
    \foreach \ang/\lab/\anc/\dx/\dy in {240/a/north/0/-0.17,0/b/west/0.19/0,120/c/south/0/0.17}{
      \node[vtx] at ({\bR*cos(\ang)},{\bH*\bR*sin(\ang)}) {};
      \node[anchor=\anc,font=\small,inner sep=1pt] at ({\bR*cos(\ang)+\dx},{\bH*\bR*sin(\ang)+\dy}) {$\lab$};}}
  \def\rr{0.148}
  \def\orient#1{%
    \pgfmathsetmacro\vx{\bR*cos(#1)}\pgfmathsetmacro\vy{\bH*\bR*sin(#1)}
    \pgfmathsetmacro\ga{atan2(-sin(#1),-\bH*cos(#1))+22.5}
    \draw[orarr] ({\vx+\rr*cos(\ga)},{\vy+\rr*sin(\ga)}) arc[start angle=\ga,delta angle=315,radius=\rr];}
  \def\sig#1#2{%
    \pgfmathsetmacro\nx{\bH*cos(#1)}\pgfmathsetmacro\ny{sin(#1)}\pgfmathsetmacro\nn{sqrt(\nx*\nx+\ny*\ny)}
    \pgfmathsetmacro\an{atan2(\ny,\nx)+180}
    \node[font=\footnotesize\boldmath,scale=0.6,inner sep=0.6pt,fill=fD,anchor=\an]
      at ({\bR*cos(#1)+0.06*\nx/\nn},{\bH*\bR*sin(#1)+0.06*\ny/\nn}) {$#2$};}
  \def\transp#1#2#3{%
    \pgfmathsetmacro\vx{\bR*cos(#1)}\pgfmathsetmacro\vy{\bH*\bR*sin(#1)}
    \pgfmathsetmacro\sg{(#1<180)?1:-1}
    \pgfmathsetmacro\ga{270+#3*\sg}
    \draw[orarrl] ({\vx+#2*\rr*cos(\ga)},{\vy+\rr*sin(\ga)}) arc[start angle=\ga,delta angle=315*\sg,x radius=#2*\rr,y radius=\rr];}

  \begin{scope}[xshift=-3.0cm]
    \def\bH{0.66} %
    \def\bR{1.666}\def\bW{0.594}
    \foreach \t in {0,5,...,355}{\pgfmathsetmacro\tn{\t+5}
      \fill[fD,draw=fD,line width=0.3pt] \annpt{\t}{-\bW} -- \annpt{\t}{\bW} -- \annpt{\tn}{\bW} -- \annpt{\tn}{-\bW} -- cycle;}
    \foreach \s in {-1,-0.5,0.5,1}{
      \draw[wire] plot[domain=0:360,samples=145,variable=\t] ({(\bR+(\s)*\bW)*cos(\t)},{\bH*(\bR+(\s)*\bW)*sin(\t)});}
    \foreach \t in {0,30,...,330}{\draw[wire] \annpt{\t}{-\bW} -- \annpt{\t}{\bW};}
    \triangleK
    \foreach \ang in {240,0,120}{\orient{\ang}}
    \sig{60}{+1}\sig{180}{+1}\sig{300}{+1}
    \node[font=\small] at (0,-1.95) {(a) Annulus};
  \end{scope}

  \begin{scope}[xshift=3.0cm]
    \foreach \t in {0,5,...,355}{\pgfmathsetmacro\tn{\t+5}
      \fill[fD,draw=fD,line width=0.3pt] \mobpt{\t}{-\bW} -- \mobpt{\t}{\bW} -- \mobpt{\tn}{\bW} -- \mobpt{\tn}{-\bW} -- cycle;}
    \foreach \s in {-0.46,-0.23,0.23,0.46}{
      \draw[wire] plot[domain=0:360,samples=145,variable=\t]
        ({(\bR+(\s)*cos(\t/2))*cos(\t)},{\bH*(\bR+(\s)*cos(\t/2))*sin(\t)+\bZ*(\s)*sin(\t/2)});}
    \foreach \t in {0,30,...,330}{\draw[wire] \mobpt{\t}{-\bW} -- \mobpt{\t}{\bW};}
    \triangleK
    \foreach \ang in {240,0,120}{\orient{\ang}}
    \foreach \ang/\f/\st in {139.8/0.8/72,164.8/0.476/83,195.2/0.476/83,220.2/0.8/72}{\transp{\ang}{\f}{\st}}
    \sig{60}{+1}\sig{300}{+1}
    \node[font=\footnotesize\boldmath,scale=0.6,inner sep=0.6pt,anchor=east] at ({-\bR-0.06},0) {$-1$}; %
    \node[font=\small] at (0,-1.95) {(b) M\"obius strip};
  \end{scope}
\end{tikzpicture}

    \caption{A triangle $K_3$ embedded on an orientable annulus and a non-orientable Möbius strip with equal rotation systems. The embeddings are only distinguished by signed rotation systems: on the Möbius strip, the local orientation at $c$ (dark green), transported along the edge $ca$ (light green), reaches $a$ reversed, so $\lambda(ca)=-1$, while all other edges have $\lambda=+1$.}
    \label{fig:möbius}
\end{figure}

A \emph{signed rotation system} on a simple graph $G=(V,E)$ is a pair $(\pi,\lambda)$ of a rotation system $\pi$ for $G$ and a \emph{signature} $\lambda\colon E\to\{-1,1\}$.
Let $(G, \Gamma)$ be a cellular embedding in a closed connected surface $\S$, orientable or not.
A local orientation $o_v$ at a vertex $v$ induces a cyclic order $\pi^o_v$ on the neighbors of $v$.
Given a local orientation $o_v$ at every vertex $v$, an edge $uv$ is \emph{coherent} if $o_u$ and $o_v$ extend to the same orientation of a disk in $\S$ containing $uv$, and \emph{incoherent} otherwise.
The \emph{induced signed rotation system} of $(G,\Gamma)$ and $o$ is the pair $(\pi^o,\lambda)$, where $\pi^o=(\pi^o_v)_{v\in V}$ is induced by $o=(o_v)_{v\in V}$ and the signature $\lambda\colon E(G) \to \{-1,1\}$ records whether for the chosen $o$ an edge is coherent ($1$) or not ($-1$).

The following theorem shows that, for any choice of local orientations $o$, a cellular graph embedding on a closed surface is determined up to homeomorphism of pairs by its induced signed rotation system.

\begin{theorem}[{\citealp{mohar2001graphs}}]
    \label{app:thm:nonorientable-rotation}
    Let $(\pi^o,\lambda)$ be the induced signed rotation system of a graph $G$ cellularly embedded on a closed connected surface $\S$ with local orientations $o$.
\begin{enumerate}[leftmargin=*,label=(\roman*)]
    \item  The signed rotation system $(\pi^o,\lambda)$ determines the embedding up to homeomorphism of pairs.
    \item   $\S$ is non-orientable if and only if some cycle $C$ of $G$ has $\prod_{e\in C}\lambda(e)=-1$, that is, an odd number of incoherent edges.
\end{enumerate}
\end{theorem}
The first property can be viewed as a generalization of \cref{thm:edmonds} to non-orientable surfaces.

To apply our $\ktwlr{}$ algorithm, we convert graphs with signed rotation systems into relational structures.
\begin{definition}[Signed Rotation Structure]\label{def:rotation-any-surface}
The \emph{signed rotation structure} of an embedded graph $(G,\pi^o,\lambda)$ is $\RR_o\coloneqq\langle V,E,E^-_o,T_o\rangle$, where $E(x,y)\iff xy\in E(G)$, $E^-_o(x,y)\iff xy\in E(G) \land \lambda(xy)=-1$, and $T_o(v,u,w)\iff\pi^o_v(u)=w$.
\end{definition}

This structure depends on the chosen local orientations $o$: using the same embedding, but reversing $o$ at a single vertex $v$, flips the coherence of all incident edges and changes $T_o(v,\cdot,\cdot)$. Thus, the resulting signed rotation structure need not be isomorphic to $\RR_o$, although it encodes the same embedding.
If $\S$ is orientable and $o$ is a global orientation of $\S$, then $\lambda\equiv1$, $\pi^o$ is the induced rotation system of \Cref{sec:back}, and $\RR_o$ is the rotation structure $\RR$ of \Cref{sec:back} with an empty relation $E^-_o$.

\subsection{Triangulations}\label{app:nonorientable-triangulations}
Next, we consider embedded graphs that are triangulations of the surface. We prove that in this special case all edge signatures $\lambda$ are determined by the rotation system and hence a triangulation is determined by its (unsigned) rotation system.

A \emph{simplicial triangulation} $K$ of a closed connected surface $\S$ is a simplicial complex whose underlying space is homeomorphic to $\S$. From now on, we simply call it a triangulation. Its $1$-skeleton $(V,E)$ is a simple graph cellularly embedded on $\S$ with the triangles of $K$ as faces. 
The triangles containing a vertex $v$ connect its neighbors into a cycle, the \emph{vertex link} of $v$, so choosing a local orientation at $v$ is equivalent to choosing a \emph{link direction}.

Every edge lies in exactly two triangles and the local orientation at a vertex $v$ gives an orientation to all its incident triangles, that is, $(v,a,b)$ for each triangle $vab$ with $T_o(v,a,b)$. 
This allows us to obtain a simpler description of edge coherence: 
an edge $uv$ is coherent if each of the two triangles containing $uv$ is oriented the same way by the local orientations at $u$ and at $v$, and incoherent otherwise. Since a small neighborhood of these triangles is a disk containing $uv$, this is equivalent to the coherence introduced for the general case in the previous section.

\begin{lemma}\label{lem:lambda-from-T}
    For triangulations, the signature $\lambda$ is definable from $T_o$, that is, for each edge $uv\in E$,
\[
\lambda(uv)=-1
\iff
\exists w:\,
T_o(u,v,w)\land T_o(v,u,w).
\]
\end{lemma}
\begin{proof}
    Let $uvx$ and $uvy$ be the two triangles containing $uv$, and suppose without loss of generality that $T_o(u,v,y)$, and therefore $\neg T_o(u,v,x)$ since $x\neq y$. Then the orientations induced on the two triangles by $o_u$ are $(u,v,y)$ and $(u,x,v)$. If $T_o(v,u,y)$, and therefore $\neg T_o(v,u,x)$, the orientations induced by $o_v$ are $(v,u,y)$ and $(v,x,u)$, the opposite ones, so $uv$ is incoherent. Otherwise $T_o(v,u,x)$, and they are $(v,y,u)$ and $(v,u,x)$, the same ones, so $uv$ is coherent. Hence $\lambda(uv)=-1$ if and only if $T_o(v,u,y)$, which is the right-hand side, as $y$ is the only $w$ with $T_o(u,v,w)$.
\end{proof}

We can therefore simplify the signed rotation structure when working with triangulations by dropping $E^-_o$ and using $\RR_o=\RR_o(K)=\langle V,E,T_o\rangle$.

\subsection{Surface type from vertex links}\label{app:nonorientable-surface-type}

The following theorem shows that the homeomorphism type of the surface underlying a triangulation is determined by $\ktwlr{2}$.

\begin{theorem}[Homeomorphism type from vertex links]\label{thm:mantra-surface-type}
Let $K,K'$ be triangulations of closed connected surfaces $\S,\S'$ and let $\RR_o=\langle V,E,T_o\rangle$ and $\RR'_{o'}=\langle V',E',T'_{o'}\rangle$ be their signed rotation structures with arbitrary choices $o,o'$ of link directions. If $\RR_o\equiv_{\ktwlr{2}}\RR'_{o'}$, then $\S\cong\S'$.
\end{theorem}

In particular, if two surfaces are non-homeomorphic, then $\ktwlr{2}$ detects this independently of the choice of link directions. We use this result in \Cref{app:mantra}.

\begin{proof}[Proof of \Cref{thm:mantra-surface-type}]
We prove that $\ktwlr{2}$ determines the orientability and the Euler characteristic of $\S$ and $\S'$. Orientability and Euler characteristic determine a closed connected surface up to homeomorphism, so $\RR_o\equiv_{\ktwlr{2}}\RR'_{o'}$ then implies $\S\cong\S'$.

\emph{(i) Orientability.}
By~\Cref{lem:lambda-from-T}, the edge signs $\lambda$ are defined by $T_o$.
The \emph{sign} of a walk $v_0,\ldots,v_\ell$ is $\prod_{i=0}^{\ell-1}\lambda(v_iv_{i+1})$, and the empty walk has sign $1$. 

For $t\geq0$, let $P_t(x,y)\subseteq\{-1,1\}$ be the set of signs of walks from $x$ to $y$ of length at most $2^t$, including the empty walk, and let $c^{(t)}_{xy}$ be the $\ktwlr{2}$ color of the pair $(x,y)$ at iteration $t$.
\begin{claim}
    The color $c^{(t+1)}_{xy}$ determines $P_t(x,y)$.
\end{claim}
\begin{proof}
\emph{Base case.}
For $t=0$ we have:
\[
P_0(x,y)=
\begin{cases}
\{1\}, & x=y,\\
\{\lambda(xy)\}, & xy\in E,\\
\varnothing, & \text{otherwise}.
\end{cases}
\]%
The first refinement determines $\lambda(xy)$ from the atomic types of $(x,y,z)$, so $c^{(1)}_{xy}$ determines $P_0(x,y)$.

\emph{Inductive step.}
Concatenating two walks of length at most $2^t$ and splitting a walk of length at most $2^{t+1}$ at its middle vertex give
\[
P_{t+1}(x,y)
=
\bigcup_{z\in V}
\{ab:\ a\in P_t(x,z),\ b\in P_t(z,y)\}.
\]

Suppose inductively that $c^{(t+1)}_{xy}$ determines $P_t(x,y)$ for every pair. By the update rule of $\ktwlr{2}$,
\[
c^{(t+2)}_{xy}=\hash\Bigl(c^{(t+1)}_{xy},\,\msetbig{\bigl(\atp_{\RR_o}(x,y,z),\,(c^{(t+1)}_{zy},c^{(t+1)}_{xz})\bigr):z\in V}\Bigr),
\]
so each $z\in V$ contributes one entry of the multiset containing both $c^{(t+1)}_{xz}$ and $c^{(t+1)}_{zy}$. By the inductive hypothesis, $c^{(t+2)}_{xy}$ therefore determines the multiset $\mset{(P_t(x,z),P_t(z,y)):z\in V}$, which determines $P_{t+1}(x,y)$ by the formula for $P_{t+1}$, completing the induction.
    
\end{proof}

Next, we prove that a closed walk with sign $-1$ contains a simple cycle with sign $-1$. Indeed, if a closed walk $v_0,\ldots,v_\ell=v_0$ has $v_i=v_j$ for some $0\leq i<j<\ell$, it splits into the shorter closed walks $v_i,\ldots,v_j$ and $v_0,\ldots,v_i,v_{j+1},\ldots,v_\ell$, whose signs multiply to the sign of the original walk, so one of them has sign $-1$. Since the length decreases, repeating this ends at a closed walk $v_0,\ldots,v_\ell=v_0$ with sign $-1$ and distinct $v_0,\ldots,v_{\ell-1}$. Its length $\ell\neq 0$, since the empty walk has sign $1$, $\ell\neq 1$, since the $1$-skeleton has no self loops, and $\ell\neq 2$, since a walk $u,v,u$ has sign $\lambda(uv)^2=1$. Hence it is a simple cycle, of length $\ell\leq|V|$.

Consequently, using Property (ii) of~\Cref{app:thm:nonorientable-rotation}, we have for any $t\geq \log_2|V|$
\[
\S\text{ is non-orientable}
\iff
-1\in P_t(x,x)\text{ for some }x\in V.
\]

Now let $\RR_o\equiv_{\ktwlr{2}}\RR'_{o'}$ and fix some $t\geq \log_2\max\{|V|,|V'|\}$. By the claim equal stable colors determine equal sets $P_t$, and since the stable color of $(x,y)$ records whether $x=y$, the two structures have the same multiset of stable colors of diagonal pairs $(x,x)$. Hence $-1\in P_t(x,x)$ for some $x\in V$ if and only if $-1\in P'_t(x',x')$ for some $x'\in V'$, that is, $\S$ is orientable if and only if $\S'$ is orientable.

\emph{(ii) Euler characteristic.}

$\ktwlr{2}$ also determines $n=|V|$ and $m=|E|$: there are $n$ diagonal entries and $2m$ entries corresponding to ordered adjacent pairs. Let $f$ be the number of triangles. For any triangulation, $3f=2m$ and hence
\[
\chi(\S)=n-m+f=n-\frac{m}{3}. \qedhere
\]
\end{proof}

Hence the homeomorphism type of the surface, and with it each of the three MANTRA labels (orientability, Betti numbers, homeomorphism type), is determined by $\ktwlr{2}$, independently of the choice of link directions.

\section{Details about our \texorpdfstring{GNNs}{GNNs}}\label{app:models}

In this section, we provide details on the GNN architectures we propose, on how inputs are encoded, and on our ablation setting.

\paragraph{Inputs and ablations.} In general, the input is a graph with a rotation system $\pi$ and vertex/edge features depending on the task.
Our shuffled control randomizes the cyclic order of neighbors at each vertex while keeping the graph, features, architecture, and training hyperparameters unchanged. We call models that do not consider the embedding, namely GIN, CGN with $k=1$ and PPGN, \emph{graph-only} models.

\paragraph{CGN.}
The Cyclic Graph Network replaces GIN's neighbor sum with ChiENN-style cyclic aggregation \citep{xu2019how,gainski2023chienn}. For each vertex $v$ and neighbor $u\in N(v)$, consider the cyclic $k$-window starting at $u$, i.e., up to $k$ consecutive neighbors in the cyclic order $\pi_v$ starting at $u$, and write $u_i=\pi_v^i(u)$ for $0\le i<\min\{k,\deg(v)\}$. 
Let $[\,\cdot\,|\,\cdot\,]$ denote concatenation and $x_u$ denote the state of vertex $u$, initialized from its feature vector. With bond features $e_{uv}$ when available, the message and update are
\[
\psi^k_{uv}
=
W_1\,\mathrm{ELU}\!\left(
W_2[x_{u_0}|\cdots|x_{u_{k-1}}|e_{uv}]+b_2
\right)+b_1,
\qquad
x'_v
=
\mathrm{MLP}\biggl(
(1+\varepsilon)x_v+\sum_{u\in N(v)}\psi^k_{uv}
\biggr).
\]
If $\deg(v)<k$, the remaining vertex feature slots are filled with zero vectors.
Every neighbor starts one window, so the sum is invariant under cyclic shifts. We stack $L$ layers, pool final vertex states by sum or mean, and apply a two-layer head. CGN with $k=1$ learns an order-blind message. The GIN baseline sums raw neighbor states, or $\mathrm{ReLU}(x_u+e_{uv})$ when bond features $e_{uv}$ are available.

A window of length $k$ determines the cyclic order at every vertex of degree at most $k+1$. With $k = 3$ this covers all vertices of the ChIRo graphs (which have maximum degree $4$) but not the synthetic graphs and MANTRA, whose degrees reach $12$ and $9$, respectively. We investigate whether larger windows improve performance on these two datasets, choosing, for each task, $k$ equal to the maximum degree of its graphs minus one. With the same hyperparameters, this results in a validation accuracy within seed noise on every task except genus, where it lowers it by $2$ points, and it raises the parameter count by up to $126\%$. We therefore keep $k=3$.

\paragraph{$\tgnr$.} The Topological Graph Network on vertices augments PPGN \citep{maron2019provably} with the ternary rotation relation $T$. Initialize
\[
H^0_{uv}=\mathrm{MLP}_0([x_u,x_v,\mathbbm1[u=v],A_{uv},e_{uv}]),
\qquad H\in\mathbb R^{n\times n\times C},
\]
where $x_u,x_v$ are the feature vectors of $u$ and $v$, $A_{uv}$ is the adjacency indicator, $e_{uv}$ are the bond features (zero for non-edges, and absent when the data has none), $\mathrm{MLP}_0$ is a two-layer ReLU network, $n$ is the number of vertices, and $C$ is the width.

For distinct $u,v,w$, $t_{uvw}\in\{0,1\}^6$ records the truth values of $T$ on the six permutations of $(u,v,w)$, where $T(x,y,z)\Leftrightarrow\pi_x(y)=z$. If two indices coincide, we set $t_{uvw}=\mathbf{0}$. A layer computes
\begin{align*}
P_{uvw}&=\phi_L(H_{uw})\odot\phi_R(H_{wv}),\\
M_{uv}&=\sum_w P_{uvw}
 +\sum_{w:\,t_{uvw}\ne0}\left(g([P_{uvw},t_{uvw}])-g([P_{uvw},\mathbf0])\right),\\
H'_{uv}&=H_{uv}+U([H_{uv},M_{uv}]).
\end{align*}
Here $\phi_L,\phi_R,U$ are two-layer ReLU networks. $g$ is a one-hidden-layer GELU network with zero-initialized output-layer weights.
The rotation component is zero at initialization, and terms with $t_{uvw}=\mathbf{0}$ would vanish, so only the triples with nonzero type are summed. Furthermore, writing $m$ for the number of edges, it involves only $O(m)$ triples with nonzero type, whose indices are stored in advance. The first sum is computed by matrix multiplication in $O(n^3C)$ time.

The readout concatenates the diagonal ($u=v$) and off-diagonal ($u\ne v$) sums and applies a two-layer head. For mean pooling, these sums are first divided by $n$ and $n^2$, respectively. Disabling the rotation component gives our PPGN backbone. Synthetic and MANTRA tasks use the plain head. Molecular readouts are defined once in \Cref{app:chirality}.

\paragraph{$\tgnd$.} The Topological Graph Network on darts applies PPGN to the dart structure $\D$ with the binary relations $R_\sigma$ and $R_\tau$. Initialize
\[
H^0_{de}=\mathrm{MLP}_0([\mathbbm1[d=e],R_\sigma(d,e),R_\sigma(e,d),R_\tau(d,e),R_\sigma(d,d),R_\sigma(e,e)]),
\quad H\in\mathbb R^{\abs{D}\times\abs{D}\times C},
\]
where the six entries determine the atomic type of $(d,e)$, $\mathrm{MLP}_0$ is a two-layer ReLU network, $\abs{D}=2m$ is the number of darts, and $C$ is the width.

A layer computes
\begin{align*}
M_{de}&=\sum_f\nu(\phi_L(H))_{df}\odot\nu(\phi_R(H))_{fe},\\
H'_{de}&=H_{de}+U([H_{de},\nu(M)_{de}]).
\end{align*}
Here $\phi_L,\phi_R,U$ are two-layer ReLU networks applied to each pair of darts separately, and $\nu$ centers and rescales the states of all pairs of darts of the graph: it maps $X\in\mathbb R^{\abs{D}\times\abs{D}\times C}$ to $\nu(X)_{de}=(X_{de}-\mu)/\rho$, where $\mu$ is the mean of the vectors $X_{de}$ over all $\abs{D}^2$ pairs of darts and $\rho$ is the root mean square of all entries of the vectors $X_{de}-\mu$, so that the vectors $\nu(X)_{de}$ have mean zero and their entries have root mean square one.
The sum is computed by matrix multiplication in $O(m^3C)$ time.

The readout concatenates the diagonal ($d=e$) and off-diagonal ($d\ne e$) sums, divides them by $\abs{D}$ and $\abs{D}^2$, respectively, and applies a two-layer head.

\paragraph{Implementation.} Models use PyTorch \citep{paszke2019pytorch}, PyTorch Geometric \citep{fey2019fast}, Adam, gradient-norm clipping at $1$, and best-validation checkpoint selection unless stated otherwise. Schedules, search spaces, selected settings and seed counts are reported below. All reported runtimes were measured on the same NVIDIA RTX 3080 GPU and averaged over training epochs $2$ to $10$.

\paragraph{Runtime and graph size.} To measure how the training time grows with the size of the graphs, we generate four groups of $16$ embedded graphs with $n=10$, $20$, $40$ and $80$ vertices and $2n$ edges, embedded on surfaces of genus $0$ to $5$, $0$ to $7$, $0$ to $9$ and $0$ to $11$, respectively. At each epoch, the models process $\num{1600}$ graphs, $100$ for every generated graph. As~\Cref{tab:runtime} shows, the training time of CGN barely changes with $n$, and each time $n$ doubles, the times of $\tgnr$ and $\tgnd$ grow by less than the factor of $8$ of a cubic cost, faster for $\tgnd$, which works on $4n$ darts and thus on $16$ times as many pairs as $\tgnr$.
On MANTRA (orientability) and ChIRo (ranking), an epoch of $\tgnd$ takes $30$ and $4.6$ times as long as one of $\tgnr$ (\Cref{tab:runtime}), so we evaluate $\tgnd$ only on the synthetic benchmarks.

\begin{table}[ht]
\centering
\caption{Training time in seconds per epoch, with the batch size in parentheses. An epoch has $\num{1600}$ synthetic graphs, $\num{25888}$ triangulations of MANTRA (orientability) and $\num{48384}$ molecules of ChIRo (ranking). CGN and $\tgnr$ use the settings of \Cref{tab:synthetic-hparams,tab:mantra-hparams,tab:chiro-hparams}, and $\tgnd$ the width and depth of $\tgnr$. In every column, $\tgnd$ uses the batch size of $\tgnr$, halved until it fits in the memory of our GPU.}
\label{tab:runtime}
\small
\setlength{\tabcolsep}{5pt}
\begin{tabular}{@{}l*{6}{w{c}{4.6em}}@{}}
\toprule
 & \multicolumn{4}{c}{Synthetic} & \multirow{2}{*}[-0.5ex]{MANTRA} & \multirow{2}{*}[-0.5ex]{ChIRo} \\
\cmidrule(lr){2-5}
Model & $n=10$ & $n=20$ & $n=40$ & $n=80$ & & \\
\midrule
CGN & 0.40 (16) & 0.41 (16) & 0.43 (16) & 0.41 (16) & 1.5 (128) & 6.1 (128) \\
$\tgnr$ & 0.76 (16) & 0.83 (16) & 1.42 (16) & 4.01 (16) & 2.9 (128) & 59.6 (64) \\
$\tgnd$ & 1.61 (16) & 5.37 (16) & 21.0 (16) & 110.1 (4) & 87.5 (64) & 275.2 (16) \\
\bottomrule
\end{tabular}
\end{table}

\section{Synthetic benchmarks}\label{app:synthetic}

In this section, we provide additional detail on the synthetic benchmark.
First, we describe how the data is generated and the tasks we consider.
Then, we discuss the results of our experiments.

\subsection{Data and tasks}\label{app:synthetic-data}

We generate $253$ pairwise non-isomorphic graphs with $5$ to $20$ vertices as follows:
\begin{itemize}[leftmargin=*]
    \item $31$ named graphs (circulants, generalized Petersen graphs, complete and complete bipartite graphs, prisms, M\"obius ladders and cubes).
    \item $120$ $3$-connected planar graphs from \texttt{plantri}~\citep{brinkmann2007plantri}, $40$ for each of $8$, $9$ and $10$ vertices.
    \item The $1$-skeletons of $39$ torus triangulations from \texttt{surftri}~\citep{sulanke2006irreducible} with $8$ or $9$ vertices.
    \item $40$ random connected graphs with $8$ to $12$ vertices and minimum degree $3$, sampled as a random spanning tree plus random extra edges.
    \item $23$ further circulants, complete and complete bipartite graphs, taken from the targeted search described below.
\end{itemize}

For each graph, we sample up to $40$ pairwise non-equivalent embeddings in each of three consecutive genera, starting from the lowest genus our sampler reaches, which gives a total of $\num{23436}$ embeddings.
We now describe the three tasks we consider.

\paragraph{Embedding identification.}

Among the $\num{23436}$ embeddings, we identify $\num{20732}$ pairs of embeddings of the same graph that are not equivalent but have the same number and sizes of faces, and hence the same genus.
These pairs cannot be simply distinguished by their abstract graph, genus, or face sizes, and thus require using information on the rotation system.

We divide the pairs into three groups, based on the weakest test that correctly distinguishes the two embeddings: $\num{15107}$ by $\cwl$, $\num{5620}$ by $\ktwlr{2}$, and $\num{5}$ by the complete methods $\ktwlr{3}$ and $\ktwld{2}$.
The last group consists of four mirror pairs, a triangulation of the torus by $K_7$ and quadrangulations of the torus by $C_{10}(1,3)$, $C_{13}(1,5)$ and $C_{17}(1,4)$, each paired with its mirror image, and two embeddings of $K_{3,4}$ on the double torus, each equivalent to its own mirror image.
Since five pairs are too few to be informative, we extend the last group with further pairs: two that we construct, of $K_{4,4}$ and $K_{4,5}$ on the surfaces of genus $3$ and $4$, respectively, and $435$ found by a targeted search, mostly on complete bipartite graphs and circulants, including the pairs of $C_{13}(1,5)$ and $C_{17}(1,4)$ above, for a total of $440$ pairs of embeddings of $28$ graphs.

For each group, we select at most two of its pairs for each graph, and each embedding in a selected pair becomes one class, so that a graph contributes three or four classes in the first two groups and two to four in the last, and each group forms one classification task.
For each class, we generate $10$ copies of the embedding with random vertex relabelings and split them into training, validation, and test instances with $60/20/20$ ratios.
Following established expressivity benchmarks such as CSL~\citep{csl} and BREC~\citep{brec}, all three splits contain randomly relabeled copies of the same embeddings.

In summary, the groups contain respectively $715$, $184$, and $74$ classes over $197$, $55$, and $28$ graphs, with $\num{1430}$, $368$, and $148$ test instances. 
A model blind to the rotation system can at best identify the abstract graph, not its embedding class, so its accuracy is at most $197/715 = 27.6\%$ and $55/184 = 29.9\%$ on the $\cwl$ and $\ktwlr{2}$ groups, and $28/74 = 37.8\%$ on the complete group. On this group, $\cwl$ and $\ktwld{1}$ separate no more embeddings than the abstract graph, while $\ktwlr{2}$ separates the two selected pairs of $K_7$ and of $C_{13}(1,3,4)$ from each other, which raises its upper bound to $30/74 = 40.5\%$.

\paragraph{Embedded tree.}
For this task, we consider $50$ random trees with $11$ to $40$ vertices, each with two non-equivalent embeddings that differ by swapping two neighbors at one vertex of degree at least $3$.
As in the identification task, each embedding is a class, with $10$ random relabelings split $60/20/20$.
In this case, a model blind to the rotation system achieves at most $50\%$ accuracy.

\paragraph{Genus on unseen graphs.}

From the $\num{23436}$ embeddings, we generate two random vertex relabelings for each and label each with its genus, resulting in $\num{46872}$ instances.

In this case, we split by graph: the $253$ graphs are divided $60/20/20$ into training, validation, and test graphs, resulting in $\num{27920}$ training, $\num{9254}$ validation, and $\num{9698}$ test instances.
Note that in this experiment the $52$ test graphs are not seen by the training procedure.
The task is to predict the genus of the embedding on unseen graphs.
As a baseline, predicting the most frequent genus yields $32.6\%$ accuracy.
A model that is blind to the rotation system can achieve at most the accuracy of predicting the most frequent test genus for each graph, resulting in an accuracy of $41.0\%$.

\subsection{Training and results}\label{app:synthetic-models}\label{app:synthetic-full}

\begin{table}[ht]
\centering
\caption{Hyperparameter configuration for the synthetic benchmarks. CGN uses windows of length $k=3$. Shuffled models keep the configuration of their model, GIN and CGN with $k=1$ that of CGN, and PPGN that of $\tgnr$.}
\label{tab:synthetic-hparams}
\footnotesize
\setlength{\tabcolsep}{5pt}
\begin{tabular}{@{}lccccccccc@{}}
\toprule
& \multicolumn{3}{c}{Identification} & \multicolumn{3}{c}{Trees} & \multicolumn{3}{c@{}}{Genus} \\
\cmidrule(lr){2-4}\cmidrule(lr){5-7}\cmidrule(l){8-10}
& CGN & $\tgnr$ & $\tgnd$ & CGN & $\tgnr$ & $\tgnd$ & CGN & $\tgnr$ & $\tgnd$ \\
\midrule
Epochs & $300$ & $800$ & $800$ & $600$ & $800$ & $\num{1600}$ & $150$ & $400$ & $400$ \\
Rate & $3\cdot10^{-3}$ & $3\cdot10^{-4}$ & $3\cdot10^{-4}$ & $3\cdot10^{-3}$ & $10^{-3}$ & $10^{-3}$ & $3\cdot10^{-3}$ & $10^{-3}$ & $10^{-4}$ \\
Dropout & $0.1$ & $0$ & $0$ & $0.1$ & $0$ & $0$ & $0.1$ & $0$ & $0$ \\
Pooling & sum & sum & mean & mean & mean & mean & sum & sum & mean \\
\midrule
Scheduler & \multicolumn{9}{c@{}}{cosine, $10$ warm-up epochs} \\
Width & \multicolumn{9}{c@{}}{$64$} \\
Layers & \multicolumn{9}{c@{}}{$4$} \\
Batch size & \multicolumn{9}{c@{}}{$16$} \\
Optimizer & \multicolumn{9}{c@{}}{Adam, weight decay $10^{-5}$, gradient clipping at $1$} \\
Seeds & \multicolumn{9}{c@{}}{$3$} \\
\bottomrule
\end{tabular}
\end{table}

We fix one configuration per task and model family, listed in \Cref{tab:synthetic-hparams}. As vertex features, all models except $\tgnd$ use learned degree embeddings, while $\tgnd$ starts from the atomic types of pairs of darts (\Cref{app:models}).

For CGN and $\tgnr$, we performed a hyperparameter search over learning rate $\in\{10^{-4},3\cdot10^{-4},10^{-3},3\cdot10^{-3}\}$, depth $\in\{4,6,8\}$ and width $\in\{64,128\}$ on the $\ktwlr{2}$ group, and kept, for all three identification groups, the best setting that also solves the $\cwl$ group.

The other two tasks keep the selected depth and width: on the trees task, we searched over the same learning rates, readout $\in\{\text{sum},\text{mean}\}$ and epochs $\in\{300,600\}$ for CGN and $\in\{800,\num{1600}\}$ for $\tgnr$; on the genus task, we searched over the same learning rates, selecting on the validation graphs. On the trees task, the search includes the epoch budget because CGN did not consistently fit the training data within $300$ epochs.

We selected the setting with the highest mean validation accuracy over three seeds, breaking ties toward the cheaper setting. GIN, CGN with $k=1$ and shuffled CGN use the configuration of CGN, and PPGN and shuffled $\tgnr$ that of $\tgnr$.

$\tgnd$ was first tried with the settings of $\tgnr$, with mean pooling. With them, it already reaches $100\%$ validation accuracy on the identification groups, so we kept them, as they were also the cheapest setting. On the trees and genus tasks, we searched over the same learning rates as for CGN and $\tgnr$, and on trees also over the epochs of $\tgnr$, keeping mean pooling. Shuffled $\tgnd$ uses the configuration of $\tgnd$.

\begin{table}[ht]
\centering
\caption{Synthetic benchmarks: full results with ablations and controls.
We report the number of parameters of the models for the $\mathcal{G}_{\cwl}$ group and the mean test accuracy (\%) $\pm$ standard deviation over three seeds. 
Upper bounds for graph-only models: $27.6$, $29.9$ and $37.8$ for the identification task, $50.0$ for the trees task, and $41.0$ for the genus task. On $\mathcal{G}_{\ktwlr{3}}$, the upper bound for models at most as expressive as $\ktwlr{2}$, such as $\tgnr$, is $40.5$. 
Our models are highlighted in \textcolor{pPurple}{purple}.}
\label{tab:synthetic-full}
\small
\setlength{\tabcolsep}{4pt}

\begin{tabular}{@{}lcr@{}lr@{}lr@{}lr@{}lr@{}l@{}}
\toprule
& & \multicolumn{6}{c}{Identification} & & & & \\
\cmidrule(lr){3-8}
Model & Params & \multicolumn{2}{c}{$\mathcal{G}_{\cwl}$} & \multicolumn{2}{c}{$\mathcal{G}_{\ktwlr{2}}$} & \multicolumn{2}{c}{$\mathcal{G}_{\ktwlr{3}}$} & \multicolumn{2}{c}{Trees} & \multicolumn{2}{c@{}}{Genus} \\
\midrule
GIN & \num{61007} & 27.6 & \pmstd{0.0} & 23.9 & \pmstd{0.0} & 37.8 & \pmstd{0.0} & 50.0 & \pmstd{0.0} & 37.5 & \pmstd{0.9} \\
PPGN & \num{184523} & 26.3 & \pmstd{2.2} & 23.9 & \pmstd{0.0} & 37.8 & \pmstd{0.0} & 50.0 & \pmstd{0.0} & 35.8 & \pmstd{0.8} \\
CGN $k=1$ & \num{94287} & 27.6 & \pmstd{0.0} & 23.9 & \pmstd{0.0} & 37.8 & \pmstd{0.0} & 50.0 & \pmstd{0.0} & 38.2 & \pmstd{0.8} \\
CGN shuffled & \num{127055} & 27.0 & \pmstd{1.3} & 23.9 & \pmstd{0.0} & 37.8 & \pmstd{0.0} & 51.3 & \pmstd{2.3} & 37.8 & \pmstd{1.8} \\
$\tgnr$ shuffled & \num{219339} & 26.2 & \pmstd{0.5} & 27.6 & \pmstd{0.6} & 39.6 & \pmstd{1.0} & 53.3 & \pmstd{2.1} & 35.6 & \pmstd{1.7} \\
$\tgnd$ shuffled & \num{175563} & 27.1 & \pmstd{1.0} & 29.3 & \pmstd{2.1} & 38.3 & \pmstd{4.5} & 49.0 & \pmstd{2.2} & 38.3 & \pmstd{1.5} \\
\textcolor{pPurple}{CGN} & \textcolor{pPurple}{\num{127055}} & \textcolor{pPurple}{100.0} & \textcolor{pPurple}{\pmstd{0.0}} & \textcolor{pPurple}{23.9} & \textcolor{pPurple}{\pmstd{0.0}} & \textcolor{pPurple}{37.8} & \textcolor{pPurple}{\pmstd{0.0}} & \textcolor{pPurple}{100.0} & \textcolor{pPurple}{\pmstd{0.0}} & \textcolor{pPurple}{50.8} & \textcolor{pPurple}{\pmstd{0.9}} \\
\textcolor{pPurple}{$\tgnr$} & \textcolor{pPurple}{\num{219339}} & \textcolor{pPurple}{100.0} & \textcolor{pPurple}{\pmstd{0.0}} & \textcolor{pPurple}{99.5} & \textcolor{pPurple}{\pmstd{0.0}} & \textcolor{pPurple}{40.5} & \textcolor{pPurple}{\pmstd{0.0}} & \textcolor{pPurple}{100.0} & \textcolor{pPurple}{\pmstd{0.0}} & \textcolor{pPurple}{85.8} & \textcolor{pPurple}{\pmstd{1.2}} \\
\textcolor{pPurple}{$\tgnd$} & \textcolor{pPurple}{\num{175563}} & \textcolor{pPurple}{100.0} & \textcolor{pPurple}{\pmstd{0.0}} & \textcolor{pPurple}{100.0} & \textcolor{pPurple}{\pmstd{0.0}} & \textcolor{pPurple}{100.0} & \textcolor{pPurple}{\pmstd{0.0}} & \textcolor{pPurple}{100.0} & \textcolor{pPurple}{\pmstd{0.0}} & \textcolor{pPurple}{99.5} & \textcolor{pPurple}{\pmstd{0.4}} \\
\bottomrule
\end{tabular}
\end{table}

\paragraph{Ablations and controls.}
\Cref{tab:synthetic-full} compares CGN, $\tgnr$ and $\tgnd$ with the graph-only models and the shuffled controls.
Our three models match the expressivity of their tests: all three solve the $\cwl$ group, only $\tgnr$ and $\tgnd$ solve the $\ktwlr{2}$ group, and on the complete group CGN and $\tgnr$ sit at the upper bounds of their tests, $37.8\%$ and $40.5\%$, while $\tgnd$, whose test is complete, reaches $100\%$.
On the trees task, where $\cwl$ is complete (\Cref{thm:tree-complete}), CGN, $\tgnr$ and $\tgnd$ reach $100\%$. On the genus task, CGN, $\tgnr$ and $\tgnd$ exceed the graph-only upper bound by $10$, $45$ and $58$ points, following the expressivity of their respective tests.
In every task, GIN, PPGN and CGN with $k=1$ stay at or below the graph-only upper bound, while the shuffled controls stay below it or within a few points of it.
Unlike GIN, PPGN and CGN with $k=1$, which can never exceed this bound, the shuffled controls are bounded by it only in expectation: their accuracy depends on the draw of the shuffled test graphs, which is shared across the three seeds, so a favorable draw can slightly lift it above the bound on all three seeds.

\paragraph{Computational cost.}\label{app:synthetic-cost}
On the $\ktwlr{2}$ group in the identification task, an epoch of training takes $5.19$ seconds for $\tgnd$, $0.56$ for $\tgnr$, $0.36$ for PPGN, $0.30$ for CGN and $0.24$ for GIN.

\section{Experiments on MANTRA}\label{app:mantra}

In this section we provide additional detail on the experiments on the topological property prediction dataset MANTRA \citep{ballester2025mantra}.
First, we describe the benchmark and the tasks.
Then, we describe how we encode the data and we present the results of our experiments.

\subsection{Data, tasks and metrics}\label{app:mantra-data}

We consider MANTRA v0.0.19 \citep{ballester2025mantra}, a benchmark dataset that contains $\num{43148}$ simplicial triangulations of closed connected surfaces on at most $10$ vertices.
The data is divided into $60/20/20$ splits, resulting in $\num{8631}$ test surfaces.

\paragraph{Orientability.}
We consider the binary task of correctly identifying orientable surfaces, which we classify as the positive class.
The dataset is heavily unbalanced, as only $7.9\%$ of the test instances are orientable.
We report the AUROC and the balanced accuracy, i.e., the AUROC of the predictions rounded at $0.5$, which is what the MANTRA code computes under the name AUROC. Orientability prediction, which is reported to be the most difficult task in the original benchmark, is our main task.

\paragraph{Homeomorphism type.}
This is an $11$-class classification task, measured by accuracy. For closed connected triangulated surfaces, the homeomorphism type is determined by orientability and the vertex and edge counts.

\paragraph{Betti numbers.}
The Betti number $b_k$ is the rank of the $k$-th homology group, a topological invariant that informally counts $k$-dimensional holes of a topological space.
We predict $(b_0,b_1,b_2)$ as real-valued outputs and report the accuracy of each rounded prediction.
The Betti numbers are also determined by orientability and the vertex and edge counts.

\paragraph{Hard subset.}
For $\num{1779}$ test surfaces ($20.6\%$), the dataset contains both orientable and non-orientable triangulations with an isomorphic $1$-skeleton. Thus, the graph alone cannot determine the label. We call these test instances the \emph{hard subset}.

\subsection{Encoding}\label{app:mantra-encoding}

We encode each triangulation by its $1$-skeleton and the cyclic orders of its vertex links, that is, by the signed rotation structure $\RR_o=\langle V,E,T_o\rangle$ of \Cref{app:nonorientable-triangulations} for a choice $o$ of link directions. By \Cref{thm:mantra-surface-type}, the homeomorphism type of the surface, orientability and Betti numbers are determined by $\ktwlr{2}$ for every choice of link directions.

\paragraph{Link directions.}
We fix the direction of each vertex link with a deterministic rule that uses the supplied vertex numbering: start at the smallest-numbered neighbor, choose its smaller link neighbor as the next vertex, and follow the unique continuation around the cycle. We call these \emph{canonical directions}. In \Cref{app:mantra-link} we analyze our models' robustness to other choices of link directions, including randomized ones. Choosing the link directions of vertices independently preserves the triangulation, although it changes $\RR_o$. Randomly shuffling the nodes in the cyclic orders, instead, can change the links themselves, and hence the encoded triangulation, and serves as an ablation.

\paragraph{Orientability as coherence.}
Read as a rotation structure in the sense of \Cref{sec:back}, $\RR_o$ is an orientable cellular embedding of the $1$-skeleton, which reproduces the triangulation only when the latter is orientable and every edge is coherent (\Cref{app:nonorientable-triangulations}). The orientability task can thus be seen as follows: the model receives an orientable embedding and must determine whether some link directions can be reversed to make every edge coherent.

\paragraph{Vertex features.}
As vertex features, we use learned degree embeddings. For a direct comparison with the best published model in the benchmark, we use scalar degrees. As a further ablation, we use no vertex features, testing the stronger claim that the same performance can be achieved from the graph and link orders alone.

\subsection{Training and results}\label{app:mantra-protocol}

\begin{table}[ht]
\centering
\caption{Hyperparameter configuration for MANTRA. CGN uses windows of length $k=3$. GIN, CGN with $k=1$ and shuffled CGN use the configuration of CGN, and PPGN and shuffled $\tgnr$ that of $\tgnr$. The input is the degree embedding, the raw degree as a scalar in the benchmark's setting, or no vertex feature. The link-direction arms of \Cref{tab:mantra-link} state their own setting. $\dagger$ No vertex features only for $\tgnr$.}
\label{tab:mantra-hparams}
\footnotesize
\setlength{\tabcolsep}{5pt}
\newcommand{\hh}[1]{\begin{tabular}[b]{@{}c@{}}#1\end{tabular}}
\begin{tabular}{@{}lcccccc@{}}
\toprule
& \multicolumn{2}{c}{\hh{Orientability,\\$6$ epochs}} & \multicolumn{2}{c}{\hh{Orientability,\\$100$ epochs}} & \hh{Benchmark\\setting} & \hh{Type and\\Betti numbers} \\
\cmidrule(lr){2-3}\cmidrule(lr){4-5}\cmidrule(lr){6-6}\cmidrule(l){7-7}
& CGN & $\tgnr$ & CGN & $\tgnr$ & $\tgnr$ & $\tgnr$ \\
\midrule
Epochs & $6$ & $6$ & $100$ & $100$ & $6$ & $100$ \\
Learning rate & $3\cdot10^{-4}$ & $10^{-3}$ & $3\cdot10^{-4}$ & $10^{-3}$ & $10^{-3}$, $10^{-2}$ & $10^{-3}$ \\
Scheduler & constant & constant & cosine & cosine & constant & cosine \\
Warm-up epochs & $0$ & $0$ & $5$ & $5$ & $0$ & $5$ \\
Dropout & $0.5$ & $0$ & $0.5$ & $0$ & $0$ & $0$ \\
Input & degree & degree & degree & degree, none\smash{$^{\dagger}$} & raw degree & degree, none \\
Width & $128$ & $64$ & $128$ & $64$ & $64$ & $64$ \\
\midrule
Layers & \multicolumn{6}{c@{}}{$4$} \\
Batch size & \multicolumn{6}{c@{}}{$128$} \\
Pooling & \multicolumn{6}{c@{}}{sum} \\
Optimizer & \multicolumn{6}{c@{}}{Adam, no weight decay, gradient clipping at $1$} \\
Seeds & \multicolumn{6}{c@{}}{$5$} \\
\bottomrule
\end{tabular}
\end{table}

We train for $6$ epochs, the budget of the original benchmark, or for $100$ epochs, with the configurations listed in \Cref{tab:mantra-hparams}. The original benchmark explicitly attributes this short training budget to computational limitations, identifying simplicial complex-based implementations as a major bottleneck~\citep{ballester2025mantra}.
For CGN and $\tgnr$, we performed a hyperparameter search over learning rate $\in\{3\cdot10^{-4},10^{-3},3\cdot10^{-3},10^{-2}\}$, depth $\in\{4,6,8\}$ and width $\in\{64,128\}$ at $100$ epochs.
We selected the setting with the highest mean validation AUROC over five seeds, breaking ties toward the cheaper setting and then by validation balanced accuracy. The $6$-epoch runs use the selected settings with a constant rate and no warm-up. GIN, CGN with $k=1$ and shuffled CGN use the configuration of CGN, and PPGN and shuffled $\tgnr$ that of $\tgnr$.
We report the performance at the best validation checkpoint.

Results are reported in \Cref{tab:mantra-main}.
\citet{ballester2025mantra} report $65\pm7\%$ balanced accuracy and $64\pm26\%$ accuracy for CellMP using scalar degrees, sum pooling, six epochs and learning rate $0.01$.
In the same setting (scalar degree, sum pooling, six epochs, with a constant rate and no warm-up), $\tgnr$ scores $100\%$ balanced accuracy at its rate $10^{-3}$.
At the benchmark's own rate $0.01$ the same model scores $83 \pm 22\%$ ($97.3\%$ AUROC) over five seeds, against CellMP's $65 \pm 7\%$.
$\tgnr$ also reaches $100\%$ accuracy on homeomorphism type and on each Betti number over five seeds at $100$ epochs, even with no vertex features.
Without vertex features, $\tgnr$ scores $99.8\%$ balanced accuracy ($100\%$ AUROC) on orientability, and $100\%$ balanced accuracy on the hard subset.

\paragraph{Ablations and controls.}
\Cref{tab:mantra-ablation} compares CGN and $\tgnr$ with the graph-only models and the shuffled controls on orientability.
All models use degree embeddings and sum pooling. We evaluate them on the full test split and on the hard subset.
Only $\tgnr$ solves the task, and shuffling the cyclic orders removes $\tgnr$'s advantage, supporting the conclusion that its performance depends on the link structure.
At $100$ epochs, CGN exceeds the graph-only models on the full split ($68\%$ against at most $58\%$ balanced accuracy), remaining at chance on the hard subset. Shuffling removes almost all gains. 
Longer training does not close the gap between $\tgnr$ and the other models.

\begin{table}[ht]
\centering
\caption{MANTRA orientability: ablations and controls. We report the number of parameters and the mean balanced accuracy over five seeds, with the mean AUROC in round brackets. Our models are highlighted in \textcolor{pPurple}{purple}.}
\label{tab:mantra-ablation}
\small
\setlength{\tabcolsep}{3.5pt}

\begin{tabular}{@{}lccccc@{}}
\toprule
& & \multicolumn{2}{c}{$6$ epochs} & \multicolumn{2}{c}{$100$ epochs} \\
\cmidrule(lr){3-4}\cmidrule(lr){5-6}
Model & Params & full & hard & full & hard \\
\midrule

GIN & \num{144389} & 54 (90) & 50 (56) & 55 (90) & 50 (54) \\
PPGN & \num{138049} & 56 (89) & 50 (57) & 54 (90) & 50 (57) \\
CGN $k=1$ & \num{276485} & 54 (90) & 50 (57) & 58 (91) & 50 (57) \\
CGN shuffled & \num{407557} & 54 (90) & 50 (57) & 57 (91) & 50 (57) \\
$\tgnr$ shuffled & \num{172865} & 56 (89) & 50 (57) & 55 (90) & 50 (57) \\
\textcolor{pPurple}{CGN} & \textcolor{pPurple}{\num{407557}} & \textcolor{pPurple}{54 (90)} & \textcolor{pPurple}{50 (56)} & \textcolor{pPurple}{68 (93)} & \textcolor{pPurple}{50 (61)} \\
\textcolor{pPurple}{$\tgnr$} & \textcolor{pPurple}{\num{172865}} & \textcolor{pPurple}{100 (100)} & \textcolor{pPurple}{100 (100)} & \textcolor{pPurple}{100 (100)} & \textcolor{pPurple}{100 (100)} \\
\bottomrule
\end{tabular}
\end{table}

\paragraph{Computational cost.}\label{app:mantra-cellmp-ours}
\Cref{tab:mantra-main} reports both published and reproduced results.
On our GPU, CellMP requires $54.9$ seconds per epoch, compared with
$2.9$ seconds for $\tgnr$.

\paragraph{Details about CellMP.}
We could not reproduce the CellMP results reported in \citet{ballester2025mantra}.
The reported balanced accuracy is $65\pm7\%$, while rerunning the released code gives $52\pm2\%$ balanced accuracy, $84\pm8\%$ AUROC and $92\pm0\%$ accuracy.

\subsection{Robustness to link directions}\label{app:mantra-link}

We test how training and prediction depend on the chosen link directions to assess whether our results rely on the dataset's numbering and/or the rule used to compute the canonical directions (CD). In addition to the CD, we use two more choices: 

\begin{itemize}[leftmargin=*]
    \item The \emph{relabeled directions} (RD) are computed with the same rule used for CD after a random renumbering of the vertices. This removes dependence on the original vertex numbering.
    \item The \emph{coin-flipped directions} (FD) are computed by reversing each canonical link direction independently with probability $1/2$. Each direction is therefore chosen uniformly at random, independently of both the dataset's numbering and the rule for the CD.
\end{itemize}

These choices impose progressively fewer constraints on the link directions: CD are deterministic, RD introduce randomness through vertex relabeling while retaining the selection rule, and FD choose all directions independently and uniformly.

\begin{table}[ht]
\centering
\caption{$\tgnr$ on MANTRA orientability under different link directions: canonical, relabeled, coin-flipped and shuffled. Each training variant uses one fixed choice of link directions per triangulation, the same for all five seeds. Relabeled and coin-flipped test inputs are drawn twice, one line per draw.
The hard subset contains the test surfaces whose $1$-skeleton is shared by an orientable and a non-orientable surface.
``Any'' marks models whose score changes by at most $0.3$ points across test inputs (canonical input reported). Mean $\pm$ std over the five seeds, in \%. Both blocks use width $64$, batch size $128$ and a five-epoch warm-up. The Setting column states the rest. \textcolor{pGreen}{Green}: perfect AUROC; \textcolor{pGoldDark}{gold}: near-perfect AUROC; \textcolor{pRose}{rose}: graph-only level or below.}
\label{tab:mantra-link}
\footnotesize
\setlength{\tabcolsep}{3pt}
\edef\ruleabove{\the\aboverulesep}\edef\rulebelow{\the\belowrulesep}%
\begin{tabular}{@{}llccccl@{}}
\toprule
& & \multicolumn{2}{c}{Full test split} & \multicolumn{2}{c}{Hard subset} & \\
\cmidrule(lr){3-4} \cmidrule(lr){5-6}
Training & Test & Bal.\ acc. & AUROC & Bal.\ acc. & AUROC & Setting \\
\midrule
\noalign{\global\aboverulesep=1pt\relax\global\belowrulesep=1pt\relax}
\textcolor{pGreen}{canonical} & \textcolor{pGreen}{canonical} & \textcolor{pGreen}{$100.0 \pmstd{0.0}$} & \textcolor{pGreen}{$100.0 \pmstd{0.0}$} & \textcolor{pGreen}{$99.9 \pmstd{0.1}$} & \textcolor{pGreen}{$100.0 \pmstd{0.0}$} & \multirow{16.04}{*}{\begin{tabular}{@{}l@{}}rate $10^{-3}$\\cosine\\clip $1$\\$\beta_2 = 0.999$\\$100$ epochs\end{tabular}} \\
\cmidrule[0.15pt]{1-6}
\textcolor{pGreen}{canonical} & \textcolor{pGreen}{relabeled} & \textcolor{pGreen}{\begin{tabular}[c]{@{}c@{}}$99.8 \pmstd{0.2}$ \\ $99.9 \pmstd{0.2}$\end{tabular}} & \textcolor{pGreen}{\begin{tabular}[c]{@{}c@{}}$100.0 \pmstd{0.0}$ \\ $100.0 \pmstd{0.0}$\end{tabular}} & \textcolor{pGreen}{\begin{tabular}[c]{@{}c@{}}$99.9 \pmstd{0.2}$ \\ $100.0 \pmstd{0.0}$\end{tabular}} & \textcolor{pGreen}{\begin{tabular}[c]{@{}c@{}}$100.0 \pmstd{0.0}$ \\ $100.0 \pmstd{0.0}$\end{tabular}} &  \\
\cmidrule[0.15pt]{1-6}
\textcolor{pGoldDark}{canonical} & \textcolor{pGoldDark}{coin-flipped} & \textcolor{pGoldDark}{\begin{tabular}[c]{@{}c@{}}$98.6 \pmstd{1.3}$ \\ $98.1 \pmstd{1.8}$\end{tabular}} & \textcolor{pGoldDark}{\begin{tabular}[c]{@{}c@{}}$99.5 \pmstd{0.7}$ \\ $99.4 \pmstd{0.9}$\end{tabular}} & \textcolor{pGoldDark}{\begin{tabular}[c]{@{}c@{}}$99.3 \pmstd{0.9}$ \\ $98.9 \pmstd{1.4}$\end{tabular}} & \textcolor{pGoldDark}{\begin{tabular}[c]{@{}c@{}}$99.6 \pmstd{0.6}$ \\ $99.4 \pmstd{0.9}$\end{tabular}} &  \\
\cmidrule[0.15pt]{1-6}
\textcolor{pRose}{canonical} & \textcolor{pRose}{shuffled} & \textcolor{pRose}{$52.5 \pmstd{2.1}$} & \textcolor{pRose}{$76.6 \pmstd{2.1}$} & \textcolor{pRose}{$50.0 \pmstd{0.0}$} & \textcolor{pRose}{$55.2 \pmstd{2.2}$} &  \\
\cmidrule[0.15pt]{1-6}
\textcolor{pGreen}{relabeled} & \textcolor{pGreen}{canonical} & \textcolor{pGreen}{$100.0 \pmstd{0.0}$} & \textcolor{pGreen}{$100.0 \pmstd{0.0}$} & \textcolor{pGreen}{$100.0 \pmstd{0.0}$} & \textcolor{pGreen}{$100.0 \pmstd{0.0}$} &  \\
\cmidrule[0.15pt]{1-6}
\textcolor{pGreen}{relabeled} & \textcolor{pGreen}{relabeled} & \textcolor{pGreen}{\begin{tabular}[c]{@{}c@{}}$100.0 \pmstd{0.0}$ \\ $100.0 \pmstd{0.0}$\end{tabular}} & \textcolor{pGreen}{\begin{tabular}[c]{@{}c@{}}$100.0 \pmstd{0.0}$ \\ $100.0 \pmstd{0.0}$\end{tabular}} & \textcolor{pGreen}{\begin{tabular}[c]{@{}c@{}}$100.0 \pmstd{0.0}$ \\ $100.0 \pmstd{0.0}$\end{tabular}} & \textcolor{pGreen}{\begin{tabular}[c]{@{}c@{}}$100.0 \pmstd{0.0}$ \\ $100.0 \pmstd{0.0}$\end{tabular}} &  \\
\cmidrule[0.15pt]{1-6}
\textcolor{pGoldDark}{relabeled} & \textcolor{pGoldDark}{coin-flipped} & \textcolor{pGoldDark}{\begin{tabular}[c]{@{}c@{}}$99.6 \pmstd{0.8}$ \\ $99.5 \pmstd{1.0}$\end{tabular}} & \textcolor{pGoldDark}{\begin{tabular}[c]{@{}c@{}}$99.9 \pmstd{0.3}$ \\ $99.8 \pmstd{0.5}$\end{tabular}} & \textcolor{pGoldDark}{\begin{tabular}[c]{@{}c@{}}$99.8 \pmstd{0.4}$ \\ $99.6 \pmstd{0.7}$\end{tabular}} & \textcolor{pGoldDark}{\begin{tabular}[c]{@{}c@{}}$99.8 \pmstd{0.5}$ \\ $99.8 \pmstd{0.5}$\end{tabular}} &  \\
\cmidrule[0.15pt]{1-6}
\textcolor{pRose}{relabeled} & \textcolor{pRose}{shuffled} & \textcolor{pRose}{$55.9 \pmstd{3.7}$} & \textcolor{pRose}{$78.1 \pmstd{2.0}$} & \textcolor{pRose}{$50.1 \pmstd{0.1}$} & \textcolor{pRose}{$56.4 \pmstd{2.0}$} &  \\
\cmidrule[0.15pt]{1-6}
\textcolor{pRose}{coin-flipped} & \textcolor{pRose}{any} & \textcolor{pRose}{$55.2 \pmstd{1.4}$} & \textcolor{pRose}{$90.2 \pmstd{0.3}$} & \textcolor{pRose}{$50.0 \pmstd{0.0}$} & \textcolor{pRose}{$57.4 \pmstd{2.1}$} &  \\
\cmidrule[0.15pt]{1-6}
\textcolor{pRose}{PPGN} & \textcolor{pRose}{any} & \textcolor{pRose}{$54.4 \pmstd{0.2}$} & \textcolor{pRose}{$90.0 \pmstd{0.1}$} & \textcolor{pRose}{$50.0 \pmstd{0.0}$} & \textcolor{pRose}{$57.5 \pmstd{0.6}$} &  \\
\specialrule{\lightrulewidth}{\ruleabove}{\rulebelow}
\textcolor{pGreen}{coin-flipped} & \textcolor{pGreen}{canonical} & \textcolor{pGreen}{$100.0 \pmstd{0.0}$} & \textcolor{pGreen}{$100.0 \pmstd{0.0}$} & \textcolor{pGreen}{$100.0 \pmstd{0.0}$} & \textcolor{pGreen}{$100.0 \pmstd{0.0}$} & \multirow{6.68}{*}{\begin{tabular}{@{}l@{}}rate $3\cdot 10^{-4}$\\constant\\no clip\\$\beta_2 = 0.9999$\\$300$ epochs\end{tabular}} \\
\cmidrule[0.15pt]{1-6}
\textcolor{pGreen}{coin-flipped} & \textcolor{pGreen}{relabeled} & \textcolor{pGreen}{\begin{tabular}[c]{@{}c@{}}$100.0 \pmstd{0.0}$ \\ $100.0 \pmstd{0.1}$\end{tabular}} & \textcolor{pGreen}{\begin{tabular}[c]{@{}c@{}}$100.0 \pmstd{0.0}$ \\ $100.0 \pmstd{0.0}$\end{tabular}} & \textcolor{pGreen}{\begin{tabular}[c]{@{}c@{}}$100.0 \pmstd{0.0}$ \\ $99.9 \pmstd{0.1}$\end{tabular}} & \textcolor{pGreen}{\begin{tabular}[c]{@{}c@{}}$100.0 \pmstd{0.0}$ \\ $100.0 \pmstd{0.0}$\end{tabular}} &  \\
\cmidrule[0.15pt]{1-6}
\textcolor{pGreen}{coin-flipped} & \textcolor{pGreen}{coin-flipped} & \textcolor{pGreen}{\begin{tabular}[c]{@{}c@{}}$99.9 \pmstd{0.1}$ \\ $100.0 \pmstd{0.0}$\end{tabular}} & \textcolor{pGreen}{\begin{tabular}[c]{@{}c@{}}$100.0 \pmstd{0.0}$ \\ $100.0 \pmstd{0.0}$\end{tabular}} & \textcolor{pGreen}{\begin{tabular}[c]{@{}c@{}}$100.0 \pmstd{0.0}$ \\ $99.9 \pmstd{0.1}$\end{tabular}} & \textcolor{pGreen}{\begin{tabular}[c]{@{}c@{}}$100.0 \pmstd{0.0}$ \\ $100.0 \pmstd{0.0}$\end{tabular}} &  \\
\cmidrule[0.15pt]{1-6}
\textcolor{pRose}{coin-flipped} & \textcolor{pRose}{shuffled} & \textcolor{pRose}{$54.3 \pmstd{1.9}$} & \textcolor{pRose}{$79.4 \pmstd{3.1}$} & \textcolor{pRose}{$50.1 \pmstd{0.2}$} & \textcolor{pRose}{$56.0 \pmstd{2.1}$} &  \\
\noalign{\global\aboverulesep=\ruleabove\relax\global\belowrulesep=\rulebelow\relax}
\bottomrule
\end{tabular}
\end{table}

We train and test with the usual split, choosing the directions separately for the training and test sets, and therefore giving rise to nine combinations of training-test directions. For the sake of brevity, we write that a model is trained/tested with CD/RD/FD, meaning that on the triangulations of its training/test set we chose CD/RD/FD for the vertex links. The goal of this study is to answer the following questions:

\begin{enumerate}[label=(\roman*),leftmargin=*]
    \item \textbf{Generalization across different directions.} Can a model trained with one choice of link directions generalize to another? In particular, we test whether training on CD generalizes to the less constrained RD and FD (analogously, whether RD generalizes to FD).
    \item \textbf{Reliance on the numbering and/or the rule.} Can a model trained with RD achieve the same perfect or near-perfect performance as with CD? And with FD?
\end{enumerate}

\Cref{tab:mantra-link} answers both questions positively:
\begin{enumerate}[label=(\roman*),leftmargin=*]
    \item Trained on CD or RD, $\tgnr$ scores $98$--$100\%$ balanced accuracy (AUROC $99.4$--$100\%$) when tested on CD, RD and FD, and fails only on shuffled directions.
    \item Under the original setting (upper block in \Cref{tab:mantra-link}), $\tgnr$ trained on FD remains at the graph-only level of PPGN on every input ($55\%$ balanced accuracy, $90\%$ AUROC). In the lower block, the FD training variant scores $99.9$--$100\%$ balanced accuracy on every input except for the shuffled one. It uses the setting that most reliably reaches at least $99.9\%$ validation AUROC ($15/15$ seeds) in a search over about $130$ training settings (including learning rate and schedule, epochs, width, depth, batch size, optimizer, clipping, regularization and initialization): a constant learning rate of $3\cdot10^{-4}$ after a five-epoch warm-up, Adam with $\beta_2=0.9999$, no gradient clipping and $300$ epochs. The same setting also succeeds when $\tgnr$ is trained on CD or RD.
\end{enumerate}

\paragraph{Further discussion.}
Training with CD and RD generalizes differently when tested with FD: CD loses $1$--$2$ points of balanced accuracy, RD less than $1$, and FD of the lower block scores $99.9$--$100\%$ on every input except the shuffled one.
The link direction rule makes correlated choices at the two ends of an edge, since adjacent vertices share neighbors, and the dataset's numbering adds a bias of its own: under CD, the two ends of an edge are coherent on $47\%$ of the edges of an orientable surface and on $57\%$ of those of a non-orientable one, on average over the dataset, against $47\%$ and $50\%$ under RD and $50\%$ and $50\%$ under FD. 
These statistics correlate with orientability, and the results suggest that the models trained with CD or RD may partially rely on them as shortcuts: in these experiments, the bigger the difference between the statistics of orientable and non-orientable triangulations, the sooner a variant converges during training and the more it loses on FD, where this difference vanishes.
Under the same setting (upper block in \Cref{tab:mantra-link}), CD reaches $99.9\%$ validation AUROC within $5$ epochs, RD within $18$, and FD does not reach this threshold within $100$. With the setting of the lower block, found by a broader hyperparameter search, the latter needs $150$ epochs or more.

\paragraph{Conclusion.}
This study shows that the choice of link directions affects how easily and quickly the model learns the task.
Nevertheless, the generalization of CD-trained models to RD and FD, together with the near-perfect performance achieved by FD-trained models, supports both our use of CD and the broader effectiveness of our method.

\section{Experiments on ChIRo}\label{app:chirality}

In this section, we provide additional detail on the experiments on the ChIRo \citep{chiro} benchmark.
First, we describe the dataset and the tasks.
Then, we provide details on our model and on how we encode the data. Finally, we present the results of our experiments.

\subsection{Data and tasks}\label{app:chirality-data}
ChIRo \citep{chiro} supplies $\num{39256}$ enantiomer pairs for the R/S prediction task and $\num{34560}$ for the ranking task. Each molecule has exactly one labeled tetrahedral stereocenter and several conformers. We use the provided dataset split, which is by the molecular abstract graph, so that both enantiomers and all their conformers fall on one side of the split and no test graph occurs in training.

The R/S task consists of classifying the stereocenter of a molecule as $R$ or $S$ (\emph{rectus} or \emph{sinister}) and provides a basic test of chirality sensitivity.
The ranking task consists of ranking the two enantiomers of a pair by their docking scores against a target protein. 
For both tasks, we sample one conformer of each stereoisomer per training epoch, as ChIRo does. R/S accuracy is computed over all conformers. For ranking, predictions are averaged over all conformers of each stereoisomer before comparing the two members of an enantiomer pair, and ties count as $1/2$.

\subsection{Encoding}\label{app:chirality-encoding}

To obtain the rotation system from the 3D embedding of a molecule, we use a rule that leverages the geometric information and RDKit's canonical atom ordering~\citep{schneider2015canonical}. This ordering depends on the molecular graph without stereochemical information and is therefore shared by every conformer of a molecule and by both enantiomers.
For a neighbor $a$ of an atom $u$, let $\hat e_{ua}$ be the unit vector from $u$ to $a$, and let $d$ be the degree of $u$. 
The rotation system of $u$ is then computed as follows.

\begin{enumerate}[leftmargin=*]

    \item $d\le2$: the unique cyclic order.
    
    \item $d=3$: let $a,b,c$ be the neighbors of $u$, in the canonical atom ordering, and set $t_u=\det(\hat e_{ua},\hat e_{ub},\hat e_{uc})$. We use $\pi_u=(a,b,c)$ if $t_u<-0.1$ and $\pi_u=(a,c,b)$ if $t_u>0.1$. When $|t_u|\leq0.1$, we keep the canonical order $\pi_u=(a,b,c)$.\footnote{The determinant vanishes when $u,a,b,c$ lie in a plane. The threshold ensures stability under small perturbations of planar configurations.}
    
    \item $d\ge4$: let $a$ be the first neighbor in the canonical atom ordering and $b$ the next one such that $\hat e_{ub}$ is not collinear with $\hat e_{ua}$. Project the bonds onto the plane orthogonal to $\hat e_{ua}$ and order the neighbors (except $a$) by their bond projection angle with the projection of $\hat e_{ub}$ around $\hat e_{ua}$ (right-hand rule), measured in $(-\pi,\pi]$. Then $\pi_u=(a,v_1,\dots,v_{d-1})$ with the $v_i$ in this order. Ties are broken by canonical order, and bonds parallel to $\hat e_{ua}$ come last, in canonical order.
\end{enumerate}

At the labeled stereocenter, the resulting order is the same for all conformers of a stereoisomer and is reversed between the two enantiomers in every test enantiomer pair of both tasks.
We use $41$ atom and $7$ bond features. All stereochemical labels are removed from the input features, so the two enantiomers of a pair differ only in their rotation systems.

\paragraph{Surface embeddings.}
Every molecular graph in ChIRo is planar, but the rotation system read from the 3D geometry determines a cellular embedding in an orientable surface of genus up to $4$ (genus $0$ for most conformers). The genus is almost always the same for all conformers of a stereoisomer and for the two enantiomers of a pair. What distinguishes the latter is the order at the labeled stereocenter, which in turn determines a difference in the faces incident to it.
These faces contain on average three quarters of the darts of the molecule.
The two enantiomers thus correspond to different embeddings of the molecule in a surface of the same genus.

\subsection{Model readout}

The architectures of CGN and $\tgnr$ are explained in \Cref{app:models}.
Both tasks require the model to distinguish enantiomers despite their shared molecular graph. We design a readout that separates the effect of chirality from the contribution common to both enantiomers. 

To account for reflections of the molecule, we run our model on both the rotation system $\pi$ obtained from the given 3D coordinates and the rotation system $\pi_{\scriptscriptstyle M}$ obtained from the reflected 3D embedding. In general, $\pi_{\scriptscriptstyle M}$ is different from $\pi^{-1}$, since a reflection inverts $\pi_u$ except at planar degree-$3$ centers.
Let $\mathbf h, \mathbf h_{\scriptscriptstyle M}$ be the corresponding pooled graph embeddings and let $\mathbf h_{\mathrm{sym}},\mathbf h_{\mathrm{anti}}=\tfrac12(\mathbf h\pm\mathbf h_{\scriptscriptstyle M})$. Then, the readout is
\[
y = g(\mathbf h_{\mathrm{sym}}) + \mathbf w^{\top}\mathbf h_{\mathrm{anti}},
\]
where $g$ is an MLP and $\mathbf w$ is a learned weight vector. Here $\mathbf h_{\mathrm{sym}}$ and $\mathbf h_{\mathrm{anti}}$ are the symmetric and antisymmetric parts of the pooled embedding.
Indeed, reflecting the molecule swaps $\mathbf h$ and $\mathbf h_{\scriptscriptstyle M}$, so $\mathbf h_{\mathrm{sym}}$ is unchanged and $\mathbf h_{\mathrm{anti}}$ changes sign. The first term of $y$ is therefore the same for a molecule and its mirror image, while the second, obtained with a linear map without bias, changes sign. Hence only the second can distinguish a molecule from its mirror image.

\subsection{Training and results}

\begin{table}[ht]
\centering
\caption{Hyperparameter configuration for ChIRo. CGN uses windows of length $k=3$. GIN, CGN with $k=1$ and shuffled CGN use the configuration of CGN, and PPGN and shuffled $\tgnr$ that of $\tgnr$.}
\label{tab:chiro-hparams}
\footnotesize
\setlength{\tabcolsep}{9pt}
\begin{tabular}{@{}lcccc@{}}
\toprule
& \multicolumn{2}{c}{R/S} & \multicolumn{2}{c@{}}{Ranking} \\
\cmidrule(lr){2-3}\cmidrule(l){4-5}
& CGN & $\tgnr$ & CGN & $\tgnr$ \\
\midrule
Epochs & $30$ & $30$ & $100$ & $100$ \\
Learning rate & $10^{-3}$ & $10^{-3}$ & $3\cdot10^{-4}$ & $3\cdot10^{-4}$ \\
Warm-up epochs & $3$ & $3$ & $10$ & $10$ \\
Width & $256$ & $64$ & $256$ & $128$ \\
Layers & $6$ & $6$ & $6$ & $8$ \\
Batch size & $128$ & $64$ & $128$ & $64$ \\
Parameters & $\num{2810887}$ & $\num{250689}$ & $\num{2810887}$ & $\num{1283201}$ \\
\midrule
Scheduler & \multicolumn{4}{c@{}}{cosine} \\
Dropout & \multicolumn{4}{c@{}}{$0$} \\
Pooling & \multicolumn{4}{c@{}}{sum} \\
Optimizer & \multicolumn{4}{c@{}}{Adam, no weight decay, gradient clipping at $1$} \\
Seeds & \multicolumn{4}{c@{}}{$3$} \\
\bottomrule
\end{tabular}
\end{table}

For CGN and $\tgnr$, we performed a hyperparameter search over learning rate $\in\{10^{-4},3\cdot10^{-4},10^{-3},3\cdot10^{-3}\}$ and depth $\in\{4,6,8\}$. Width $\in\{64,128,256\}$ was searched for CGN and, for memory and runtime reasons, $\in\{64,128\}$ for $\tgnr$.
We selected the setting with the highest mean validation accuracy over three seeds, breaking ties toward the cheaper setting.
CGN uses batch size $128$ and, for memory reasons, $\tgnr$ uses $64$. \Cref{tab:chiro-hparams} lists the selected configurations.

\begin{table}[ht]
\centering
\caption{ChIRo: ablations and controls. We report the number of parameters and the mean test accuracy (\%) $\pm$ standard deviation over three seeds. Our models are highlighted in \textcolor{pPurple}{purple}.}
\label{tab:chiro-controls}
\small
\begin{tabular}{@{}lcccc@{}}
\toprule
& \multicolumn{2}{c}{R/S} & \multicolumn{2}{c@{}}{Ranking} \\
\cmidrule(lr){2-3}\cmidrule(l){4-5}
Model & Params & Acc.\ $\uparrow$ & Params & Acc.\ $\uparrow$ \\
\midrule
GIN & \num{841479} & 50.6\pmstd{0.0} & \num{841479} & 50.5\pmstd{0.3} \\
PPGN & \num{198337} & 50.6\pmstd{0.0} & \num{1012609} & 50.0\pmstd{0.0} \\
CGN $k=1$ & \num{2024199} & 50.5\pmstd{0.1} & \num{2024199} & 49.9\pmstd{0.9} \\
CGN shuffled & \num{2810887} & 50.7\pmstd{0.0} & \num{2810887} & 49.8\pmstd{0.4} \\
$\tgnr$ shuffled & \num{250689} & 50.5\pmstd{0.1} & \num{1283201} & 49.9\pmstd{1.4} \\
\textcolor{pPurple}{CGN} & \textcolor{pPurple}{\num{2810887}} & \textcolor{pPurple}{99.1\pmstd{0.1}} & \textcolor{pPurple}{\num{2810887}} & \textcolor{pPurple}{75.6\pmstd{0.1}} \\
\textcolor{pPurple}{$\tgnr$} & \textcolor{pPurple}{\num{250689}} & \textcolor{pPurple}{99.0\pmstd{0.1}} & \textcolor{pPurple}{\num{1283201}} & \textcolor{pPurple}{73.5\pmstd{0.5}} \\
\bottomrule
\end{tabular}
\end{table}

\paragraph{Ablations and controls.}
\Cref{tab:chiro-controls} compares CGN and $\tgnr$ with the graph-only models and the shuffled controls. The shuffled controls relabel the neighbors of each atom at random, using the same permutation for $\pi$ and $\pi_{\scriptscriptstyle M}$. All controls stay at chance on both tasks, confirming that the accuracy of CGN and $\tgnr$ comes from the rotation system read from the geometry and that the graph-only models, since they receive the same input for the two enantiomers, cannot separate a pair.

\paragraph{Readout comparison.}
In this paragraph we compare our readout with two alternatives (\Cref{tab:chiro-readouts}): $(i)$ the single-pass readout used in the other experiments, $y=g(\mathbf h)$, which sees only $\pi$, and $(ii)$ a joint readout, $y=g'([\mathbf h\mid\mathbf h_{\scriptscriptstyle M}])$, which sees both $\pi$ and $\pi_{\scriptscriptstyle M}$ but does not separate the two parts. Here $g$ is the MLP of our readout and $g'$ is the same MLP with twice the input dimension.
After their own hyperparameter search, the three readouts reach similar accuracies with CGN (within $0.3$ points on both tasks).
With $\tgnr$, the joint readout is within $0.5$ points of ours on both tasks, while the single-pass readout always stays at chance on R/S and is $0.6$ points lower on ranking.
The three readouts differ in how reliably they train on R/S. In the hyperparameter search, CGN stays at chance in $15$ of the $36$ settings with $(i)$, in $3$ with $(ii)$, and in none with our readout.
$\tgnr$ stays at chance in all $20$ settings with $(i)$, in $9$ with $(ii)$, and again in none with ours.
Seeing the mirror image thus removes most of these failures, and separating the two parts removes the rest.

\begin{table}[ht]
\centering
\caption{ChIRo: readout comparison. We report the mean test accuracy (\%) $\pm$ standard deviation over three seeds and the number of settings in the hyperparameter search whose first seed stays at chance. Our readout is highlighted in \textcolor{pPurple}{purple}.}
\label{tab:chiro-readouts}
\footnotesize
\setlength{\tabcolsep}{4pt}
\begin{tabular}{@{}lcccccccc@{}}
\toprule
& \multicolumn{2}{c}{CGN R/S} & \multicolumn{2}{c}{CGN Ranking} & \multicolumn{2}{c}{$\tgnr$ R/S} & \multicolumn{2}{c@{}}{$\tgnr$ Ranking} \\
\cmidrule(lr){2-3}\cmidrule(lr){4-5}\cmidrule(lr){6-7}\cmidrule(l){8-9}
Readout & Acc.\ $\uparrow$ & At chance & Acc.\ $\uparrow$ & At chance & Acc.\ $\uparrow$ & At chance & Acc.\ $\uparrow$ & At chance \\
\midrule
Single-pass $(i)$ & 98.9\pmstd{0.1} & $15/36$ & 75.3\pmstd{0.3} & $0/36$ & 50.9\pmstd{0.7} & $20/20$ & 72.9\pmstd{0.1} & $0/24$ \\
Joint $(ii)$ & 99.0\pmstd{0.1} & $3/36$ & 75.3\pmstd{0.4} & $0/36$ & 98.9\pmstd{0.1} & $9/20$ & 73.0\pmstd{0.3} & $0/24$ \\
\textcolor{pPurple}{Ours} & \textcolor{pPurple}{99.1\pmstd{0.1}} & \textcolor{pPurple}{$0/36$} & \textcolor{pPurple}{75.6\pmstd{0.1}} & \textcolor{pPurple}{$0/36$} & \textcolor{pPurple}{99.0\pmstd{0.1}} & \textcolor{pPurple}{$0/20$} & \textcolor{pPurple}{73.5\pmstd{0.5}} & \textcolor{pPurple}{$0/24$} \\
\bottomrule
\end{tabular}
\end{table}

\paragraph{Robustness to the atom ordering.} The encoding of \Cref{app:chirality-encoding} relies on RDKit's canonical atom ordering. To test its influence, we replace it by $(i)$ its reverse, $(ii)$ the InChI canonical atom numbering~\citep{heller2015inchi}, and $(iii)$ the canonical graph labeling of nauty~\citep{mckay2014practical}, which is purely graph-theoretic and uses only the atom and bond features. With the same hyperparameter configuration of \Cref{tab:chiro-hparams} and three seeds, CGN reaches $99.0$--$99.3\%$ test accuracy on R/S (RDKit: $99.1\%$) and $74.7$--$75.2\%$ on ranking (RDKit: $75.6\%$). The accuracy thus changes by at most $0.2$ points on R/S and $0.9$ points on ranking, showing that our results are robust to the choice of atom ordering.

\paragraph{Computational cost.}\label{app:chirality-cost}
On the ranking task, an epoch of training takes $6.1$ seconds for CGN and $59.6$ seconds for $\tgnr$, against $26.6$ for ChIRo, $35.1$ for ChiENN$^{\dagger}$, $226.5$ for ChiDeK and $269.4$ for ChiENN (\Cref{tab:chiro-main}). Thus, our best-performing model, CGN, is between $4.3$ and $44$ times faster than every baseline.

\paragraph{Details about ChiENN.}
ChiENN \citep{gainski2023chienn} published a ranking accuracy of $76.0\pm0.2\%$ on ChIRo. 
However, they use a different protocol: the conformers of the dataset are discarded, and every stereoisomer is re-embedded once with RDKit on the unchanged split.
Furthermore, their model uses additional random walk positional encodings.
In \cref{tab:chiro-main}, we list both the original ChiENN results and their performance on the original dataset and without adding the positional encodings to allow for a further comparison with our methods and previous work.

\end{document}